\documentclass[10pt,twocolumn,letterpaper]{article}
\usepackage[letterpaper,margin=0.75in,columnsep=0.3125in]{geometry}
\usepackage[T1]{fontenc}
\usepackage[utf8]{inputenc}
\usepackage{times}
\usepackage{microtype}
\usepackage{amsmath,amssymb}
\usepackage{graphicx}
\usepackage{booktabs}
\usepackage{multirow}
\usepackage{enumitem}
\usepackage[dvipsnames]{xcolor}
\usepackage{xspace}
\usepackage[numbers,sort&compress]{natbib}
\usepackage[format=plain,labelformat=simple,labelsep=period,font=small,compatibility=false]{caption}
\usepackage[font=footnotesize,skip=3pt,subrefformat=parens]{subcaption}
\usepackage[hyphens]{url}
\definecolor{linkblue}{rgb}{0.21,0.49,0.74}
\usepackage[breaklinks,colorlinks,allcolors=linkblue]{hyperref}

\graphicspath{{00_title_and_teaser/}{01_introduction/}{03_method/}{04_experiments/}{05_limitations/}{07_appendix/}}
\newcommand{\ours}{SFD}   

\newcommand{\vect}[1]{{\bf {#1}}}
\newcommand{\dafignore}[1]{}
\newcommand{\thetitle}{SFD: Scoring Fidelity to Detail in Modern VTONs}

\newcommand{\theaffil}{University of Illinois Urbana-Champaign}

\title{\thetitle}
\author{Linkai Shao\\ \theaffil\\ {\tt\small linkais2@illinois.edu}
\and
David Forsyth\\ \theaffil\\ {\tt\small daf@illinois.edu}}

\makeatletter
\providecommand\@LN@col[1]{}\providecommand\@LN[2]{}
\newcommand{\elvbf}{\fontsize{11}{13.6}\selectfont\bfseries}
\newcommand{\tenbf}{\normalsize\bfseries}
\def\@maketitle{%
  \newpage\null\vskip .375in
  \begin{center}
    {\Large \bf \@title \par}
    \vspace*{24pt}
    {\large \lineskip .5em \begin{tabular}[t]{c}\@author\end{tabular}\par}
    \vskip .5em \vspace*{12pt}
  \end{center}}
\renewenvironment{abstract}{\centerline{\large\bf Abstract}\vspace*{12pt}\noindent\it\ignorespaces}{\vspace*{12pt}}
\def\arxsection{\@startsection{section}{1}{\z@}{-10pt plus -2pt minus -2pt}{7pt}{\large\bf}}
\def\arxssect#1{\arxsection*{#1}}
\def\arxsect#1{\arxsection{\texorpdfstring{\hskip -1em.~}{}#1}}
\def\section{\@ifstar\arxssect\arxsect}
\def\arxsubsection{\@startsection{subsection}{2}{\z@}{-8pt plus -2pt minus -2pt}{5pt}{\elvbf}}
\def\arxssubsect#1{\arxsubsection*{#1}}
\def\arxsubsect#1{\arxsubsection{\texorpdfstring{\hskip -1em.~}{}#1}}
\def\subsection{\@ifstar\arxssubsect\arxsubsect}
\def\arxsubsubsection{\@startsection{subsubsection}{3}{\z@}{-6pt plus -2pt minus -2pt}{3pt}{\tenbf}}
\def\arxssubsubsect#1{\arxsubsubsection*{#1}}
\def\arxsubsubsect#1{\arxsubsubsection{\texorpdfstring{\hskip -1em.~}{}#1}}
\def\subsubsection{\@ifstar\arxssubsubsect\arxsubsubsect}
\makeatother

\begin{document}
\maketitle
\begin{abstract}
  Evaluating virtual try-on (VTON) is hard, because an evaluation must tell whether the garment in the ground truth is exactly the same garment
as in the VTON image. SSIM and PSNR capture sharp local edges but regard changes in drape or lighting as errors. Perceptual metrics like LPIPS
do not respond to, say, changes in button count or collar shape. But small details are extremely important.

This paper describes a method to compute a score that is tolerant of drape and lighting effects, but identifies small and important
garment changes: missing, extra or misplaced details. Our method relies on matching windows using existing procedures, together with a learned
comparison score. The comparison score is trained using synthetic data created using procedures that mimic important VTON errors. We evaluate our
score quantitatively on how well it detects errors we have created, and qualitatively. We evaluate a large range of recent VTONs using our score,
and show that high scoring VTONs generally produce better images.

\end{abstract}

\section{Introduction}
\label{sec:intro}

\begin{figure}
\centerline{\includegraphics[width=0.5\textwidth]{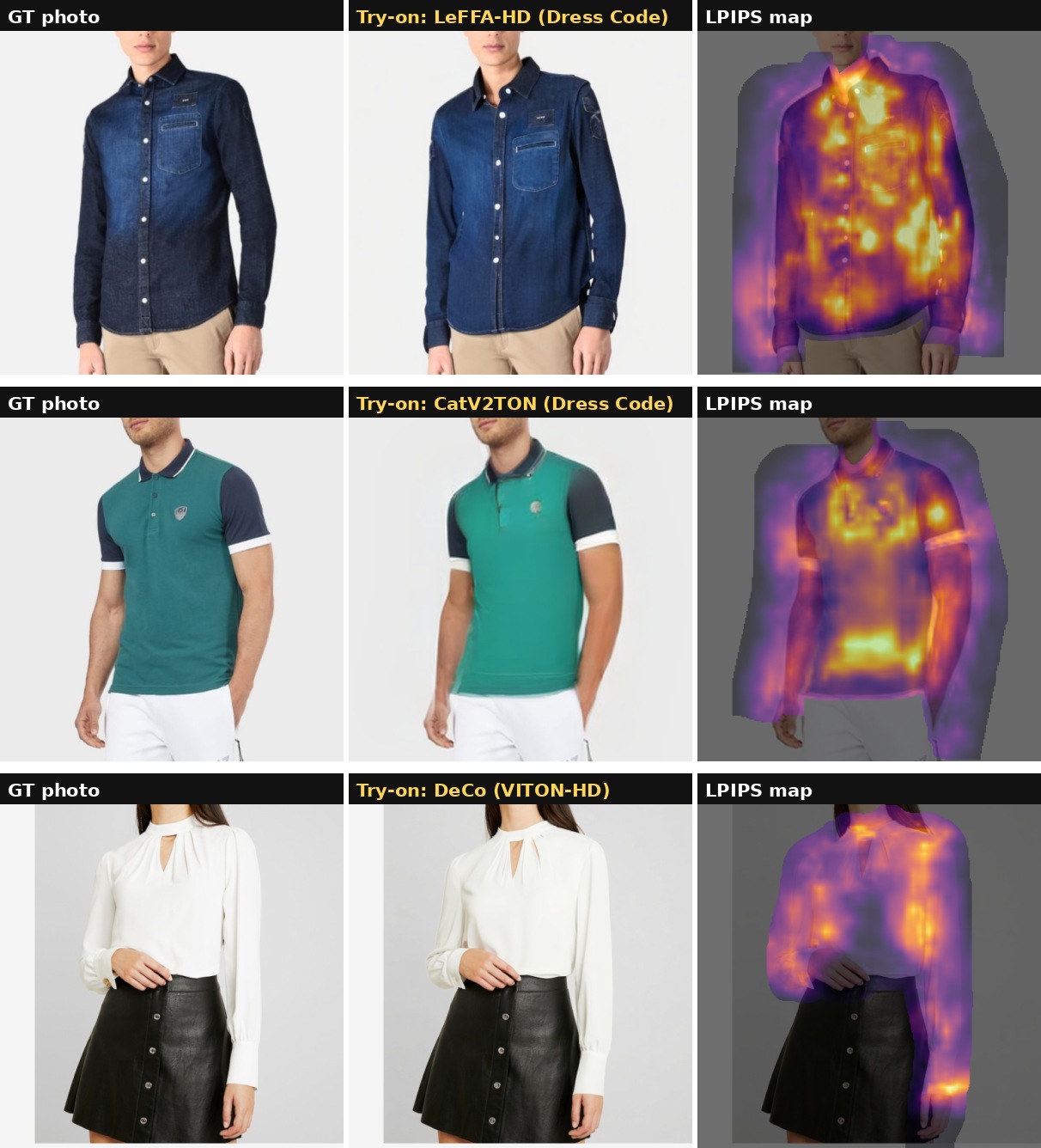}}
    \caption{\textbf{LPIPS does not identify important small errors:}
    {\bf Left} shows GT photo; {\bf center} shows a try-on generated by one of the models we
    study (model and dataset named on top); {\bf right} shows a map of LPIPS.
    {\bf Top:} the two shirts look alike at a glance, but they are not the same garment: LeFFA-HD places buttons badly and misses a button; LPIPS does not localize
    these errors.
    {\bf Center:} CatV2TON smears polo shirt's placket buttons and turns its badge into a blob; LPIPS does not localize
    these errors.
    {\bf Bottom:} DeCo drops the blouse's gold cuff button; LPIPS does not localize
    these errors.   Figure \protect \ref{fig:splash_ours} shows what \ours\ finds on the same try-ons.
    {\itshape All figures are best viewed in color and zoomed in.}
}    
    \label{fig:teaser}
  \end{figure}

Virtual try-on (VTON) generates an image of a given person wearing a given garment, from a photo of the person and a
\emph{flat-lay} of the garment~\cite{han2018viton,choi2021vitonhd,morelli2022dresscode} (a flat-lay is a product picture
of the garment). In the paired benchmarks we use, the try-on input is the GT photo of a person with the garment area masked out (the \emph{agnostic mask}); the model repaints that area, and the result is compared with the GT photo.   VTON may have commercial applications, but success requires the VTON to ensure that the garment
rendered in the generated image is {\em exactly} the same as the garment in the flat-lay.  Doing this is extremely
difficult, because it requires exact control of details: the shape of a collar, the number and shape of buttons, and so
on.  Further, evaluating these details is hard.  It requires considerable skill to spot fine errors, meaning reliable
human subjects experiments are difficult.  Current metrics are poor at identifying fine differences between a ground
truth image of a person wearing a garment and a VTON image.  This paper describes a metric that is sensitive to fine
detail errors, without being distracted by drape effects.

VTON is also interesting as a testbed for conditional image
generation~\cite{lee2022hrviton,morelli2023ladivton,kim2024stableviton,choi2024idmvton,chong2025catvton,zhou2025leffa},
but progress is difficult to measure. Paired metrics compare the try-on to the ground-truth (GT) photo. Pixel-strict
metrics (SSIM~\cite{wang2004ssim}, PSNR, L1) punish realistic variations in fabric drape and shading.  Perceptual
metrics (LPIPS~\cite{zhang2018lpips})  cannot identify small but important structural errors (Figure~\ref{fig:teaser}).

A useful evaluation would compare a rendered garment with ground truth, scoring differences in detail.  It would
provide a spatial map that can be used for diagnosis.  Obstacles to producing such a metric are substantial.
\textbf{Global averages can obscure tiny defects:} For example, a missing button spans only $100$ to $300$ of roughly $90{,}000$
garment pixels. \textbf{Faithful try-ons are never pixel-identical with ground truth:}
3D cloth drape, shading, and resynthesized fabric micro-texture differ from the GT photo at nearly every coordinate.
\textbf{Errors are difficult to capture in language.} Some aspects of garment design -- the scale of stripes, say --
are hard to localize.  Design elements involve unfamiliar language (eg
plackets, bodices, frogging, epaulettes, and so on), so producing detectors is tricky because there are
\textbf{no exact training labels.} \textbf{Mimicry.} Folds and shadows can mimic structure.
\textbf{Comparison requires alignment:} Comparing garment content across poses requires dense
correspondence, yet matching is ill-posed on plain cloth and repetitive prints.
\textbf{Small discrepancies aren't always errors:}  Hair, hands, crossed arms, and held objects occlude parts of the garment in the GT photo, drape and folds
legitimately hide or expose regions, and adjacent clothing (such as a waistband inside the agnostic mask) can differ
without making the generated image wrong.
\textbf{Generated errors look real.} For example, an invented logo looks like a logo, so realism scores (FID~\cite{heusel2017fid}, KID~\cite{binkowski2018kid}) and no-reference quality scores cannot see it. 

\ours\ (Scoring Fidelity to Detail) is a learned, paired (full-reference) metric that matches elements of the GT photo to the try-on  and elements of the
try-on to the GT photo.  Matching means that small structures can move some way without causing large responses {\em if}
the structure does not change appearance.  Changes in appearance are evaluated using a learned metric, trained using synthetic data.
\ours\ produces natural maps identifying problem pixels in VTON generations.   \ours\ is reasonably
fast: given the GT photo, product photo, and try-on, \ours\ returns two directional error maps, an overall fidelity score, and
a glaring-error indicator in $1.4\text{ s}$ on a single GPU.  Our contributions are:
(1)~\textbf{A bidirectional, generator-free garment fidelity metric.} \ours\ localizes omitted, hallucinated or misplaced garment
  details in VTON without penalizing realistic drape or lighting.  \ours\ provides spatial visualization of errors as
  well as a per-garment score. \ours\ is validated by its ability to separate good from bad VTONs. (2)~\textbf{A diagnostic benchmark of existing try-on models.} We evaluate 16 public VTON models  in a total of 21 configurations
  across $100$ paired test subjects each on Dress Code~\cite{morelli2022dresscode} and VITON-HD~\cite{choi2021vitonhd},
  scoring each model per try-on and per direction.

\begin{figure}[t!]
\centerline{
  \includegraphics[width=0.5\textwidth]{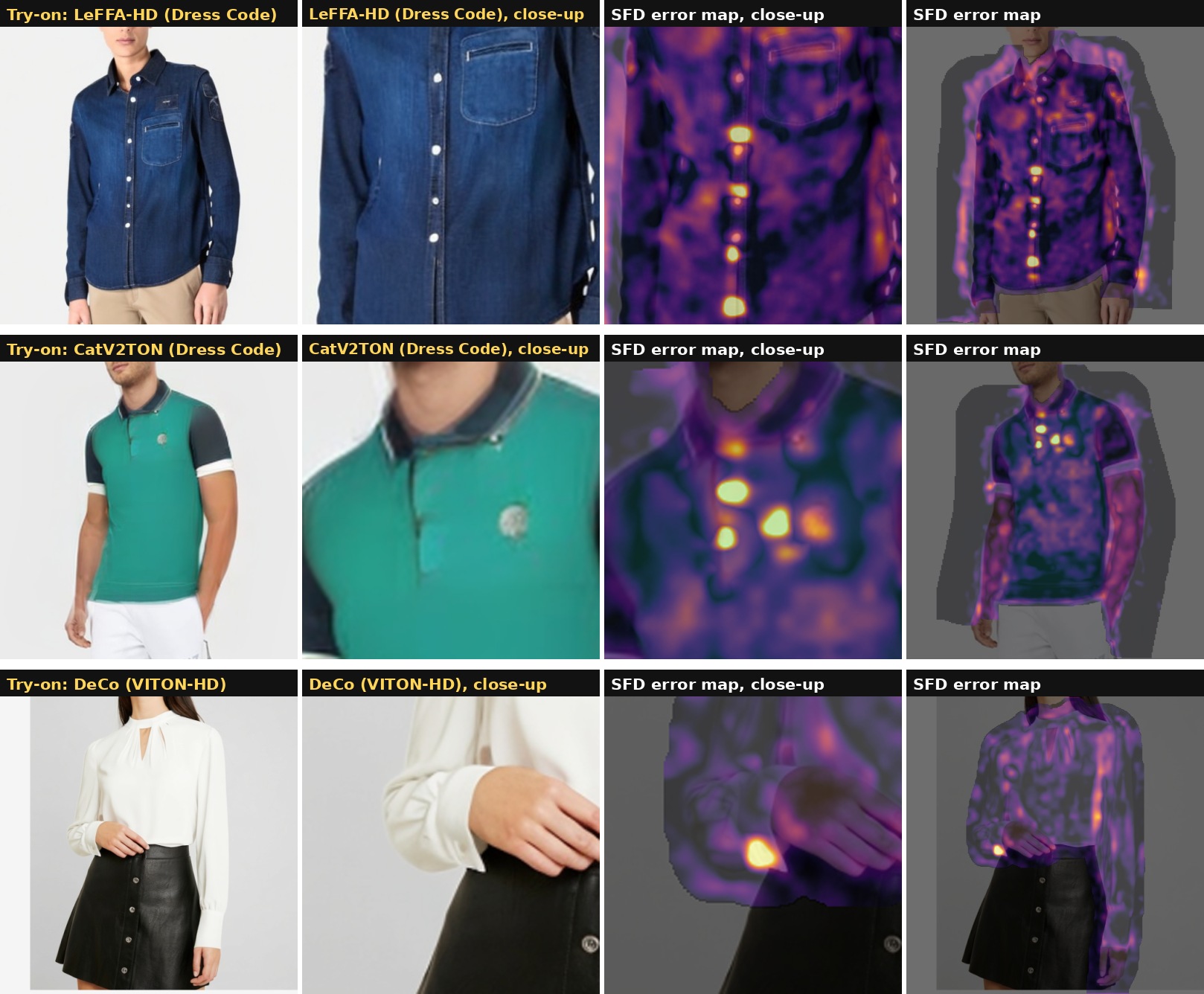}
  }
\caption{\textbf{\ours\ can localize small but important errors:}
  {\bf Left} column shows the VTON results from Figure \protect \ref{fig:teaser} for reference; {\bf second column} shows a close-up; {\bf third column} shows a close-up of
  the \ours\ map; and {\bf right} shows the full \ours\ map.  Notice the button problems are highlighted ({\bf top});
  the placket buttons and badge are localized ({\bf middle row}); and the very subtle error at the cuff is localized ({\bf bottom}).}
  \label{fig:splash_ours}
\end{figure}

\section{Related work}
\label{sec:related}

\paragraph{Virtual try-on.} Warping-based pipelines tend not to lose garment features because they deform the product
image onto a target person, but resolution can be lost in the warping~\cite{han2018viton,choi2021vitonhd,lee2022hrviton,xie2023gpvton}.
The strongest current models are diffusion
based~\cite{ho2020ddpm,rombach2022ldm,morelli2023ladivton,kim2024stableviton,choi2024idmvton,xu2025ootdiffusion,chong2025catvton,zhou2025leffa},
and condition the denoiser on the garment through attention, concatenation or learned flow fields. Outputs look
like real garments,  making errors easy to miss.

\paragraph{Evaluating try-on.} Learned perceptual metrics predict human similarity judgements.  LPIPS~\cite{zhang2018lpips} in detail and
DreamSim~\cite{fu2023dreamsim} at a mid level.
Papers report SSIM~\cite{wang2004ssim}, LPIPS~\cite{zhang2018lpips}, PSNR or L1 against
the GT photo. DAT~\cite{zhang2026dat} fine-tunes a VLM to
score seven garment dimensions (silhouette, color, logo preservation etc).
OpenVTON-Bench~\cite{li2026openvtonbench} scores five dimensions with a VLM judge and a DINOv3
representation metric over SAM~3~\cite{carion2026sam3} garment masks. CORAL~\cite{kim2026coral} evaluates using a GPT-5 mini judge,
checked against a user study.  In contrast, \ours\ returns \emph{where} the garment is wrong automatically and
distinguishes between missing features (there in ground truth but not in VTON) and invented features (there in VTON but
not in ground truth).   We score 21 configurations of 16 models on both Dress Code~\cite{morelli2022dresscode} and
VITON-HD~\cite{choi2021vitonhd}, current standard paired benchmarks.  

\paragraph{Correspondence and synthetic anomalies.} We use the RoMa~v2 dense matcher~\cite{edstedt2024roma,edstedt2026romav2}, built on DINOv3~\cite{simeoni2025dinov3},
and UFM~\cite{zhang2025ufm}, built on DINOv2~\cite{oquab2024dinov2}, frozen and as-is.
Industrial anomaly detection trains detectors on synthesized defects, e.g.\ GLASS~\cite{chen2024glass}; we synthesize
garment defects with exact labels and add controls so the detector learns differences, not editing artifacts.

\section{Method}
\label{sec:method}

\begin{figure*}[t]
  \centering
  \includegraphics[width=\textwidth]{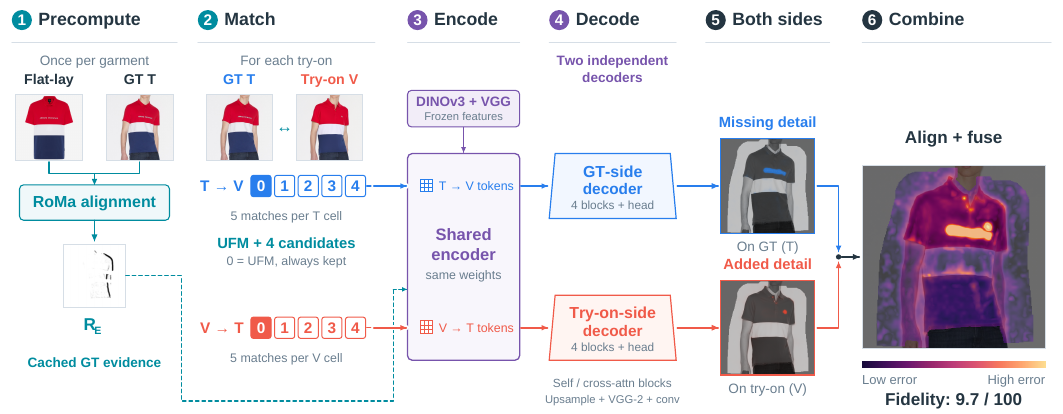}
  \caption{\textbf{How \ours\ scores a try-on}, on a real example (LeFFA-HD on Dress Code: the ARMANI EXCHANGE text is omitted and a small badge is hallucinated). The flat-lay gives the GT reliability map $R_E$ once per garment; every $8 \times 8$\,px cell is matched in both directions (UFM landing plus four look-alikes); two decoders mark missing detail on the GT (blue) and added detail on the try-on (red); the fused \ours\ error map gives this try-on a score of 9.7 / 100 (Section~\ref{sec:method}).}
  \label{fig:method}
\end{figure*}

\begin{figure*}
  \centerline{
  \includegraphics[width=\textwidth]{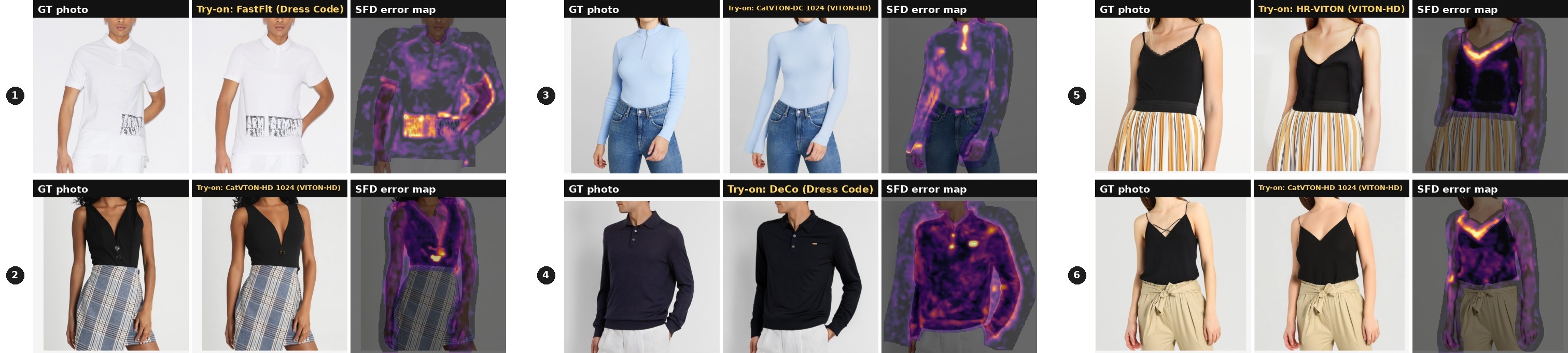}}
  \caption{\textbf{\ours\ finds small, varied garment errors, I:} Six try-ons from various try-on configurations on two datasets.
    Each row shows the GT photo, the try-on (model and dataset named on top) and the \ours\ error map. \textbf{(1)}~FastFit (Dress Code). Notice the hem print: FastFit adds a second copy of the ARM / EXCH block to the left of the real one. \ours\ lights the duplicated print. \textbf{(2)}~CatVTON-HD 1024 (VITON-HD). The two dark buttons on the wrap front became one. \ours\ marks the button area. \textbf{(3)}~CatVTON-DC 1024 (VITON-HD). The half-zip zipper is gone and the collar is plain. \ours\ runs along the line where the zipper should be. \textbf{(4)}~DeCo (Dress Code). DeCo invents a gold bar logo on the plain chest and turns the two small grey buttons into large metallic ones. \ours\ marks the bar and each button. \textbf{(5)}~HR-VITON (VITON-HD). Notice the high disparity at the missing lace trim along the V-neck: HR-VITON leaves a plain edge. \ours\ traces the neckline where the lace should be. \textbf{(6)}~CatVTON-HD 1024 (VITON-HD). The two criss-cross strings at the V-neck are gone. \ours\ lights the neckline where they were.}
  \label{fig:trust}
\end{figure*}

\begin{figure*}
  \centerline{
  \includegraphics[width=\textwidth]{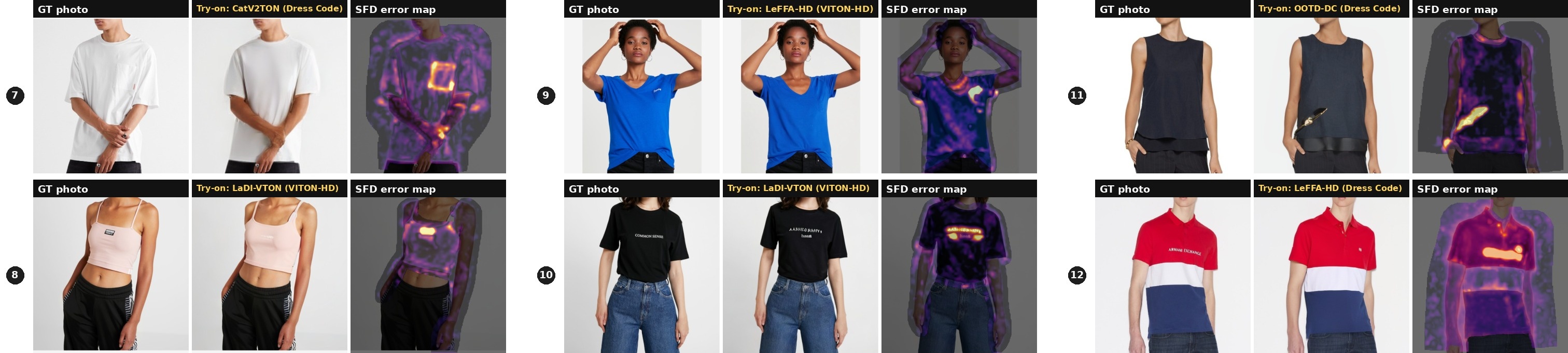}}
  \caption{\textbf{\ours\ finds small, varied garment errors, II:} Six try-ons from various try-on configurations on two datasets.
    \textbf{(7)}~CatV2TON (Dress Code). The chest pocket is gone. \ours\ draws the outline of the pocket where it should be. \textbf{(8)}~LaDI-VTON (VITON-HD). The adidas logo patch is gone, with only a faint ghost left. \ours\ puts a spot on it. \textbf{(9)}~LeFFA-HD (VITON-HD). The small script logo on the chest is gone, while the rest of the tee is right. \ours\ puts its hottest spot on the missing logo. \textbf{(10)}~LaDI-VTON (VITON-HD). COMMON SENSE is replaced by garbled letters, with an invented second line under it. \ours\ lights the text. \textbf{(11)}~OOTD-DC (Dress Code). OOTD invents a gold feather brooch near the hem of a plain sleeveless top. \ours\ lights exactly the brooch. \textbf{(12)}~LeFFA-HD (Dress Code). The ARMANI EXCHANGE chest text is gone and a small badge is invented beside it. \ours\ marks both: a bar on the text and a spot on the badge.}
    \label{fig:trust2}
\end{figure*}

\ours\ is an evaluation procedure that finds small but important garment errors by comparing the try-on image against
the GT photo, in the context of the garment's flat-lay. Figures~\ref{fig:trust} and~\ref{fig:trust2} show a range of
examples. The method relies on a matching procedure (Section~\ref{sec:matching}), which aligns the flat-lay against the
GT photo to produce a reliability map that discounts drape effects, then matches the try-on image to the GT photo
\emph{and} the GT photo to the try-on image using established features and matchers. Once matching is complete, a small
learned evaluator (Section~\ref{sec:network}) computes a value at each pixel, and the resulting map is summarized with
an overall score. The evaluator is learned discriminatively, from synthetic data with exact labels
(Section~\ref{sec:build}). Full details are in Appendix~\ref{app:details}. 

\medskip
\noindent\fbox{\parbox{\dimexpr\linewidth-2\fboxsep-2\fboxrule}{\small
\textbf{Recipe: evaluating your try-on model with \ours.} (1)~Render your model on paired (person photo, flat-lay, GT photo) tuples. (2)~Run \ours\ on each try-on ($\sim$1.4\,s on one GPU): an error map, omission and hallucination maps, a score and a glaring-error flag. (3)~Report the mean score (95\% CI) and the share of glaring errors per dataset; compare the omission and hallucination scores, and open the maps of low-scoring try-ons to see which buttons, logos and panels went wrong.
}}
\medskip

\textbf{Notation:} For each tuple, call the GT photo $T$, the flat-lay product photo $E$, and the try-on (VTON) image $V$. All three are $512 \times 512$ crops of the same window around the garment. \ours\ is a paired (full-reference) metric: it needs the GT photo of the person wearing the garment.

\subsection{Matching}
\label{sec:matching}
\label{sec:use}

\begin{figure*}
  \centerline{
    \includegraphics[width=\textwidth]{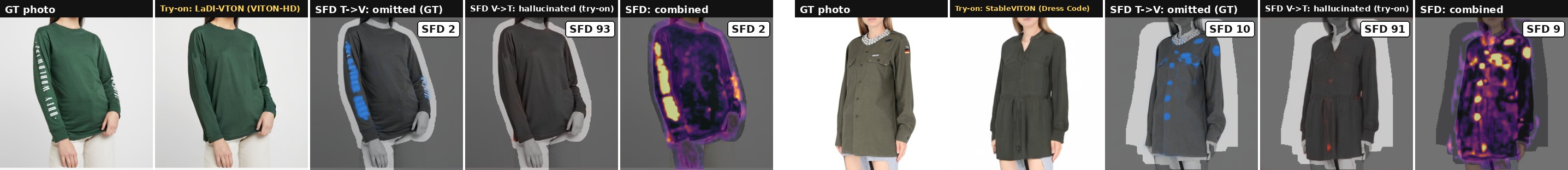}
  }
  \caption{
    {\bf Omissions} occur when some feature in $T$ does not appear in $V$, so a window in $T$ will not find a match in $V$. Each row shows the ground truth; VTON; map and score computed by matching $T$ to $V$ (blue, on the GT); map and score computed by matching $V$ to $T$ (red, on the try-on); and the combined map and score. Matching $T$ to $V$ finds the omission. {\bf Left:} LaDI-VTON (VITON-HD) leaves out the stitched lettering down the sleeve. {\bf Right:} StableVITON (Dress Code) leaves out the buttons, flap pockets, name patch, crystal collar and shoulder flag.
  }
  \label{fig:omission}
\end{figure*}

\begin{figure*}[h!]
  \centerline{
    \includegraphics[width=\textwidth]{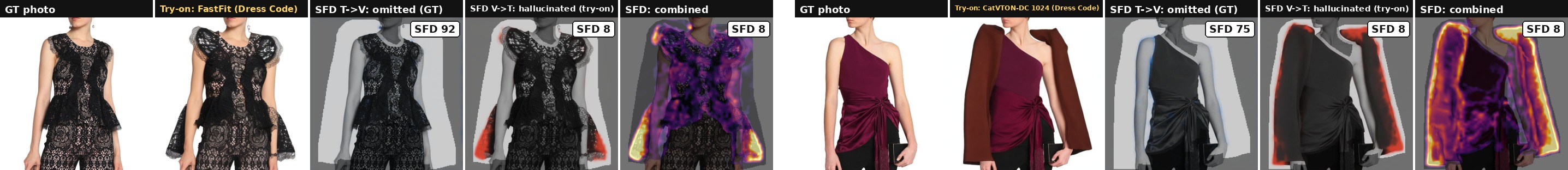}
  }
  \caption{
    {\bf Hallucinations} occur when some feature in $V$ does not appear in $T$, so a window in $V$ will not find a match in $T$. Same layout as Figure~\ref{fig:omission}. Matching $V$ to $T$ finds the hallucination. {\bf Left:} FastFit (Dress Code) invents lace bell flares at both forearms. {\bf Right:} CatVTON-DC 1024 (Dress Code) invents two cape-like sleeves on a one-shoulder top.
 }
  \label{fig:hallucination}
\end{figure*}

\textbf{Matching:}
We match $T$ to $V$ and $V$ to $T$ using the same process. Both are required. Failure to find a good match in $V$ for a given window in $T$ implies an omission (there is something in $T$ that does not appear nearby in $V$; Figure~\ref{fig:omission}). Similarly, failure to find a good match in $T$ for a given window in $V$ implies a hallucination (there is something in $V$ that does not come from nearby in $T$; Figure~\ref{fig:hallucination}). A misplaced button is both: missing from its spot in $T$, extra at its new spot in $V$.
We match cells on a $64\times 64$ grid of $8 \times 8$\,px cells.
We use a pretrained UFM-Base~\cite{zhang2025ufm} to predict the landing coordinate $u_i$ in the other image for the
$i$'th cell. We then construct four other potential matches that are (a) near the landing cell and (b) similar in
appearance (Eq.~\eqref{eq:top5} in Appendix~\ref{app:details}). The result is a set of five locations in the matched
image that can be evaluated for intact details (a strong match at the landing), displaced details (a strong match that
is not at the landing) or missing and hallucinated details (no strong match in any of the five). 

\textbf{Representing matched cells:} Each $8 \times 8$\,px cell becomes a token that combines its frozen DINOv3 and VGG features, the evidence from its five candidate matches, and simple comparison cues such as colour, texture and distance to the garment edge ($R_E$ is added on $T$); a transformer~\cite{vaswani2017attention} turns the tokens into a per-pixel error map. No object class labels or generator identifiers are used. Full list in Appendix~\ref{app:details}. 

\textbf{Reliability:} We compute a map $R_E$ that identifies pixels where
where $T$ has high-frequency detail that the flat-lay does not have.  This allows the comparison to
discount effects caused by creases, wrinkles, and cast shadows.  Once per garment, we warp $E$ onto $T$ using
RoMa~v2~\cite{edstedt2026romav2} and compute 
a high-pass lightness estimate on $T$ ($c_T$) and on the warped flat-lay ($c_E$, dilated to tolerate
small misalignment). Then $R_E = 1 - \max(0,\, c_T - c_E)$, which lies in $[0, 1]$ because $c_T$ and $c_E$ are normalized to $[0, 1]$.  Details in Appendix~\ref{app:details}; the
improvement in performance is small but helpful (Appendix~\ref{app:abl}).

\begin{figure*}
  \centerline{
    \includegraphics[width=\linewidth]{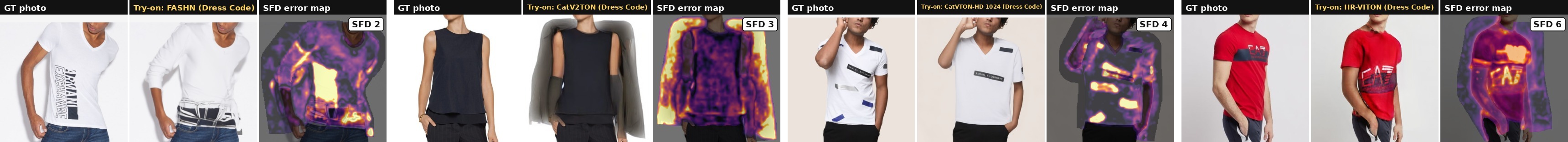}
    }
  \caption{{\bf Bad VTON outputs yield weak scores:} curated qualitative examples showing {\bf left} ground truth; {\bf center} VTON (note method and dataset in top inset); and {\bf right} \ours\ map (note score in top right inset). Examples are numbered left to right. Mechanisms that produce weak scores include missing logos (1 and 3) and hallucination (2). Both effects are present in 4.}
  \label{fig:bad}
\end{figure*}

\begin{figure*}
  \centerline{
    \includegraphics[width=\linewidth]{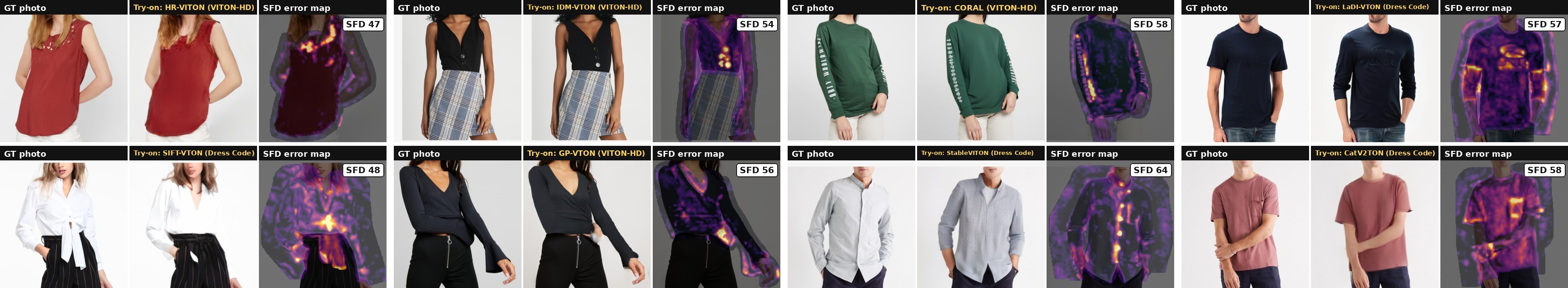}
    }
  \caption{{\bf Moderate VTON outputs yield medium scores:} curated qualitative examples showing {\bf left} ground truth; {\bf center} VTON (note method and dataset in top inset); and {\bf right} \ours\ map (note score in top right inset). Note: in col 1, localized error on collar ({\bf top}) and on bow ({\bf bottom}); in col 2, localized error on buttons ({\bf top}) and missing flounces ({\bf bottom}); in col 3, localized error on sleeve lettering ({\bf top}) and on buttons ({\bf bottom}); in col 4, localized error on sleeves ({\bf top}) and missing pocket ({\bf bottom}).}
  \label{fig:medium}
\end{figure*}

\begin{figure*}[h!]
  \centerline{
    \includegraphics[width=\linewidth]{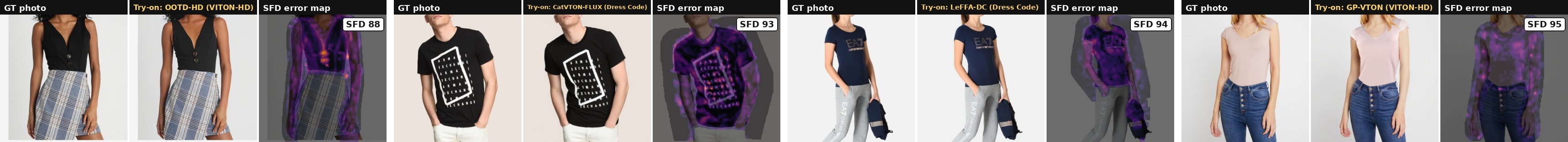}
    }
  \caption{{\bf Good VTON outputs yield strong scores:} curated qualitative examples showing {\bf left} ground truth; {\bf center} VTON (note method and dataset in top inset); and {\bf right} \ours\ map (note score in top right inset). Note: in col 1, close inspection reveals two buttons on ground truth, and the change in appearance could be a specular effect; in cols 2 and 3, natural garment folds do not distract the metric; and in col 4, the very high score correlates with an unproblematic VTON.}
  \label{fig:good}
\end{figure*}

\subsection{Scoring}
\label{sec:network}

\ours\ uses a learned network to map tokens describing matches to per-pixel scores for both $T\rightarrow V$ and
$V\rightarrow T$ matches, which are then summarized.  The network is a lightweight cross-attentional transformer
receives the tokens of both images, created by matching $T$ to $V$ (respectively, $V$ to $T$), and produces one logit
per pixel of $T$ (respectively, $V$), at $256 \times 256$. Details in Appendix~\ref{app:details}. 

\textbf{Directional maps and fusion:}
\label{sec:experts}
\ours\ uses distinct networks (experts) to evaluate $T\rightarrow V$ matches (the \emph{GT-side expert}, which mostly
finds omissions) and $V\rightarrow T$ matches (the \emph{try-on-side expert}, which mostly finds hallucinations).  Each
is trained on its own mix of synthetic data (Section~\ref{sec:build}); why both directions are needed: Appendix~\ref{app:dirs}.  Because matching is at moderate resolution,
the raw GT-side expert map tends to respond strongly when the ground truth is ``busy''.  This effect can be estimated
by matching $T$ to itself using the GT-side expert.  Write $f_g(T, V)$ for
the map computed by the ground truth expert applied to $T$ and $V$; we correct the map to $b+f_g(T, V)-f_g(T, T)$, where
$b$ is a learned constant.  Doing so provides small improvements (Appendix~\ref{app:abl}).  Further improvements
in accuracy follow by ensembling experts (Appendix~\ref{app:abl}).  Each expert provides a logit at every pixel; the GT-side map, computed on $T$, is carried onto $V$ through the matches, so both are aligned to $V$.    Write $g(\vect{x})$ for the GT-side logits and $t(\vect{x})$ for the try-on logits as a function of position $\vect{x}$.  We
compute a summary misrepresentation map as $p(\vect{x})=\sigma(\max(g(\vect{x}), t(\vect{x})))$ (where the maximum is at
each pixel).  This repesents the probability that location $\vect{x}$ misrepresents the garment.

\textbf{Computing a score:}\label{sec:scoring} Finally, \ours\ turns the pixel error map into an overall garment score,
directional sub-scores, and a glaring-error flag. Evaluation is restricted to the active region $A$---the union of the
garment and agnostic masks dilated by $8$\,px---as pixels outside $A$ are copied directly from $T$.
Write $v$ for the average of the worst $\sim 2\%$ of the misrepresentation scores for pixels in $A$;
the score is $q =100 (1 - v)$, so $100$ is clean (Eq.~\eqref{eq:score}, Appendix~\ref{app:details}).  Figures~\ref{fig:bad},~\ref{fig:medium}
and~\ref{fig:good} show examples with bad, moderate and good scores.  The omission score is computed in the same way
from $\sigma(g(\vect{x}))$ and the hallucination score from $\sigma(t(\vect{x}))$; both are on the same scale ($100$ = clean), and the omission or hallucination \emph{error} is $100$ minus the score ($0$ = clean).
Because $q$ looks only at the worst $\sim 2\%$ of $A$, it measures how confident \ours\ is that an error is present, not how large it is; a try-on with at least $1000$ pixels where a smoothed $p(\vect{x})$ exceeds $0.5$ is flagged as a \emph{glaring error}. Models are scored per dataset by their mean $q$ (95\% bootstrap CI), their share of glaring errors, and their mean omission and hallucination errors.

\subsection{Training}
\label{sec:build}

The two experts are trained purely on synthetic pairs built from real garment photos with exact pixel labels
Synthetic data consists of pairs $(T', V')$, where $T'$ and $V'$ are variants of $T$ obtained from one of three
families. Every pair comes with exact per-pixel label maps: $1$ where the garment was changed (wrong), $0$ where it
was not (right), and a few pixels marked ``ignore'' (see Family 2).  Families are sketched below; their parameters are
in Appendix~\ref{app:details}. Each $V'$ is passed through the Stable Diffusion VAE~\cite{rombach2022ldm} under latent
noise, so that the softness of generated texture is not mistaken for an error. 

\textbf{Data and splits:}
\label{sec:garments}
We use $505$ Dress Code~\cite{morelli2022dresscode} upper-body garments and $100$ ViViD~\cite{fang2024vivid} garment videos. The $255$ Dress Code garments that can appear in the benchmark are split into $5$ folds, so each is scored only by models that never saw it; no VITON-HD~\cite{choi2021vitonhd} garment is used in training (details in Appendix~\ref{app:details}).

\textbf{Family 1: clean pairs.} $T'$ is $T$, and we construct $V'$ to simulate ways in which a faithful try-on would differ from $T$. All labels are $0$. {\bf Drape} is simulated by warping $E$ onto the person and adding a small smooth perturbation to the warp. {\bf Lighting and small shifts} are simulated by small warps, smooth intensity scales, and white-balance shifts. {\bf Pose and fold variations} come from another frame of a ViViD clip, which shows the same real garment under a slightly different pose and folds.

\textbf{Family 2: problem pairs.} $T'$ is $T$, and we construct $V'$ to simulate likely garment errors. Each edit takes
a clean pair and injects one localized garment error into $V'$. The label $1$ marks where the garment is wrong: on $T'$ where an element was omitted, on $V'$ where one was inserted, and on both for movements and design changes.
A class-agnostic detector marks compact, high-contrast regions of the garment,
and the edits act on those regions.
{\bf Omissions} replace one to three elements with plain cloth from the same garment, either fully or partially
faded. {\bf Insertions} take a copy of one of the garment's elements and place it on plain cloth, or paint a soft garment-coloured or shadow-like smear on the background just outside the garment, as try-on models sometimes do. {\bf Movements} compress one gap in a row of elements and slide the others along. {\bf Design
  changes} replace a collar, sleeve, hem, or print zone using another training-only garment (so a round neck becomes a
V-neck, and so on).

\dafignore{Two kinds of pixels are marked ``ignore'' and left out of
training. First, an edit sometimes fails to change the image visibly: a faded button the same colour as the cloth can
look almost exactly as before. Labelling that spot $1$ would teach the network to fire where the two images are the
same, so an edit whose pixel change is no larger than that of a sham edit (an edit that, by design, leaves the garment
unchanged; Family 3) is left out. Faint but visible changes, such as a half-drawn button, are kept and labelled
$1$. Second, every edit is blended in over a few pixels, so the cells on its border are partly changed and partly not;
neither label would be correct, so a thin band around each edit is left out. }

\textbf{Family 3: preventing shortcuts.} Using synthetic data creates the danger that the network shortcuts~\cite{geirhos2020shortcut} by spotting edit marks instead of comparing the two images. Three controls make shortcuts useless. Here both $T'$ and $V'$ may be manipulated versions of $T$, and all labels are $0$ except for trace-free omissions.
{\bf Sham edits (C1)} stop the network from treating any edit mark as an error: plain cloth is shifted in the VAE latent or pasted onto same-colour plain cloth, leaving a deliberate edit trace without changing the garment.
{\bf Matched edits (C2)} stop the network from treating edited content itself as an error: the same edit is applied to both $T'$ and $V'$, so the pair $(T', V')$ shows the same garment again.
{\bf Trace-free omissions (C3)} stop the network from looking for erasure traces instead of comparing with the GT.  We form
$T'$ by adding one to three elements to $T$ and use $T$ for $V'$.  This simulates
a try-on that never drew the detail.

\dafignore{, and the only way to find the error is to compare with the GT. 
When we erase an element from $V'$, the patch can leave a faint smudge, and a network could learn that ``a smudge means
something is missing''. Real try-on models leave no such smudge: they simply do not draw the detail. So we put the edit
on the other side: we add one to three elements to $T'$ and keep $V'$ as the original, untouched photo. $V'$ is now
missing those elements (labelled $1$ on $T'$) yet carries no trace of any edit, exactly }
\textbf{Loss and directional training:}
\label{sec:training}
\label{sec:twoexperts}
We fit the two experts by minimizing a class-balanced binary cross-entropy loss. The GT-side expert trains on a mix weighted toward omissions and trace-free
omissions, the try-on-side expert toward insertions and design changes; the loss, regularization and schedules are in
Appendix~\ref{app:details}. 

\dafignore{over defective and clean pixels
to these exact pixel labels while regularizing single-image cues, so that predictions depend on
comparing the two images. Both experts
(skipping ignored pixels), so rare defects carry equal weight to clean cloth, with extra weight on the hardest $5\%$ of
clean pixels to suppress false alarms. }

\section{Experiments}
\label{sec:experiments}

Figures~\ref{fig:trust}, \ref{fig:trust2} and~\ref{fig:bad}--\ref{fig:good} are qualitative evidence indicate that \ours\ is a useful metric.  We evaluate quantatively by measuring detection statistics
for small errors we have created.  We then benchmark 21 configurations of 16 public models on two datasets.

\dafignore{measuring
We validate \ours\ qualitatively by 
Our experiments have two parts. First we test whether \ours\ is a good metric: does it detect and localize garment errors, on exact-label pairs and on real try-on renders (Section~\ref{sec:validity}), and which of its parts matter (Section~\ref{sec:ablations}). Then we use it to benchmark 21 configurations of 16 public try-on models on two datasets (Sections~\ref{sec:benchsetup} and~\ref{sec:benchmark}).}

\label{sec:validity}
\label{sec:setup}

\textbf{Metrics:}  \emph{Detection} asks whether a metric's per-try-on score ranks edited pairs below clean ones (AUC);
\emph{localization} asks whether its map is highest on the edited cells (AUROC over cells, and the pointing game~\cite{zhang2016pointing}:
whether the map's single highest cell lands on an edit).   \textbf{Evaluation data:} We construct 919 held-out synthetic pairs with \emph{exact} labels: 514 edited and 405 clean pairs,
built as in Section~\ref{sec:build} on held-out Dress Code garments and scored by models that never saw the
garment.  Further, we obtain error pairs by editing a flat-lay (removing, adding or moving a button or logo), producing a VTON for each of
flat-lay and edited flat-lay; both are scored against the original GT photo, so the render of the edited flat-lay differs from the GT at a known site; \ours\ finds removed, added and moved elements alike (site-paired AUC $0.91$, $0.99$, $0.93$). Details and baseline settings: Appendix~\ref{app:exp}.

\begin{table*}[t]
  \centering
  \small
  \setlength{\tabcolsep}{4pt}
  \begin{tabular}{lccccccc}
    \toprule
    & \multicolumn{3}{c}{919 synthetic exact-label pairs} & \multicolumn{4}{c}{Real try-on renders} \\
    \cmidrule(lr){2-4}\cmidrule(lr){5-8}
    & Detection & Cell & & \multicolumn{3}{c}{site-paired AUC} & whole-image AUC \\
    \cmidrule(lr){5-7}
    Method & AUC & AUROC & Pointing & OOTD-DC & HR-VITON & OOTD-HD & (same three) \\
    \midrule
    SSIM~\cite{wang2004ssim} & 0.567 / 0.579 & 0.868 & 0.191 & 0.578 & 0.521 & 0.554 & 0.496 / 0.509 / 0.501 \\
    L1 & 0.577 / 0.608 & 0.799 & 0.323 & 0.690 & 0.609 & 0.696 & 0.507 / 0.479 / 0.504 \\
    PSNR & 0.601 / 0.609 & 0.810 & 0.282 & 0.686 & 0.604 & 0.707 & 0.514 / 0.503 / 0.502 \\
    LPIPS~\cite{zhang2018lpips} & 0.597 / 0.666 & 0.914 & 0.486 & 0.812 & 0.692 & 0.744 & 0.562 / 0.556 / 0.565 \\
    UFM~\cite{zhang2025ufm} + LPIPS & 0.565 / 0.611 & 0.855 & 0.362 & 0.937 & 0.822 & 0.896 & 0.587 / 0.627 / 0.582 \\
    DINOv3~\cite{simeoni2025dinov3}, per cell & 0.623 / 0.671 & \textbf{0.927} & 0.409 & 0.802 & 0.757 & 0.773 & 0.525 / 0.515 / 0.534 \\
    DINOv3, garment cosine$^\dagger$ & 0.537 & -- & -- & -- & -- & -- & 0.530 / 0.503 / 0.515 \\
    DreamSim~\cite{fu2023dreamsim}$^\dagger$ & 0.566 & -- & -- & -- & -- & -- & 0.630 / 0.533 / 0.554 \\
    Qwen3-VL-8B judge~\cite{bai2025qwen3vl}$^\dagger$ & 0.545 & -- & -- & -- & -- & -- & \textbf{0.696} / 0.609 / 0.607 \\
    \midrule
    \ours\ (ours) & \textbf{0.711} & 0.899 & \textbf{0.512} & \textbf{0.960} & \textbf{0.976} & \textbf{0.989} & 0.654 / \textbf{0.740} / \textbf{0.616} \\
    \bottomrule
  \end{tabular}
  \caption{\textbf{Does \ours\ detect and localize garment errors?} Left: 919 held-out synthetic pairs (514 edited, 405 clean); for map-based baselines, detection uses the region mean / the worst $\sim$2\% (\ours's pooling). Right: real try-on renders of an original and an edited flat-lay (OOTD-DC on Dress Code; HR-VITON and OOTD-HD on unseen VITON-HD). $^\dagger$No map, so whole-image only. Bold: best per column.}
  \label{tab:validity}
\end{table*}

Table~\ref{tab:validity} summarizes results.  Note \ours\ outperforms all baselines at detection, at pointing and on real try-on renders, suggesting strong
quantitative support for the method; on the near-aligned synthetic pairs, LPIPS and DINOv3 localize slightly better by cell AUROC.  The relatively poor performance of standard metrics at identifying problem images
appears to be caused by their sensitivity to alignment; for example, for accurate try-ons,
edge density alone predicts the SSIM penalty (Spearman 0.83): SSIM mostly measures how busy a garment is.  Further
information in supplementary.
\label{sec:ablations}

\begin{table}[t]
  \centering
  \footnotesize
  \setlength{\tabcolsep}{2pt}
  \begin{tabular}{lcccccc}
    \toprule
    & \multicolumn{2}{c}{919 pairs} & \multicolumn{3}{c}{Real renders} & Sham \\
    \cmidrule(lr){2-3}\cmidrule(lr){4-6}
    Variant & Det. & Point. & DC & HR & OD-HD & paste \\
    \midrule
    \ours, full (6+3 seeds) & \textbf{0.711} & 0.512 & 0.960 & 0.976 & 0.989 & \\
    \quad mean over $A$ & 0.650 & & & & & \\
    \quad bad-area count & 0.683 & & & & & \\
    \quad 99.9th percentile & 0.706 & & & & & \\
    \quad one model, both maps & 0.660 & & & & & \\
    \midrule
    \ours, 2 seeds per expert & 0.706 & 0.535 & 0.960 & 0.976 & 0.992 & 0.1 / 2.5 \\
    \quad without C1--C3 & 0.808 & 0.737 & 0.953 & 0.953 & 0.962 & 3.9 / 4.7 \\
    \midrule
    Top-5 candidates$^\ast$ & 0.622 & \textbf{0.488} & -- & \textbf{0.917} & \textbf{0.942} & \\
    \quad single UFM match$^\ast$ & 0.631 & 0.451 & -- & 0.858 & 0.909 & \\
    \bottomrule
  \end{tabular}
  \caption{\textbf{Ablations.} Detection AUC and pointing on the 919 synthetic exact-label pairs; site-paired AUC on the real renders of Table~\ref{tab:validity} (DC, HR, OD-HD as in Table~\ref{tab:validity}); sham paste = rise of $p$ ($\times 100$) under a paste that changes nothing (GT / try-on side; lower is better). Indented rows change one choice of the row above; the middle block uses two seeds per expert. $^\ast$Fold-0 and fold-1 models only (each trained without its fold), scored on those folds' 379 pairs, hence lower than the rows above.}
  \label{tab:ablations}
\end{table}

\textbf{Ablations:} Table~\ref{tab:ablations} shows that the score summary matters: averaging the worst $\sim$2\% of the
map (AUC $0.711$) beats the plain mean over the agnostic area ($0.650$), the bad-area count
($0.683$) and the 99.9th percentile ($0.706$). Two experts beats one model that outputs both
maps ($0.711$ vs.\ $0.660$). Top-5 candidates help on real renders, where details shift (site-paired AUC $0.858 \to 0.917$ and $0.909 \to 0.942$), but not on the near-aligned synthetic pairs. Without the anti-shortcut controls (C1--C3), the network learns to spot edit marks: it scores higher on synthetic pairs but fires on sham pastes and loses accuracy on real renders (Appendix~\ref{app:exp}). Further ablations in supplementary. \textbf{Cost.} Scoring one try-on takes about 1.4\,s on a single RTX~5090 with our current code.

\dafignore{The middle block of Table~\ref{tab:ablations} removes the anti-shortcut controls, with the same two seeds per expert as the reference row. \textbf{The anti-shortcut controls matter most, and in a telling way.} Without C1--C3, the scores on our synthetic pairs jump (detection $0.808$, pointing $0.737$): these pairs are made with the same editing pipeline, and the network has learned to spot editing marks. The sham audit exposes this: a paste that changes nothing now raises $p$ by $3.9$ points on the GT side (from $0.1$) and $4.7$ on the try-on side (from $2.5$), and on real renders, which carry no editing marks, the site-paired AUC falls on both VITON-HD sets ($0.953$ and $0.962$, from $0.976$ and $0.992$). Judged by synthetic pairs alone, the cheating model would look best; the controls and the real-render test are what keep \ours\ honest. Removing the reliability map $R_E$ or the $(T, T)$ self-comparison changes the scores much less; both help slightly on busy garments, within noise (Appendix~\ref{app:abl}).}

\dafignore{This includes UFM matching in both directions and all nine decoders of the two ensembles (six GT-side, each with its $(T, T)$ pass, and three try-on-side); $R_E$ is computed once per garment. Each decoder has 5.2\,M trainable parameters; every backbone (DINOv3, VGG, UFM) is frozen and public.}

\label{sec:benchsetup}

\begin{figure*}
  \centerline{
    \includegraphics[width=0.95\linewidth]{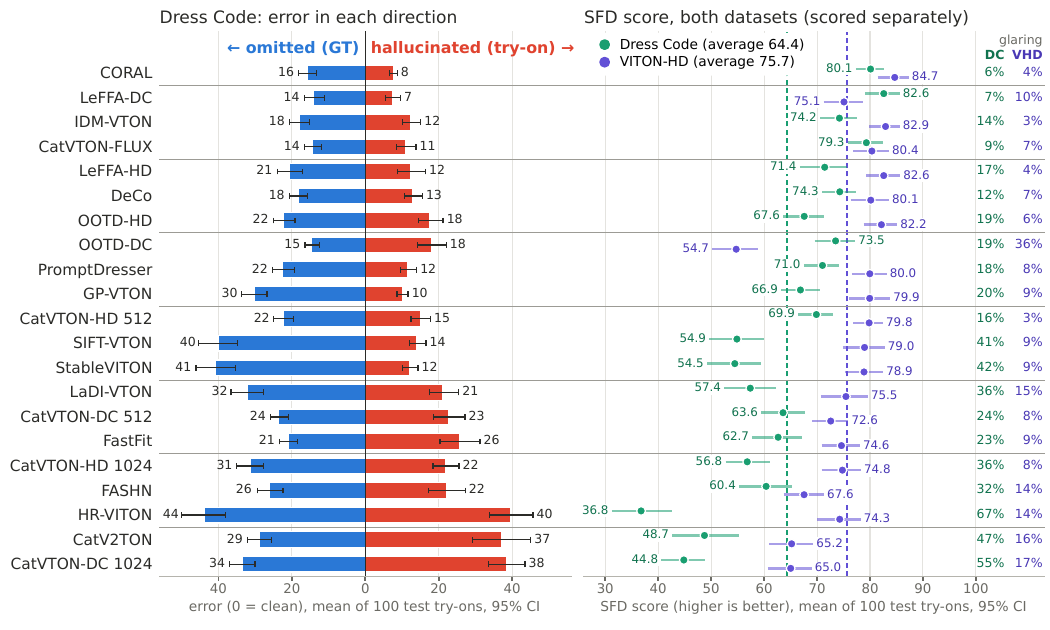}
    }
  \caption{Detailed evaluation of 16 models in a total of 21 configurations shows that omission errors tend to exceed hallucination errors and that model performance varies widely.
{\bf Left} compares omissions to hallucinations for Dress Code (VITON-HD: Appendix Fig.~\ref{fig:benchdirsall}).
Blue (left): omission error (garment parts missing from the try-on, on the GT). Red (right): hallucination error (content that does not belong, on the try-on). Mean over 100 test try-ons, 95\% CI; 0 = clean. {\bf Right} shows overall model performance, using mean \ours\ score per model over its 100 test try-ons, both datasets on one axis (teal: Dress Code, violet: VITON-HD; 95\% CI; dashed lines are the dataset averages; the datasets are never averaged together). {\bf Far right:} the share of try-ons with a glaring error (Dress Code ; VITON-HD). Shared rows trace low scores to their cause: on Dress Code, SIFT-VTON and StableVITON mostly omit, while CatV2TON and CatVTON-DC 1024 lean to hallucination. Dress Code is harder for 19 of 21 configurations, likely because its garments carry about twice the fine detail (Appendix~\ref{app:bench}).}
  \label{fig:benchboth}
\end{figure*}

\dafignore{
\begin{figure*}[tp]
  \centering
  \begin{minipage}[t]{0.49\textwidth}\centering
    \includegraphics[width=\linewidth]{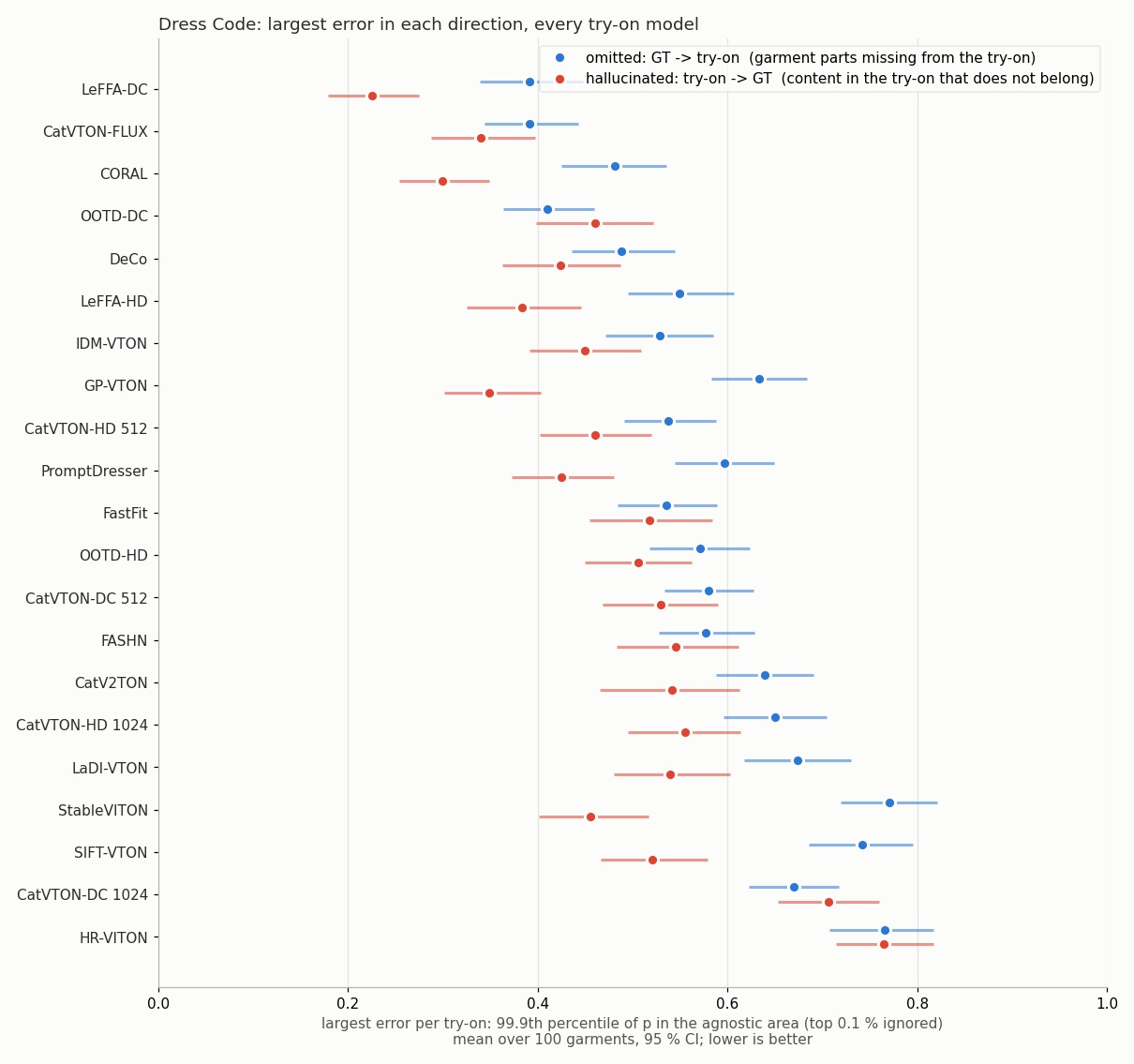}\\{\small (a) Dress Code}
  \end{minipage}\hfill
  \begin{minipage}[t]{0.49\textwidth}\centering
    \includegraphics[width=\linewidth]{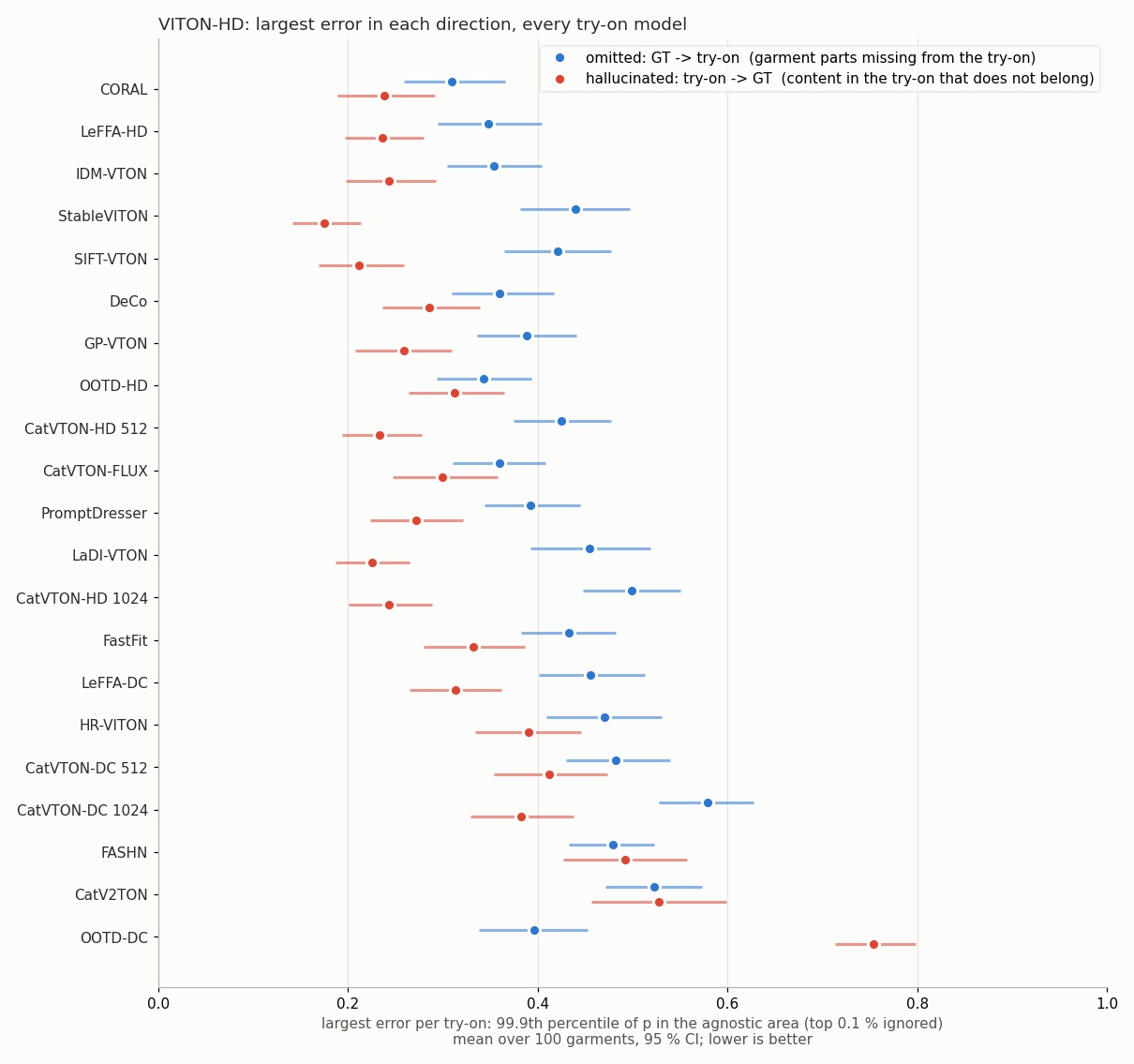}\\{\small (b) VITON-HD}
  \end{minipage}
  \caption{\textbf{Where each model's worst error comes from.} Two dots per model: blue is the omitted side (garment parts missing from the try-on), orange the hallucinated side (content that does not belong). Each value is the single worst spot of the error map, the 99.9th percentile of $p$ inside the agnostic area, averaged over the model's 100 test try-ons (95\% CI; lower is better). Figures~\ref{fig:benchdirs} and~\ref{fig:benchdirsall} average the worst $\sim$2\% of the area instead.}
  \label{fig:largest}
\end{figure*}
}

\paragraph{Try-on models.} We benchmark 16 public try-on models in 21 configurations: CatVTON~\cite{chong2025catvton} (Dress Code and VITON-HD checkpoints, each at its native $512$\,px and at $1024$\,px, named e.g.\ CatVTON-DC 512 and CatVTON-DC 1024), CatVTON-FLUX~\cite{nftblackmagic2024catvtonflux}, CatV2TON~\cite{chong2025catv2ton}, CORAL~\cite{kim2026coral}, DeCo~\cite{na2026decovton}, FASHN VTON v1.5~\cite{bochman2026fashnvton}, FastFit~\cite{chong2025fastfit}, GP-VTON~\cite{xie2023gpvton}, HR-VITON~\cite{lee2022hrviton}, IDM-VTON~\cite{choi2024idmvton}, LaDI-VTON~\cite{morelli2023ladivton}, LeFFA~\cite{zhou2025leffa} (two checkpoints), OOTDiffusion~\cite{xu2025ootdiffusion} (two checkpoints), PromptDresser~\cite{kim2025promptdresser}, SIFT-VTON~\cite{takemoto2026siftvton} and StableVITON~\cite{kim2024stableviton}. ``-DC''/``-HD'' name a checkpoint's training dataset; every configuration runs on both datasets.

\dafignore{\paragraph{How each model was run.} Every model runs from its public code and checkpoint, pinned to a fixed commit, with the sampling settings of its release (the diffusion models use 20--50 denoising steps) at its native resolution, from $512 \times 384$ to $1024 \times 768$; every output is resized to $768 \times 1024$. For a given test example, all models receive the same inputs: the person photo, the flat-lay, one shared agnostic mask built from the human-parsing map and the pose keypoints, the DensePose, parsing and pose maps where a model needs them, and a fixed random seed per garment. LeFFA's Dress Code checkpoint uses its own mask recipe; it is still scored over the same region $A$ as every other model.}

\paragraph{Data and scoring.} Each dataset contributes the same 100 paired test try-ons to every configuration (Dress Code: held-out garments scored out-of-fold; VITON-HD: drawn at random with a fixed seed). Every try-on is scored on the same $512 \times 512$ garment window as its GT photo; a model's result is its mean over the 100 try-ons (95\% CI), per dataset. Details: Appendix~\ref{app:bench}.

\label{sec:benchmark}

Figure~\ref{fig:benchboth} shows the results for the 21 configurations on both datasets (100 test try-ons each); Appendix~\ref{app:dots} gives the same scores as bars, per dataset, and the full per-try-on distributions.

\paragraph{Findings} (full numbers in Appendix~\ref{app:bench}).
\textbf{Dress Code is the harder test:} average score 64.4 vs.\ 75.7 on VITON-HD, glaring errors 27\% vs.\ 10\%.
\textbf{Checkpoints usually do best on their own dataset}, e.g.\ LeFFA-DC 82.6 vs.\ 75.1 and LeFFA-HD 71.4 vs.\ 82.6.
\textbf{CatVTON drops above its native 512\,px:} on Dress Code, 56.8 vs.\ 69.9 (HD) and 44.8 vs.\ 63.6 (DC).
\textbf{Omission errors usually exceed hallucination errors} (17 of 21 configurations on Dress Code, 20 of 21 on VITON-HD); the exception, OOTD-DC on VITON-HD (15 vs.\ 41), invents content on garments it was not trained on.

\paragraph{Would popular existing metrics pick the same model?} Not reliably: \ours\ rankings agree only weakly with SSIM (Kendall $\tau$ 0.26 / 0.37 on Dress Code / VITON-HD) and PSNR; on VITON-HD, SSIM would pick GP-VTON (8th by \ours) and PSNR StableVITON (11th; Appendix~\ref{app:bench}).

\begin{figure}
  \centerline{
    \includegraphics[width=0.45\textwidth]{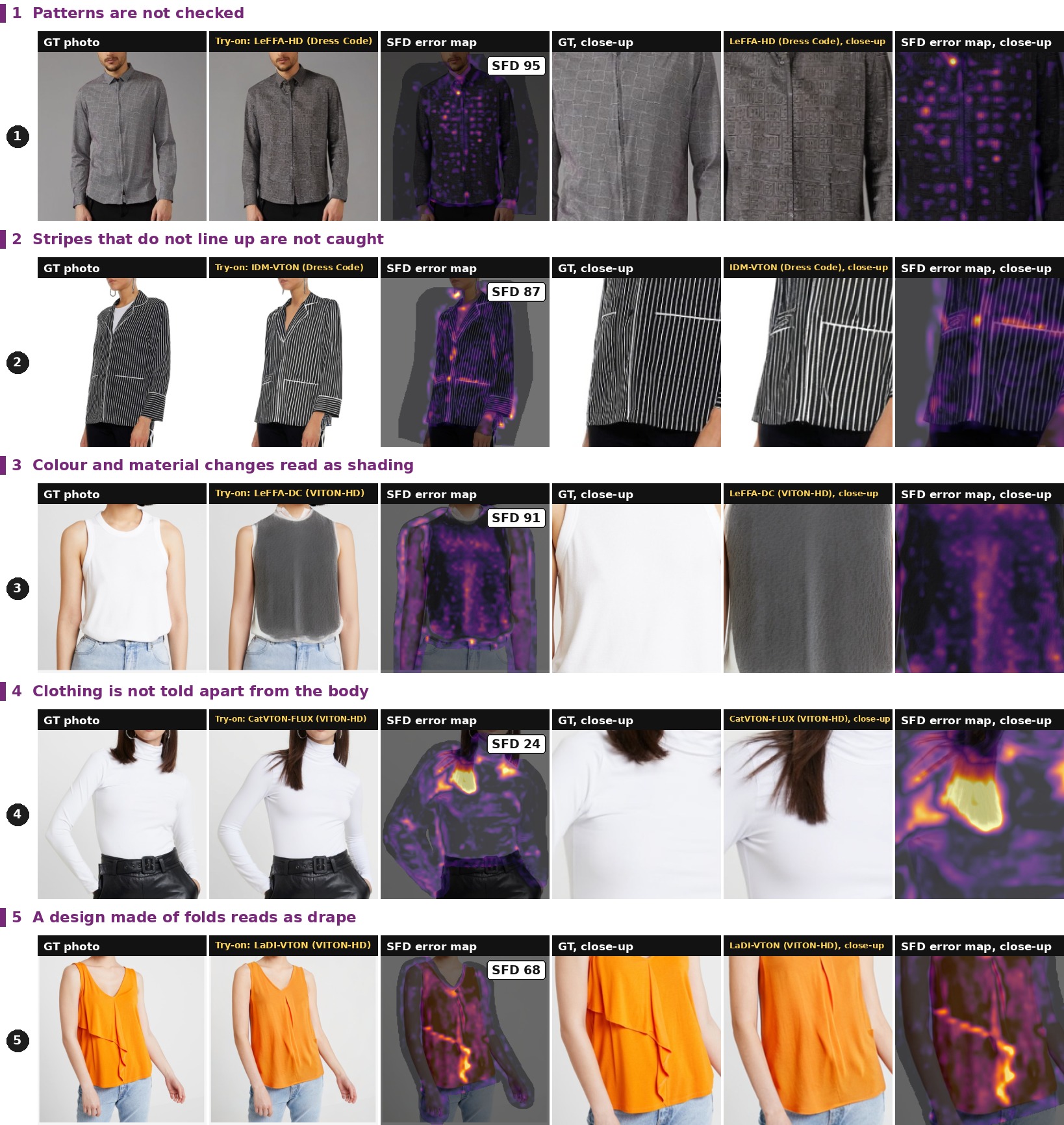}
    }
  \caption{\textbf{Where \ours\ fails.} One row per failure type. Each row: GT photo, try-on (model and dataset on top), the SFD error map with its score, and close-ups of the GT, the try-on and the map at the failure. A redrawn pattern (1), misaligned stripes (2) and a colour and material change (3) score high; hair over the chest raises a false alarm (4); a ruffle replaced by folds (5) is only partly marked.}
  \label{fig:failures}
\end{figure}

\section{Limitations}
\label{sec:limitations}


Figure~\ref{fig:failures} shows where \ours\ falls short. In rows 1, 2, 3 and 5 the try-on is visibly a different garment, yet \ours\ scores it 68--95, because the change is spread over the whole garment or hidden in texture, colour or folds; in row~4 the garment is right but the map fires on hair. All five trace back to two choices: \ours\ compares small local patches, and it learns only the errors we can synthesize.  Errors include:
\textbf{pattern problems} (row 1): on a dense print every cell finds a look-alike nearby, and no training edit redraws a pattern;
\textbf{stripe problems} (row 2): drape shifts of up to about 14\,px mean SFD does not count a stripe moved by half a period, nor a small shift of an element together with its cloth;
\textbf{shading confusion} (row 3): \ours\ is largely shading invariant, meaning (say) grays and whites are muddled (a median CIE-Lab check would cover this case);
\textbf{body confusion} (row 4): hair falling differently raises a false alarm (human-parsing masks should remove hair and skin);
\textbf{design-fold ambiguity} (row 5): a ruffle can be interpreted as garment drape, leading to a false negative.
In each case, there are plausible improvements. Details: Appendix~\ref{app:fail}.

\section{Conclusion}
\label{sec:conclusion}

Standard try-on metrics are near chance at telling a faulty try-on from a faithful one, and they penalize harmless drape and lighting changes as heavily as a missing logo. \ours\ asks whether the try-on shows \emph{the same garment}: it points at the buttons, logos and panels a try-on got wrong and says whether they were omitted or hallucinated, without human, VLM or try-on labels. On 21 configurations of 16 public models it shows that try-on models mostly omit details, that Dress Code remains far from solved, and that popular metrics would often pick a different model.

\ours\ is also light: $5.2$\,M trainable parameters per ensemble member on frozen public backbones, and about $1.4$\,s per try-on on one GPU, where recent garment-fidelity evaluators rely on an 8B fine-tuned VLM~\cite{zhang2026dat} or commercial VLM judges~\cite{li2026openvtonbench,kim2026coral}.

Try-on models are trained with L1 and L2 losses, which punish harmless drape shifts and barely register a dropped button; \ours\ measures what they should optimize instead, and we see it as their replacement. It can already serve as a reward for preference or reinforcement fine-tuning~\cite{wallace2024diffusiondpo,black2024ddpo} and for best-of-$N$ selection; using its map as a per-pixel loss needs a differentiable top-5 selection and faster scoring. The other next steps are subtle silhouette changes, repeated patterns such as stripes (Section~\ref{sec:limitations}), and colour shifts.

{\small
\bibliographystyle{ieeenat_fullname}
\bibliography{references}
}

\clearpage
\onecolumn
\setcounter{figure}{0}\setcounter{table}{0}\setcounter{equation}{0}
\renewcommand{\thefigure}{S\arabic{figure}}\renewcommand{\theHfigure}{S\arabic{figure}}
\renewcommand{\thetable}{S\arabic{table}}\renewcommand{\theHtable}{S\arabic{table}}
\renewcommand{\theequation}{S\arabic{equation}}\renewcommand{\theHequation}{S\arabic{equation}}
\begin{center}
  {\Large \textbf{Supplementary Material}}
\end{center}
\vspace{1em}
\appendix
\section*{Appendix}
\addcontentsline{toc}{section}{Appendix}

\section{Method details}
\label{app:details}

\paragraph{Inputs and GT reliability.} Scoring a try-on takes the GT photo $T$, flat-lay $E$, try-on image $V$, garment mask, and agnostic mask, all as $512 \times 512$ crops of the same window around the garment. Once per garment, we densely match $T$ to $E$ using RoMa~v2~\cite{edstedt2026romav2}, fit a robust global affine transform to confident in-garment matches, retain consistent inliers, and smoothly interpolate the rest into a per-pixel warp that maps the flat-lay onto the body. We then compute fine-detail contrast---high-pass lightness energy normalized by its $90$th percentile inside the garment---on $T$ ($c_T$) and on the aligned flat-lay ($c_E$, dilated by $13$\,px to tolerate minor misalignment), and $R_E = 1 - \max(0,\, c_T - c_E)$ (Section~\ref{sec:matching}). $R_E$ is given to the GT-side tokens.

\paragraph{Cell tokens.} We pack each $8 \times 8$\,px matching cell into a token for relational
comparison. Cell tokens are a sum of three embeddings:
(i)~\emph{Appearance}, projecting frozen DINOv3 ($2048$-d) and VGG layer-$4$ ($256$-d) features alongside three
auxiliary channels (a pooled reliability map $R_E$, flat-lay coverage, and a GT/try-on indicator; on $V$, $R_E$ is $1$ and coverage $0$),
followed by layer normalization and 2D sine-cosine positional encodings; (ii)~\emph{Matching evidence}, passing the five
candidate descriptors, cell no-match probability, total match probability, and incoming match mass from the other image
through a two-layer MLP; and (iii)~\emph{Comparison cues}, passing $17$ deterministic features through a two-layer MLP:
match crowding, $R_E$-weighted GT detail left unmatched by UFM, VGG layer-$2$ variance ratios over $16$\,px and $32$\,px
windows (at the match and at the same coordinate), smoothed CIE-Lab differences (at the match, at the same coordinate,
and the garment median), and signed distance to the GT garment boundary (at the same coordinate and at the match). No
object class labels or generator identifiers are ever used.

\paragraph{Data and splits.} \ours\ trains exclusively on real garment photographs, partitioned into disjoint folds so that every benchmark garment is evaluated without data leakage. We use $505$ Dress Code~\cite{morelli2022dresscode} upper-body garments and $100$ ViViD~\cite{fang2024vivid} garment videos, each providing a worn GT photo $T$, flat-lay product photo $E$, garment mask, and agnostic mask. The $255$ Dress Code garments that can appear in the benchmark are split into $5$ folds (the other $250$ are used for training only), so each benchmark garment is scored strictly out-of-fold by checkpoints that never saw it during training. No VITON-HD~\cite{choi2021vitonhd} garments are used in training, keeping VITON-HD a fully unseen test benchmark; a VITON-HD garment is scored by the models of one fold, chosen by its ID.

\paragraph{Top-5 candidates.} UFM-Base~\cite{zhang2025ufm} (frozen) runs in both directions between $T$ and $V$; sampled on the $64 \times 64$ grid of $8 \times 8$\,px cells, it predicts each cell $i$'s landing coordinate $u_i$ in the other image and its visibility confidence. UFM's landing is slot $0$; the four other slots are the strongest local maxima of
\begin{equation}
  \begin{aligned}
    s(i, j) &= a(i, j) - \frac{\Vert x_j - u_i\Vert}{96},\\
    a(i, j) &= \tfrac{1}{3}\big(\cos_{\text{DINOv3}} + \cos_{\text{VGG-4}} + \cos_{\text{VGG-2}}\big)
  \end{aligned}
  \label{eq:top5}
\end{equation}
over cells $j$ (with center $x_j$) of the other image within $\pm 96$\,px of $u_i$. Here $a(i, j)$ averages the cosine similarities of the frozen RoMa~v2 features of cells $i$ and $j$: DINOv3~\cite{simeoni2025dinov3} (what the part is) and VGG~\cite{simonyan2015vgg} layers $4$ and $2$ (texture and fine edges); the distance term prefers candidates near UFM's landing. Cells within $8$\,px of $u_i$ are excluded and only $3 \times 3$ grid maxima are kept, so the four alternatives are spatially distinct (unfilled slots fall back to $u_i$). For each candidate, the token receives its spatial offset, match quality (confidence, spread, and validity), appearance similarity, and feature difference from cell $i$.

\paragraph{Relational network.} Tokens from both images pass through $4$ pre-norm transformer blocks (width $256$, $8$ heads), each applying within-image self-attention, shared-weight global cross-attention across all $4{,}096$ cells of the other image, and an MLP ($256 \to 1024 \to 256$). Cross-attention logits receive an additive bias $k \max(-8,\, \log p_{\text{UFM}})$ with a learnable scalar $k$, guiding attention toward the UFM landing without blocking distant matches. Output tokens are reshaped to $64 \times 64$, bilinearly upsampled to $256 \times 256$, and concatenated with VGG layer-$2$ features ($1 \times 1$-projected to $32$ channels); a $3 \times 3$ convolution ($64$ channels), GELU, and $1 \times 1$ convolution then output a logit per pixel. All backbones remain frozen; each decoder has $5.2$\,M trainable parameters.

\paragraph{Score.} With the map $p$ of Section~\ref{sec:network}, upsampled to $512 \times 512$,
\begin{equation}
  \begin{aligned}
    e &= \operatorname{mean}\big\{\, p(x) : x \in A,\ P_{98}(p) \le p(x) \le P_{99.8}(p) \,\big\},\\
    q &= 100\,(1 - e),
  \end{aligned}
  \label{eq:score}
\end{equation}
where $P_{k}(p)$ is the $k$th percentile of $p$ over $A$. The omission and hallucination scores apply the same formula to $\sigma(\ell_T)$ over $A$ on $T$ and to $\sigma(\ell_V)$ over $A$ on $V$.

\paragraph{Figure~\ref{fig:method}, step by step.} The figure follows one real try-on (LeFFA-HD on Dress Code: the ARMANI EXCHANGE text is omitted and a small badge is hallucinated). \textbf{1~Precompute}, once per garment: RoMa~v2 aligns the flat-lay $E$ to the GT photo $T$, giving the GT reliability map $R_E$ that marks folds and shadows (Section~\ref{sec:matching}). \textbf{2~Match}, for each try-on, in both directions: every $8 \times 8$\,px cell of $T$ gets five candidate matches in $V$, and every cell of $V$ five in $T$: the UFM-Base landing (slot~0, always kept) and the four best look-alike cells near it. \textbf{3~Encode}: a frozen encoder (DINOv3 and VGG features, the same weights for both images) and the matches, together with comparison cues and $R_E$, give one token per cell for each direction. \textbf{4~Decode}: two independent decoders with the same design (self- and cross-attention blocks, then upsampling with VGG-2 features and a small convolutional head), trained separately. \textbf{5~Both sides}: the GT-side decoder marks missing detail on the GT photo ($\ell_T$, blue), the try-on-side decoder added detail on the try-on ($\ell_V$, red). \textbf{6~Combine}: the missing-detail map is carried onto the try-on and fused with the added-detail map into the \ours\ error map (Section~\ref{sec:network}); this try-on scores 9.7 / 100 (Eq.~\ref{eq:score}, Appendix~\ref{app:details}).

\paragraph{Recipe, in full.} \textbf{Required:} tuples of (person photo, flat-lay, GT photo). (1)~Apply the VTON to obtain (VTON image, flat-lay, GT photo). (2)~Run \ours\ on each try-on ($\sim$1.4\,s on one GPU) to produce an omission map, a hallucination map, the \ours\ error map, a garment fidelity score, a bad-area count and a score per match direction. (3)~Report the mean fidelity score with its 95\% interval and the fraction of try-ons without a glaring error, per dataset. \textbf{Interpreting results:} Compare the overall, omission and hallucination scores. Error maps of low-scoring try-ons identify the exact buttons, logos and panels your model got wrong.

\paragraph{Score summary, in full.} Ablation studies show that this tail mean separates faithful from other try-ons best
(Section~\ref{sec:ablations}). Because $q$ looks only at the worst $\sim 2\%$ of the region, it measures how confident
\ours\ is that at least one garment error is present, not how large the error is: a single missing chest logo and an
invented pair of sleeves can both score below 10.   Any try-on with at least $1000$ pixels where a smoothed version of
$p(\vect{x})$ is greater than $0.5$ is a \emph{glaring error}. Each try-on model is then scored per dataset, never
pooling datasets, by its mean score $q$ ($95\%$ bootstrap CI, $2{,}000$ resamples), its share of try-ons without a
glaring error, and its mean omission and hallucination scores.

\paragraph{Synthetic families.} \textbf{Clean pairs:} drape warps $E$ onto the person with an added smooth perturbation (a broad $2$--$12$\,px shift plus a fine $0.5$--$2.5$\,px ripple, tapering to zero outside the garment); lighting re-warps $T$ by $2$--$5$\,px while scaling lightness by a smooth random field ($\pm 3$--$10\%$) and shifting white balance by up to $\pm 1.5$ CIE-Lab units; pose and folds use another frame of the same ViViD clip. \textbf{Problem pairs:} omissions replace $1$--$3$ elements with plain cloth from the same garment, fully or partially faded ($50$--$90\%$ strength), labelled on $T$; insertions place a copy of one of the garment's own elements on plain cloth, or a soft blemish beside the garment, labelled on $V'$; movements compress one gap in a row of three or more elements by $55$--$85\%$ and slide the following elements along (or apply a local pinch or slide where no row exists), labelled at the old positions on $T$ and the new ones on $V'$; design changes replace a collar, sleeve, hem, or print zone from another training-only garment, turn a round neck into a V-neck, rescale or rotate a print in place, or raise ($8$--$16\%$ of garment height) or slant the hem, labelled where visibly altered. \textbf{Controls:} sham edits shift plain cloth in the VAE latent or paste it onto same-colour plain cloth; matched edits apply one problem-pair edit to both images; trace-free omissions add $1$--$3$ elements to $T'$ and keep $V'$ untouched.

\paragraph{Loss and regularization.} Both experts minimize class-balanced binary cross-entropy,
\begin{equation}
  \mathcal{L} = \frac{1}{|Y_1|}\sum_{x \in Y_1} -\log p(x) + \frac{1}{|Y_0|}\sum_{x \in Y_0} -\log\big(1 - p(x)\big),
  \label{eq:loss}
\end{equation}
over defective ($Y_1$) and clean ($Y_0$) pixels (ignored pixels are skipped), where $p = \sigma(\ell_T)$ on $T'$ for the GT-side expert and $p = \sigma(\ell_V)$ on $V'$ for the try-on-side expert; the hardest $5\%$ of clean pixels get extra weight. During training, both experts zero the colour inputs on $50\%$ of pairs, so the model judges structure rather than colour, and drop $30\%$ of the single-image appearance channels of each token, so the model must rely on the other image; the GT-side expert also zeroes the DINOv3 features of both images on $40\%$ of steps. We inject GLASS-style~\cite{chen2024glass} feature-space hard negatives into the matching evidence on every fourth clean pair, and apply random shifts, scaling, and independent colour jitter to both images. Each expert is trained per fold with its own seeds: the GT-side expert for $2{,}000$ steps with the $(T, T)$ self-comparison, the try-on-side expert for $1{,}000$ steps.

\section{Why two directions}
\label{app:dirs}

\begin{figure}[tbp]
  \centering
  \includegraphics[width=0.92\textwidth]{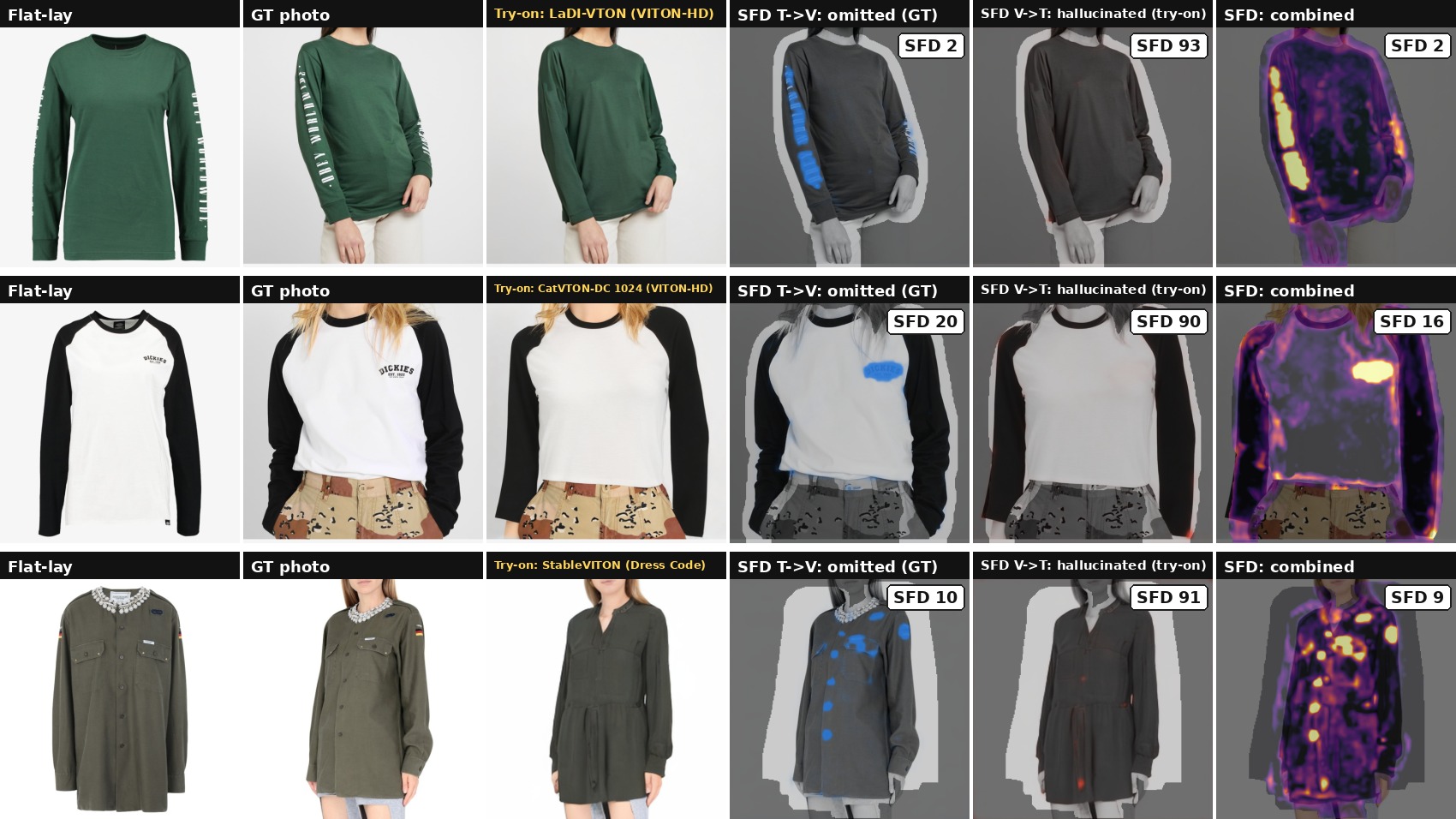}
  \caption{\textbf{Omissions, found by the GT-side map.} Each row: flat-lay, GT photo, try-on (model and dataset on top), the omission map on the GT (blue), the hallucination map on the try-on (red) and the combined map, each with its score (100 = clean). LaDI-VTON (VITON-HD) leaves out the stitched lettering down the sleeve; CatVTON-DC 1024 (VITON-HD) erases the Dickies chest logo; StableVITON (Dress Code) leaves out the buttons, flap pockets, name patch, crystal collar and shoulder flag. The hallucination map stays clean.}
  \label{fig:dirs_om_all}
\end{figure}

\begin{figure}[tbp]
  \centering
  \includegraphics[width=0.92\textwidth]{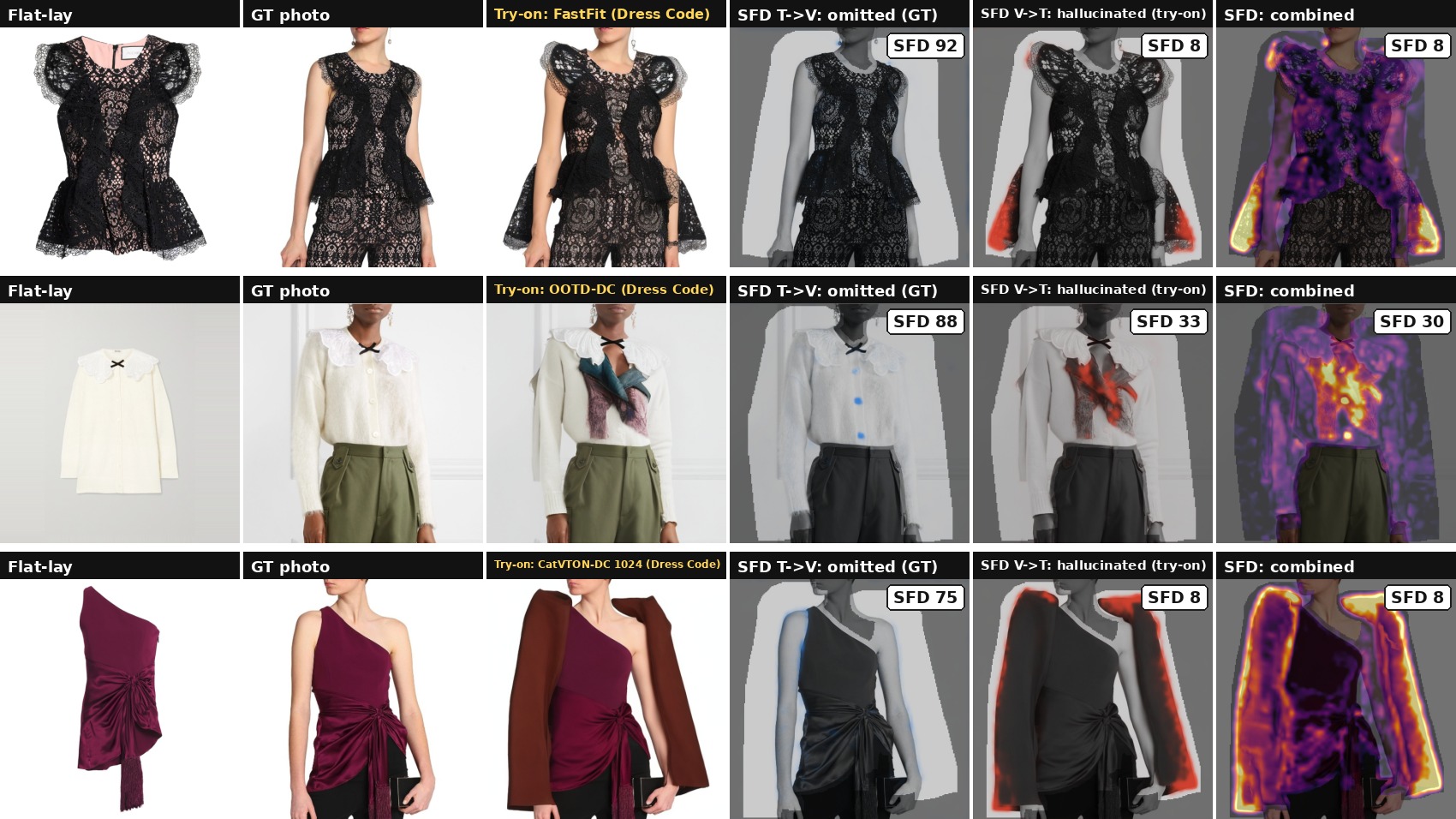}
  \caption{\textbf{Hallucinations, found by the try-on-side map.} Same layout. FastFit (Dress Code) invents lace bell flares at both forearms; OOTD-DC (Dress Code) invents a teal and pink fur-like patch over the chest of a cream cardigan; CatVTON-DC 1024 (Dress Code) invents two cape-like sleeves on a one-shoulder top. The omission map stays mostly clean.}
  \label{fig:dirs_ha_all}
\end{figure}

Comparing the GT photo against the try-on ($T \to V$) asks, for every part of the real garment, whether it made it into the try-on, so it catches omissions. Comparing the try-on against the GT ($V \to T$) asks, for every part of the try-on, whether the real garment has it, so it catches hallucinations. Neither direction sees the other's errors: the GT-side map detects omissions with an AUC of 0.72 but is at chance on additions (0.48), and the try-on-side map detects additions with 0.83 but omissions with only 0.62. Figures~\ref{fig:dirs_om_all} and~\ref{fig:dirs_ha_all} show both cases on real try-ons (three examples each; Figures~\ref{fig:omission} and~\ref{fig:hallucination} show two of each). Many real errors are both at once: when an element is moved, the GT side marks where it was and the try-on side marks where it went; when a part is redesigned, the original detail is missing and a new one is invented. Combining the two maps catches these better than either alone.

\section{Experiment details}
\label{app:exp}

\textbf{Baselines.} SSIM~\cite{wang2004ssim}, PSNR, L1 and LPIPS~\cite{zhang2018lpips} on the same region, each
summarized both by its mean and by our worst-$\sim$2\% pooling; LPIPS after warping $T$ onto $V$ with the same UFM
correspondence that \ours\ uses (UFM + LPIPS), which tests whether alignment alone fixes LPIPS; frozen
DINOv3~\cite{simeoni2025dinov3} features, as a per-cell $1 - \cos$ map and as one cosine between garment-averaged
features (as in OpenVTON-Bench~\cite{li2026openvtonbench}); DreamSim~\cite{fu2023dreamsim}; and a zero-shot VLM judge,
Qwen3-VL-8B~\cite{bai2025qwen3vl} (the base model that DAT~\cite{zhang2026dat} fine-tunes), asked whether the try-on
shows exactly the same garment design, scored by its probability of answering ``No''.

\textbf{Real try-on renders with exact labels.} Synthetic pairs could favour a metric trained on similar pairs, so we
also test on renders by real try-on models. We edit the flat-lay (e.g.\ remove a logo), let a try-on model render both
the original and the edited flat-lay for the same person, and the edited site is the exact label: OOTD-DC on held-out
Dress Code garments (27 sites) and, on unseen VITON-HD, HR-VITON (13 sites) and OOTD-HD (25 sites). A metric passes a
site if its map peaks higher inside the site on the render of the edited flat-lay than on the render of the original
(site-paired AUC). For metrics without a map we compare their whole-image score on the two renders (whole-image AUC),
and we report it for every method.

\textbf{Detection.} Every baseline is close to chance at detection, and \ours\ is clearly better than all of them (Table~\ref{tab:validity}): $0.711$ against at most $0.623$ for the baselines as usually summarized. Our pooling helps the feature maps too, yet \ours\ still leads LPIPS by $+0.044$ [$+0.009$, $+0.079$] and per-cell DINOv3 by $+0.040$ [$+0.007$, $+0.073$] (paired bootstrap, 95\% CI). Aligning first does not rescue LPIPS ($0.611$): alignment tells you where to compare, not whether a difference is harmless. DreamSim and the zero-shot VLM judge are near chance ($0.566$, $0.545$).

\textbf{Localization.} On these near-aligned synthetic pairs the twin differs from the GT mostly at the edit, so any difference map localizes well: LPIPS and DINOv3 reach a slightly higher cell AUROC than \ours\ ($0.914$, $0.927$ vs.\ $0.899$). \ours\ wins the pointing game ($0.512$; SSIM $0.191$, PSNR $0.282$): its single most confident spot is most often the error, while the worst spot of SSIM and PSNR is usually a misaligned edge.

\textbf{Real try-on renders.} On renders by real try-on models, \ours\ finds the edited detail at a site-paired AUC of $0.96$--$0.99$, including both try-on models on VITON-HD, which \ours\ never saw in training. The best baseline, UFM + LPIPS, reaches $0.94$ on Dress Code but only $0.82$ and $0.90$ on VITON-HD; plain LPIPS reaches $0.69$--$0.81$, and SSIM is near chance. Whole-image scores are much weaker for every method, because one changed logo barely moves a score over the whole garment; \ours\ is best on both VITON-HD sets, and the VLM judge on the Dress Code set.

\paragraph{Pixel metrics measure alignment, not garments.} Over the 2,100 real Dress Code try-ons, edge pixels are 15\% of the agnostic area but carry 39\% of the SSIM penalty and 44\% of the PSNR penalty. Shifting the GT photo itself by 2\,px makes SSIM rate it worse than 13\% of real try-ons, and 4\,px worse than 36\% (PSNR: 20\%), although nothing is wrong with it. Across faithful try-ons,

\paragraph{Anti-shortcut controls.} The middle block of Table~\ref{tab:ablations} removes the anti-shortcut controls, with the same two seeds per expert as the reference row. \textbf{The anti-shortcut controls matter most, and in a telling way.} Without C1--C3, the scores on our synthetic pairs jump (detection $0.808$, pointing $0.737$): these pairs are made with the same editing pipeline, and the network has learned to spot editing marks. The sham audit exposes this: a paste that changes nothing now raises $p$ by $3.9$ points on the GT side (from $0.1$) and $4.7$ on the try-on side (from $2.5$), and on real renders, which carry no editing marks, the site-paired AUC falls on both VITON-HD sets ($0.953$ and $0.962$, from $0.976$ and $0.992$). Judged by synthetic pairs alone, the cheating model would look best; the controls and the real-render test are what keep \ours\ honest. Removing the reliability map $R_E$ or the $(T, T)$ self-comparison changes the scores much less; both help slightly on busy garments, within noise (Appendix~\ref{app:abl}).

\paragraph{Cost.} Scoring one try-on takes about 1.4\,s on a single RTX~5090 with our current code. This includes UFM matching in both directions and all nine decoders of the two ensembles (six GT-side, each with its $(T, T)$ pass, and three try-on-side); $R_E$ is computed once per garment. Each decoder has 5.2\,M trainable parameters; every backbone (DINOv3, VGG, UFM) is frozen and public.

\paragraph{How each model was run.} Every model runs from its public code and checkpoint, pinned to a fixed commit, with the sampling settings of its release (the diffusion models use 20--50 denoising steps) at its native resolution, from $512 \times 384$ to $1024 \times 768$; every output is resized to $768 \times 1024$. For a given test example, all models receive the same inputs: the person photo, the flat-lay, one shared agnostic mask built from the human-parsing map and the pose keypoints, the DensePose, parsing and pose maps where a model needs them, and a fixed random seed per garment. LeFFA's Dress Code checkpoint uses its own mask recipe; it is still scored over the same region $A$ as every other model.

\paragraph{Table~\ref{tab:validity}, in full.} Left: 919 held-out exact-label pairs (514 edited, 405 clean). For map-based baselines, detection is given for two summaries of the map: region mean / mean of the worst $\sim$2\% (\ours's pooling). Right: renders by real try-on models of an original and an edited flat-lay (DC = Dress Code, held out; VHD = VITON-HD, never seen in training). Site-paired AUC compares the map inside each edited site on the two renders; whole-image AUC compares one score per render. $^\dagger$No spatial map, so only whole-image scores. Bold: best per column.

\paragraph{By edit type.} On the real renders (sites pooled over the three sets), \ours's site-paired AUC is $0.91$ for removed elements (20 sites), $0.99$ for added elements (32) and $0.93$ for moved elements (13), where an element is erased from its spot and re-inserted $14$--$26$\,px further along its row, as when a try-on model puts a button in the wrong place. The moved element is marked at its new spot (AUC $0.98$, 11 sites); the render left the old spot empty in only 2 cases, both marked. On the same sites UFM + LPIPS reaches $0.88$ / $0.92$ / $0.95$, LPIPS $0.65$ / $0.79$ / $0.85$ and DINOv3 $0.62$ / $0.88$ / $0.73$. A smooth shift that carries the surrounding cloth along is a different case: on the synthetic pairs, \ours\ does not separate an element slid by $8$--$16$\,px with its cloth (detection AUC $0.46$, 30 pairs) or a respaced button row ($0.29$, 7 pairs) from clean pairs, because clean drape moves cloth by similar amounts; on removed and added elements it reaches $0.73$ and $0.76$.

\paragraph{Table~\ref{tab:ablations}, in full.} Detection AUC and pointing on the 919 synthetic exact-label pairs; site-paired AUC on the real renders of Table~\ref{tab:validity} (DC = OOTD-DC on Dress Code, HR = HR-VITON and OD-HD = OOTD-HD on VITON-HD); sham paste = mean rise of $p$ ($\times 100$) inside a paste that changes nothing (GT side / try-on side; lower is better). Indented rows change one choice of the row above; the middle block compares models with the same two seeds per expert (removing $R_E$ or the self-comparison: Appendix~\ref{app:abl}). C1--C3: sham edits, matched edits and trace-free omissions. $^\ast$Six GT-side seeds whose fold-0 and fold-1 models exist (each trained without its fold; both maps from the GT-side expert), scored on those two folds' garments (379 pairs; too few Dress Code sites), hence lower than the full rows above.

\paragraph{Top-5 candidates.} Top-5 candidates matter where they were designed to: on real renders, where details shift,
they raise the site-paired AUC from $0.858$ to $0.917$ (HR-VITON) and from $0.909$ to $0.942$ (OOTD-HD), and they raise
pointing from $0.451$ to $0.488$; on the near-aligned synthetic pairs, detection is unchanged ($-0.010$ [$-0.028$,
  $+0.009$]).

\section{Benchmark details}
\label{app:bench}

\paragraph{Data.} Each dataset contributes the same 100 paired test try-ons to every configuration: the person photo, the flat-lay and the GT photo of that person wearing that garment. On Dress Code (upper body) these are 100 held-out garments, 20 from each cross-validation fold, each scored only by models that never saw it (Section~\ref{sec:garments}); on VITON-HD they are 100 test pairs drawn at random with a fixed seed. No try-on output was ever used in training.

\paragraph{Scoring.} Every try-on is cropped to the same $512 \times 512$ window around the garment as its GT photo and scored as in Section~\ref{sec:scoring}; a model's result is its mean over the 100 try-ons with a 95\% bootstrap CI, per dataset. We also compute SSIM, PSNR, L1 and LPIPS on the same try-ons to compare the rankings they produce.

\paragraph{Findings.}
\textbf{Dress Code is the harder test.} The average configuration scores 64.4 on Dress Code and 75.7 on VITON-HD, and 27\% vs.\ 10\% of its try-ons have a glaring error (Fig.~\ref{fig:benchboth}). LeFFA-DC (82.6), CORAL (80.1) and CatVTON-FLUX (79.3) lead on Dress Code; CORAL (84.7), IDM-VTON (82.9) and LeFFA-HD (82.6) on VITON-HD. \textbf{Checkpoints matter.} 19 of 21 configurations score higher on VITON-HD, and a checkpoint usually does best on the dataset it was trained on: LeFFA-DC 82.6 vs.\ 75.1, LeFFA-HD 71.4 vs.\ 82.6, OOTD-DC 73.5 vs.\ 54.7, OOTD-HD 67.6 vs.\ 82.2 (Fig.~\ref{fig:benchboth}). CatVTON's Dress Code checkpoint is the exception (CatVTON-DC 1024: 44.8 vs.\ 65.0; CatVTON-DC 512: 63.6 vs.\ 72.6). \textbf{Resolution matters.} CatVTON run at 1024\,px, above its native 512\,px, scores lower on Dress Code: 56.8 vs.\ 69.9 (VITON-HD checkpoint) and 44.8 vs.\ 63.6 (Dress Code checkpoint), and its share of try-ons with a glaring error rises from 16\% to 36\% and from 24\% to 55\%. Every output is scored on the same $512 \times 512$ garment window. \textbf{Omission errors usually exceed hallucination errors.} The omission error exceeds the hallucination error for 17 of 21 configurations on Dress Code and 20 of 21 on VITON-HD (Fig.~\ref{fig:benchboth}, left, and Fig.~\ref{fig:benchdirsall}). The exception is telling: OOTD-DC on VITON-HD has an omission error of 15 but a hallucination error of 41; it invents content on garments it was not trained on. The single worst spot of a try-on tells the same story (Appendix Fig.~\ref{fig:largest}): it is usually an omission, for 19 of 21 configurations on Dress Code (the exceptions are CatVTON-DC 1024 and OOTD-DC) and 18 of 21 on VITON-HD, and OOTD-DC on VITON-HD is again the clear exception (worst-spot $p$ of 0.40 omitted vs.\ 0.75 hallucinated, on a 0--1 scale).

\paragraph{Why is Dress Code harder?} 19 of 21 configurations score higher on VITON-HD (average 75.7 vs.\ 64.4). Three checks narrow down the reason. (1)~It is not our choice of garments: 64 of the 100 Dress Code garments are drawn uniformly from the Dress Code test split (the other 36 are development garments chosen for visible details), and on the random 64 alone the average is 65.3, with the same 19 of 21 configurations higher on VITON-HD. (2)~It is not mainly the training data: in the six cases where a model is tested on each dataset with a checkpoint trained on that dataset (GP-VTON, LaDI-VTON, LeFFA, OOTDiffusion, and CatVTON at 512 and 1024\,px), five still score lower on Dress Code (e.g.\ GP-VTON 66.9 vs.\ 79.9, CatVTON 512 63.6 vs.\ 79.8) and LeFFA ties (82.6 on both); the only two configurations that score higher on Dress Code, LeFFA-DC and OOTD-DC, are Dress Code checkpoints. (3)~Dress Code garments carry more fine detail: inside the garment, the mean high-pass lightness is $2.83$ vs.\ $1.38$ on VITON-HD, and 17.8\% vs.\ 7.8\% of pixels carry strong detail (Mann--Whitney $p = 0.002$). More detail gives a try-on more to get wrong, which we take as the likely reason; within a dataset, however, a garment's detail alone does not predict its score (Spearman $\rho \approx 0$), so other differences between the datasets (photography, poses, garment types) may contribute.

\paragraph{Would popular existing metrics pick the same model?} Not reliably. Across the 21 configurations, the ranking by \ours\ agrees only weakly to moderately with the rankings by the popular paired metrics: Kendall $\tau$ is 0.26 on Dress Code and 0.37 on VITON-HD for SSIM, 0.37 and 0.47 for PSNR, 0.49 and 0.52 for L1, and 0.63 and 0.67 for LPIPS. On Dress Code all four put the same model first as \ours\ (LeFFA-DC), but on VITON-HD SSIM would pick GP-VTON (8th by \ours), PSNR StableVITON (11th) and LPIPS LeFFA-HD (3rd). Per garment, the best of the 21 try-ons by one of these metrics is also the best by \ours\ only 11--42\% of the time on Dress Code and 12--27\% on VITON-HD. Since these metrics are close to chance at detecting garment errors (Section~\ref{sec:validity}), where they disagree with \ours\ they are not choosing by whether the garment was kept.

\section{Effect of $R_E$ and the self-comparison}
\label{app:abl}

\begin{table}[h]
  \centering
  \small
  \begin{tabular}{lccccccc}
    \toprule
    & \multicolumn{3}{c}{Detection AUC (919 pairs)} & & \multicolumn{3}{c}{Real renders, site-paired AUC} \\
    \cmidrule(lr){2-4}\cmidrule(lr){6-8}
    Variant (2 seeds per expert) & all & busy garments & plain garments & Pointing & OOTD-DC & HR-VITON & OOTD-HD \\
    \midrule
    \ours & 0.706 & \textbf{0.706} & 0.707 & \textbf{0.535} & 0.960 & 0.976 & 0.992 \\
    without $R_E$ & \textbf{0.707} & 0.685 & \textbf{0.720} & 0.523 & 0.952 & 0.982 & 0.990 \\
    without $(T, T)$ & 0.692 & 0.682 & 0.697 & 0.484 & \textbf{0.962} & \textbf{0.994} & 0.992 \\
    \bottomrule
  \end{tabular}
  \caption{Removing the GT reliability map $R_E$ or the $(T, T)$ self-comparison of the GT-side expert, with the same two seeds per expert. Busy garments: the third of the 100 held-out garments with the highest edge density inside the garment (271 pairs); plain: the other two thirds (648 pairs).}
  \label{tab:abl_app}
\end{table}

Both parts target busy garments: $R_E$ discounts GT detail that the flat-lay does not have (folds and shadows), and the self-comparison cancels what the GT alone would trigger (Section~\ref{sec:experts}). Table~\ref{tab:abl_app} shows that their measured effect is small. On busy garments, removing either lowers detection by about $0.02$ ($0.685$ and $0.682$ vs.\ $0.706$); on plain garments, removing $R_E$ is slightly better ($0.720$ vs.\ $0.707$). Removing the self-comparison also lowers pointing ($0.484$ vs.\ $0.535$), while the real-render scores barely move. Overall detection differences are within noise: without $(T, T)$, $-0.014$ [$-0.033$, $+0.005$]. The real-render test cannot show the main benefit of $R_E$: both renders share the same pose and folds, so there is nothing for it to discount.

\section{How often a model makes a glaring error}
\label{app:hist}

\textbf{What it shows.} One histogram per model of the bad area of its 100 try-ons: the number of pixels the SFD error map calls clearly wrong (smoothed $p > 0.5$) inside the agnostic area, on a log scale. Grey bars are below 1000\,px (no glaring error), amber bars are 1000\,px or more (glaring); the dashed line marks 1000\,px and the dotted line 1500\,px. The box in each panel gives the share of try-ons without a glaring error and the median bad area; panels are sorted by that share.
\textbf{How to read it.} The bar at the far left counts try-ons with nothing clearly wrong. A reliable model has a tall left bar and little amber; a model whose mass sits past the dashed line fails often and badly.
\textbf{What to take from it.} On Dress Code, 73\% of try-ons are free of glaring errors on average, from 33\% (HR-VITON, median 1{,}926\,px) to 94\% (CORAL). On VITON-HD the average is 90\%, from 64\% (OOTD-DC) to 97\%, and no model's median bad area exceeds 545\,px.

\begin{figure}[h]
  \centering
  \includegraphics[width=0.92\textwidth,height=0.8\textheight,keepaspectratio]{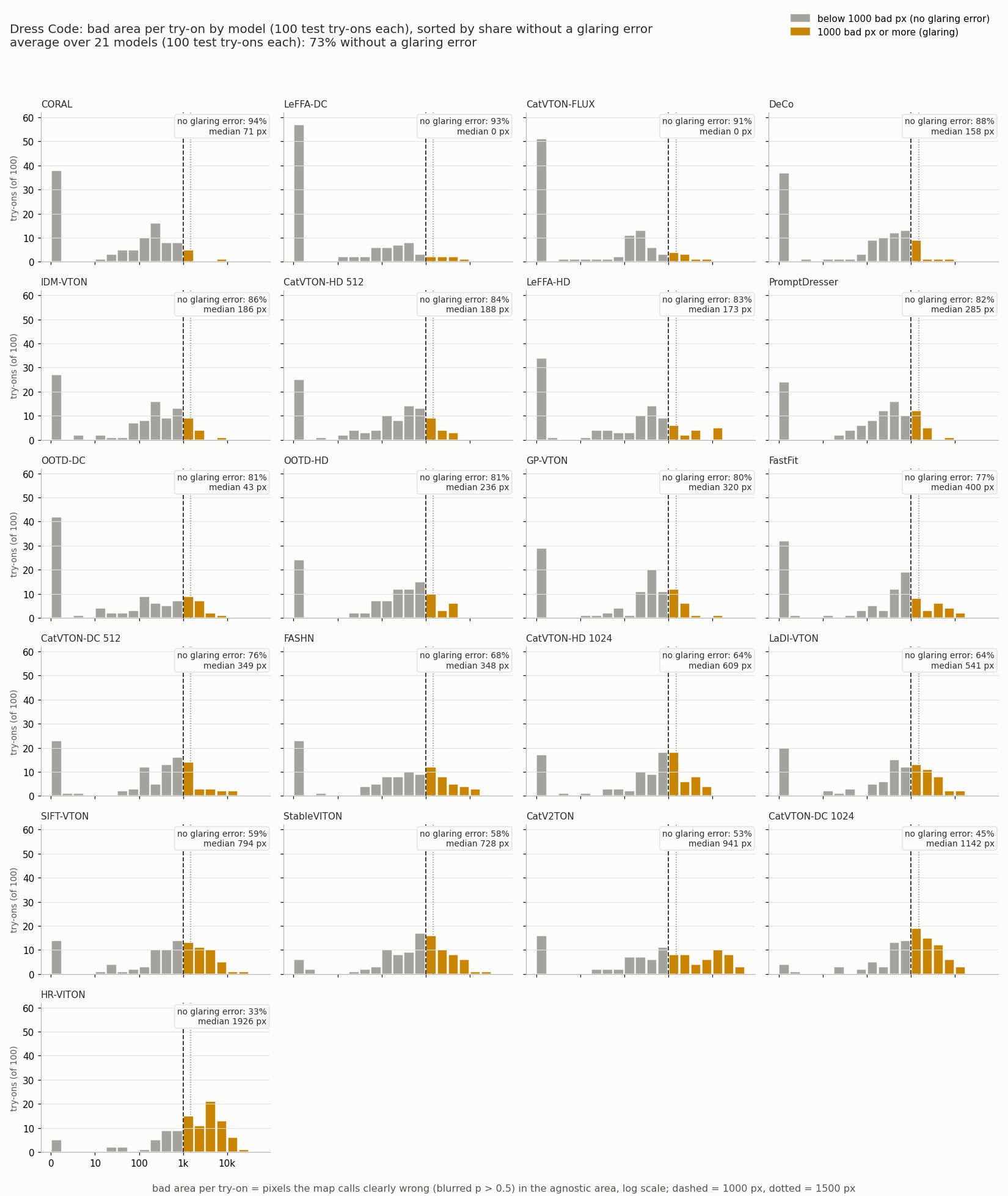}
  \caption{Bad area per try-on, every model, \textbf{Dress Code}.}
  \label{fig:histdc}
\end{figure}

\begin{figure}[h]
  \centering
  \includegraphics[width=0.92\textwidth,height=0.8\textheight,keepaspectratio]{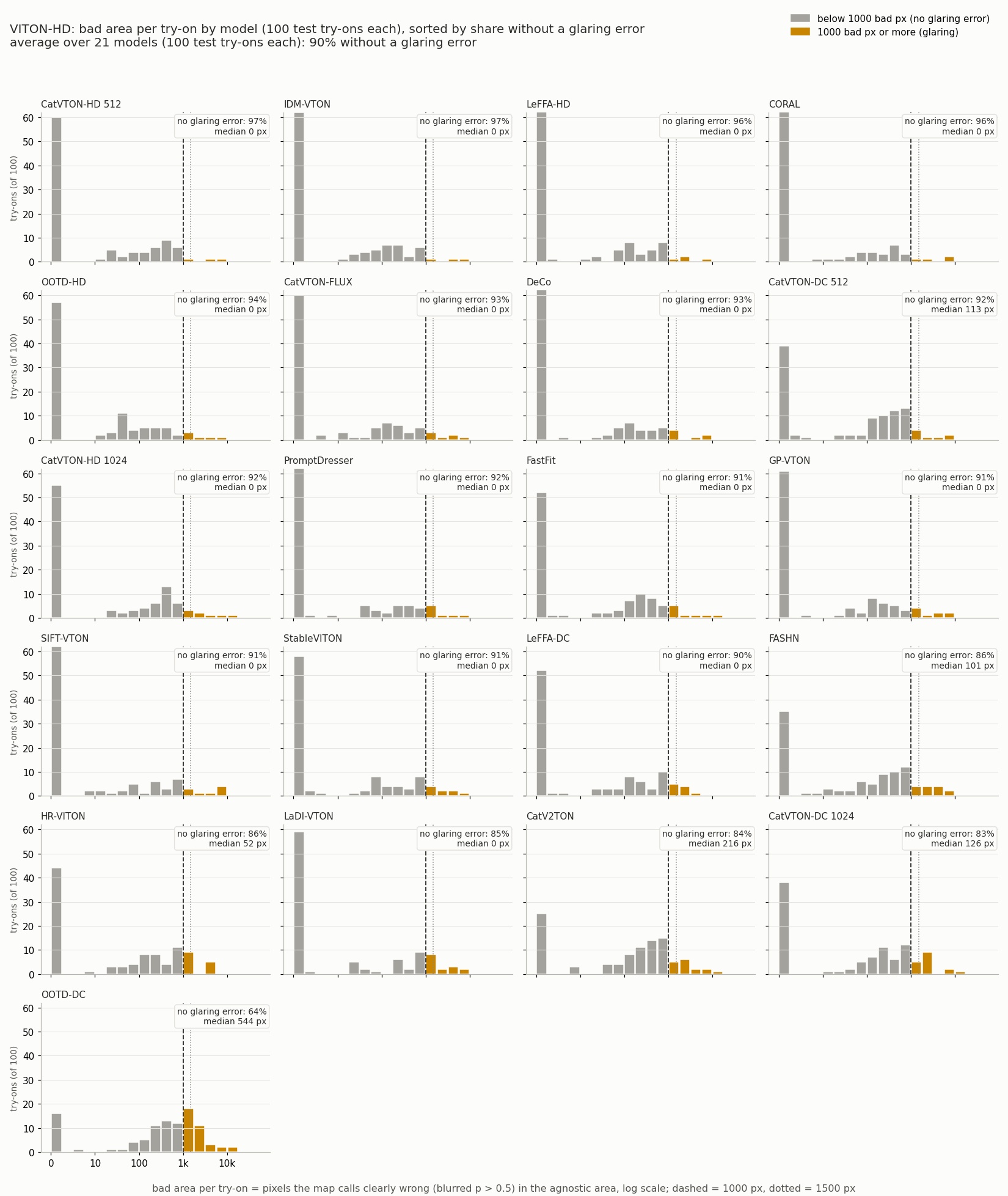}
  \caption{Bad area per try-on, every model, \textbf{VITON-HD}.}
  \label{fig:histvhd}
\end{figure}

\clearpage
\section{Per-model results}
\label{app:dots}

\begin{figure}[h]
  \centering
  \includegraphics[width=0.92\textwidth]{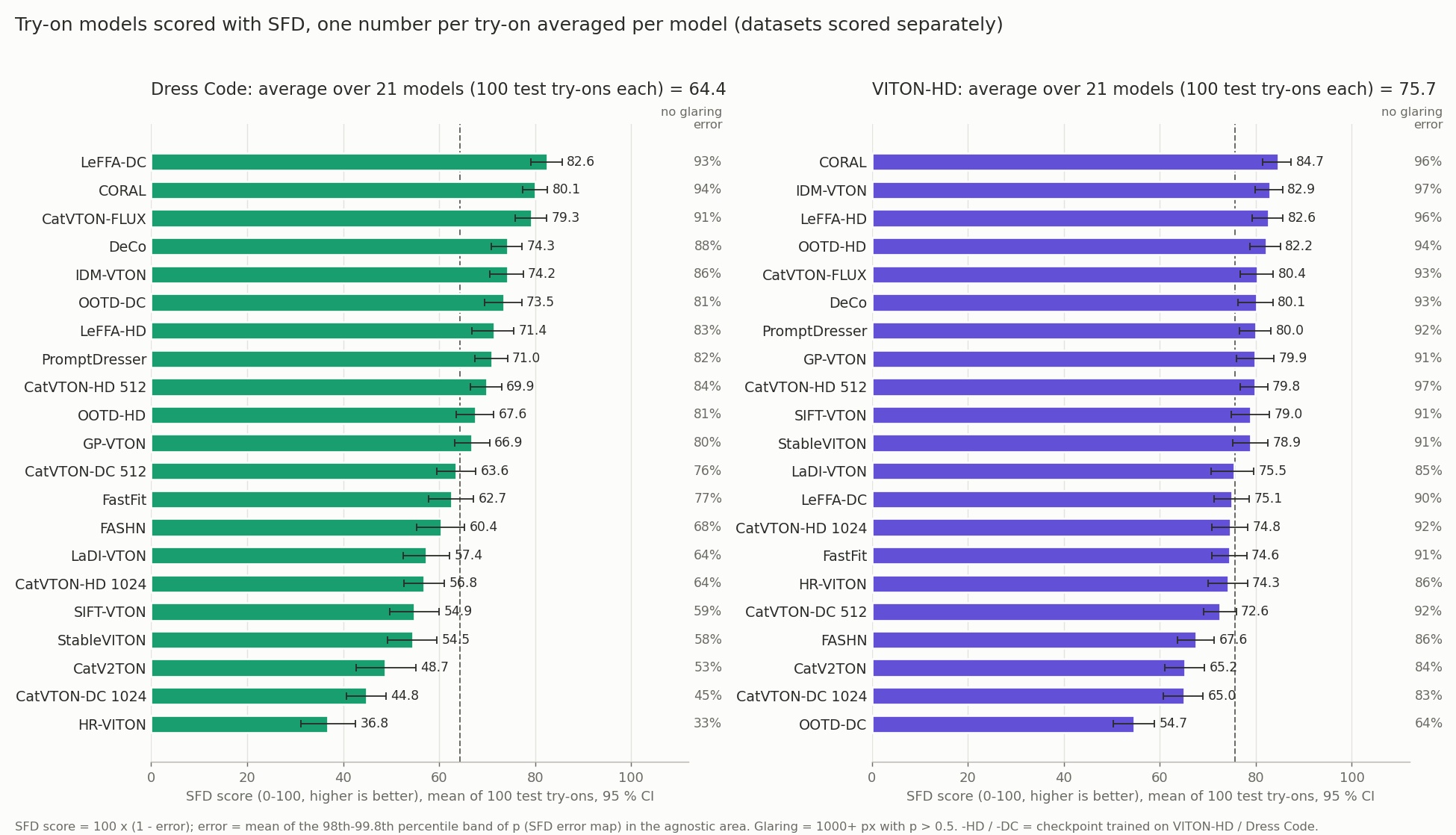}
  \caption{\textbf{Try-on models scored with \ours.} Mean \ours\ score per model over its 100 test try-ons (95\% CI); the right column is the share of try-ons without a glaring error. Left: Dress Code; right: VITON-HD; scored separately.}
  \label{fig:bench}
\end{figure}

\begin{figure}[h]
  \centering
  \includegraphics[width=0.92\textwidth]{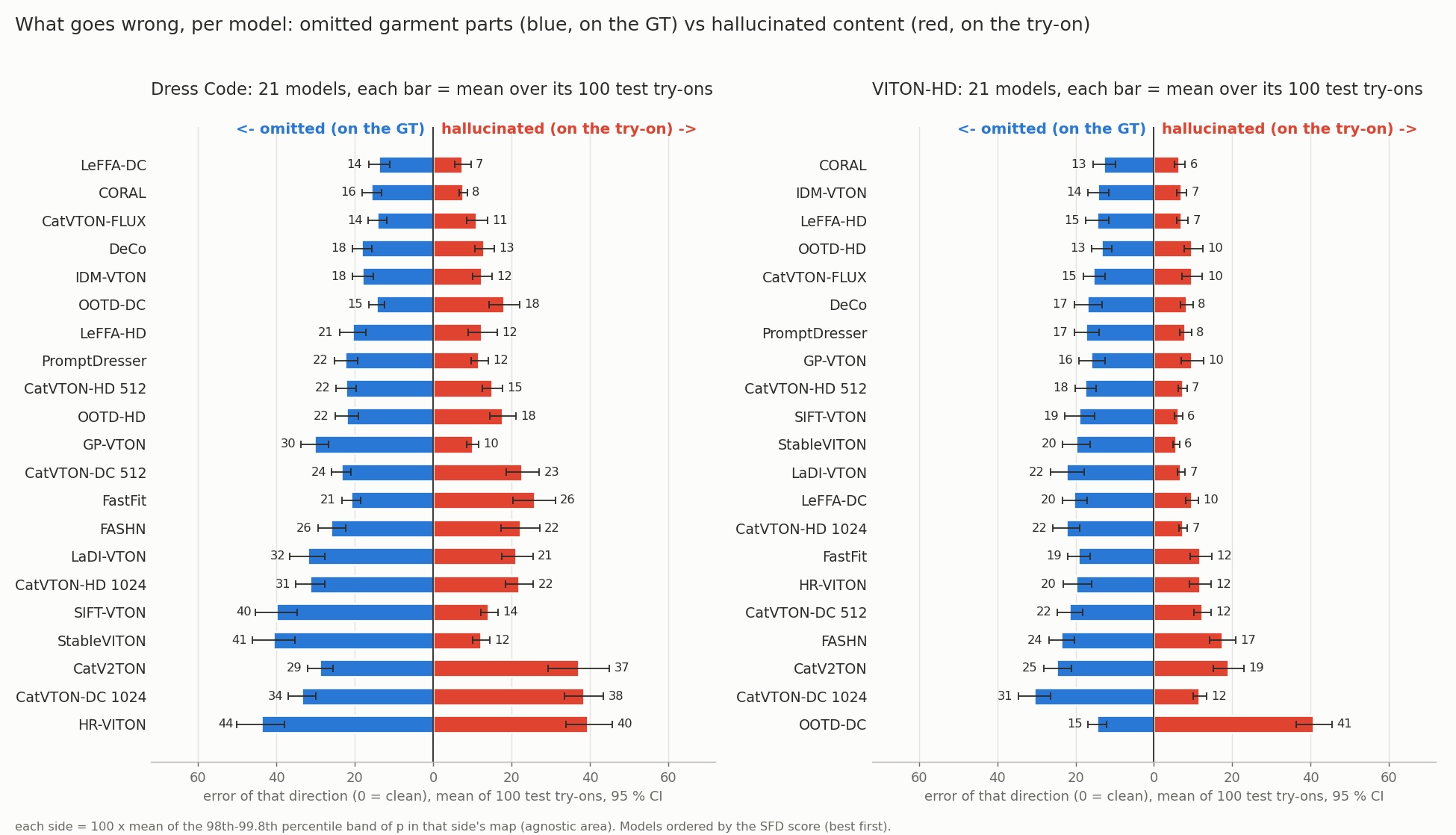}
  \caption{\textbf{What goes wrong, per model, both datasets.} Blue (left): omission error (on the GT). Red (right): hallucination error (on the try-on). Mean over 100 test try-ons, 95\% CI; 0 = clean.}
  \label{fig:benchdirsall}
\end{figure}

\begin{figure}[h]
  \centering
  \begin{minipage}[t]{0.49\textwidth}\centering
    \includegraphics[width=\linewidth]{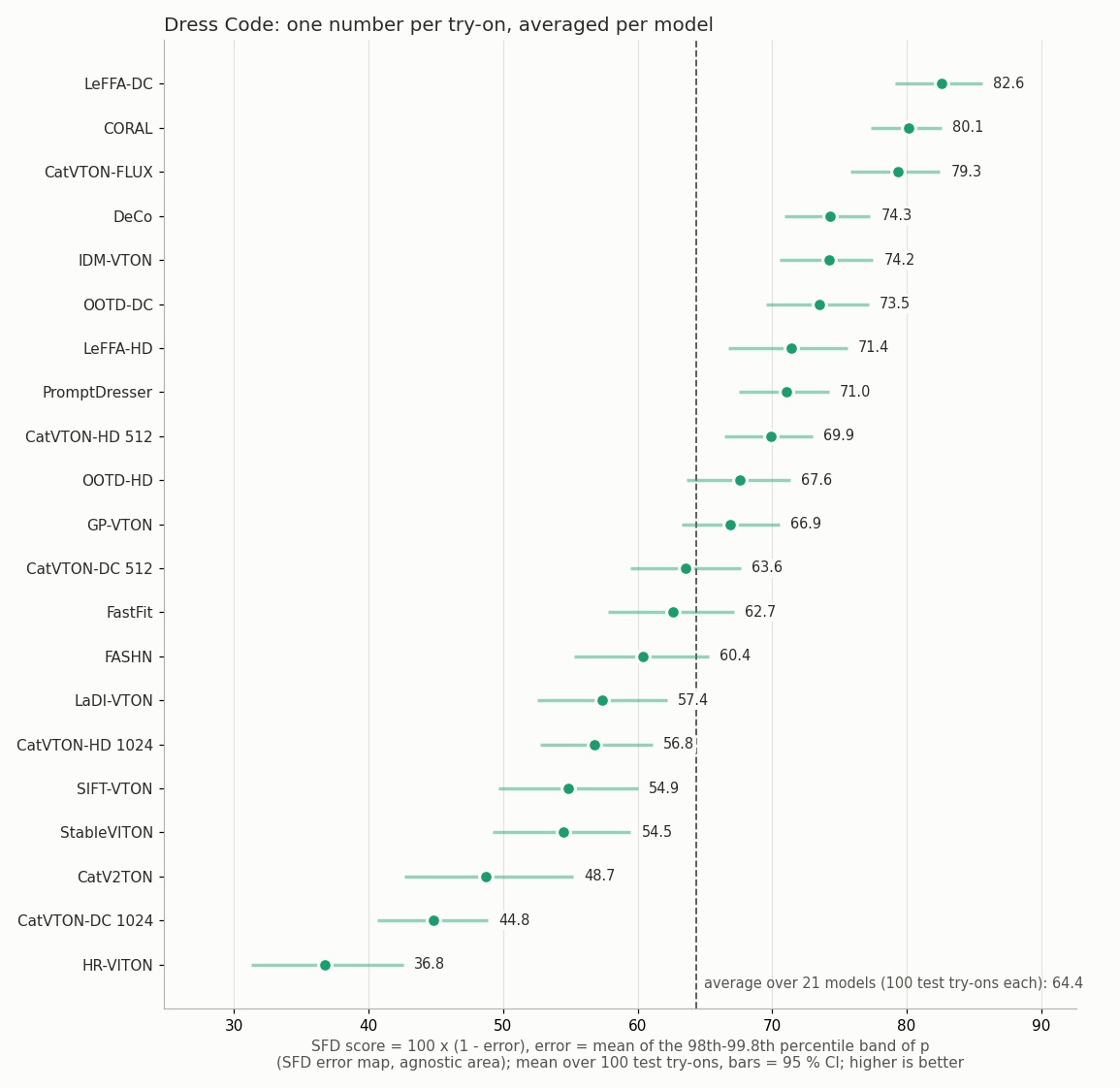}\\{\small (a) Dress Code}
  \end{minipage}\hfill
  \begin{minipage}[t]{0.49\textwidth}\centering
    \includegraphics[width=\linewidth]{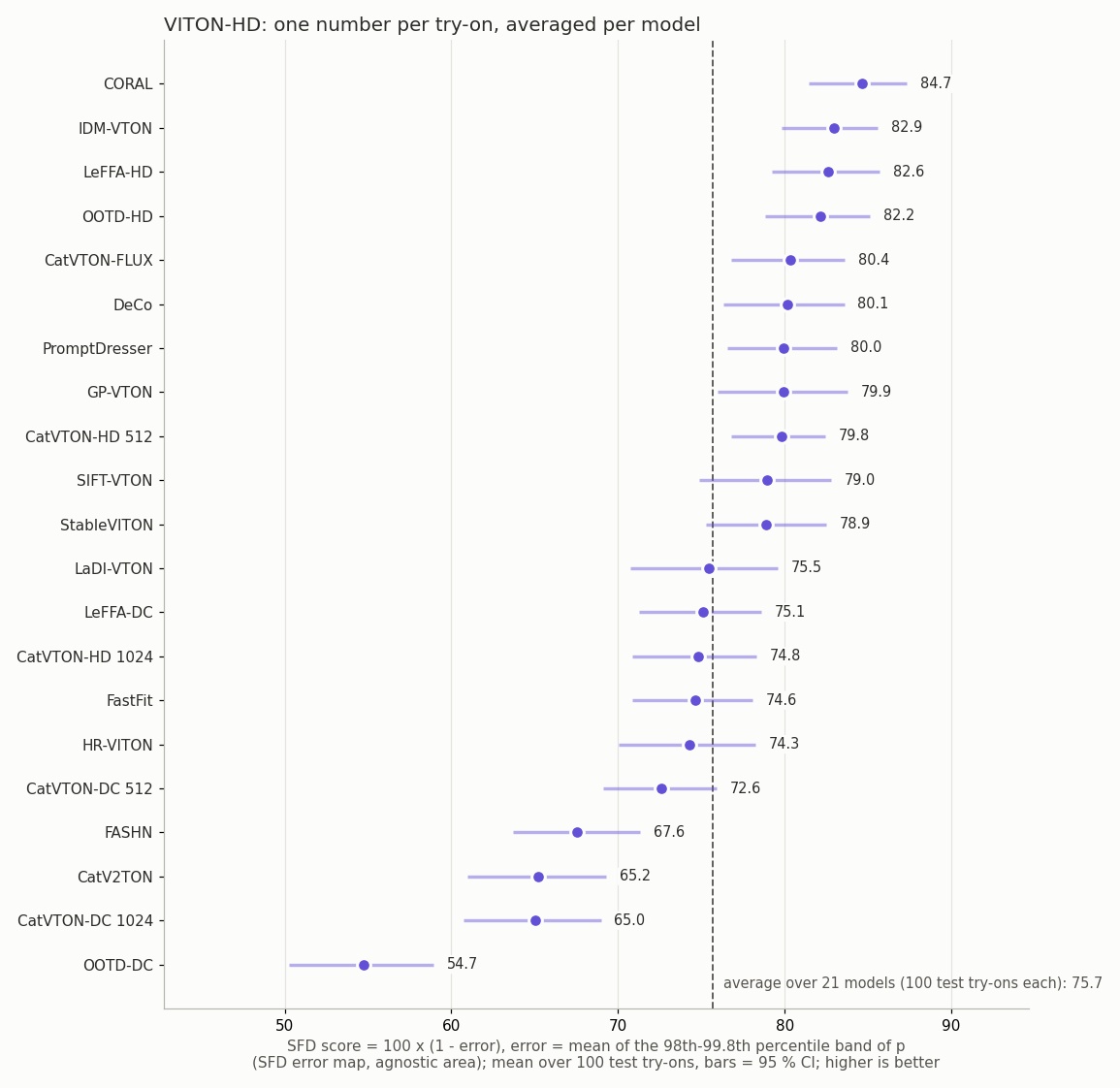}\\{\small (b) VITON-HD}
  \end{minipage}
  \caption{One number per try-on, averaged per model, one dataset per panel (95\% CI; dashed line = average over the 21 configurations).}
  \label{fig:dots}
\end{figure}

The scores of Fig.~\ref{fig:benchboth} as bars per dataset (Fig.~\ref{fig:bench}), the direction chart of Fig.~\ref{fig:benchboth} (left) for both datasets (Fig.~\ref{fig:benchdirsall}), where each model's single worst error comes from (Fig.~\ref{fig:largest}), and one dataset at a time as dots (Fig.~\ref{fig:dots}). Model names: ``-DC'' / ``-HD'' = checkpoint trained on Dress Code / VITON-HD; ``512'' / ``1024'' = CatVTON run at its native 512\,px / at 1024\,px. Higher scores are better; models whose intervals overlap a lot cannot be ordered with confidence.

\begin{figure}[h]
  \centering
  \begin{minipage}[t]{0.49\textwidth}\centering
    \includegraphics[width=\linewidth]{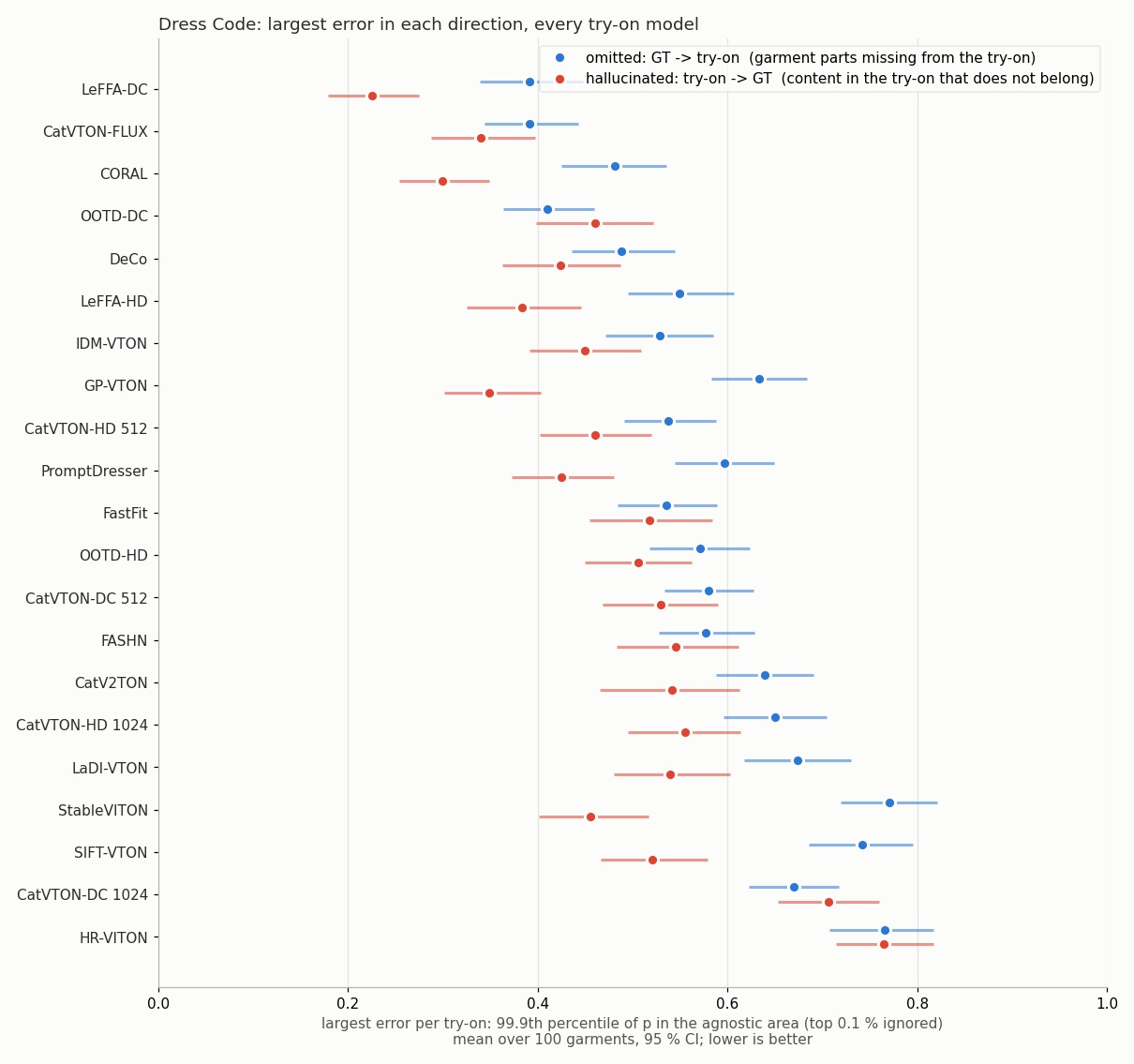}\\{\small (a) Dress Code}
  \end{minipage}\hfill
  \begin{minipage}[t]{0.49\textwidth}\centering
    \includegraphics[width=\linewidth]{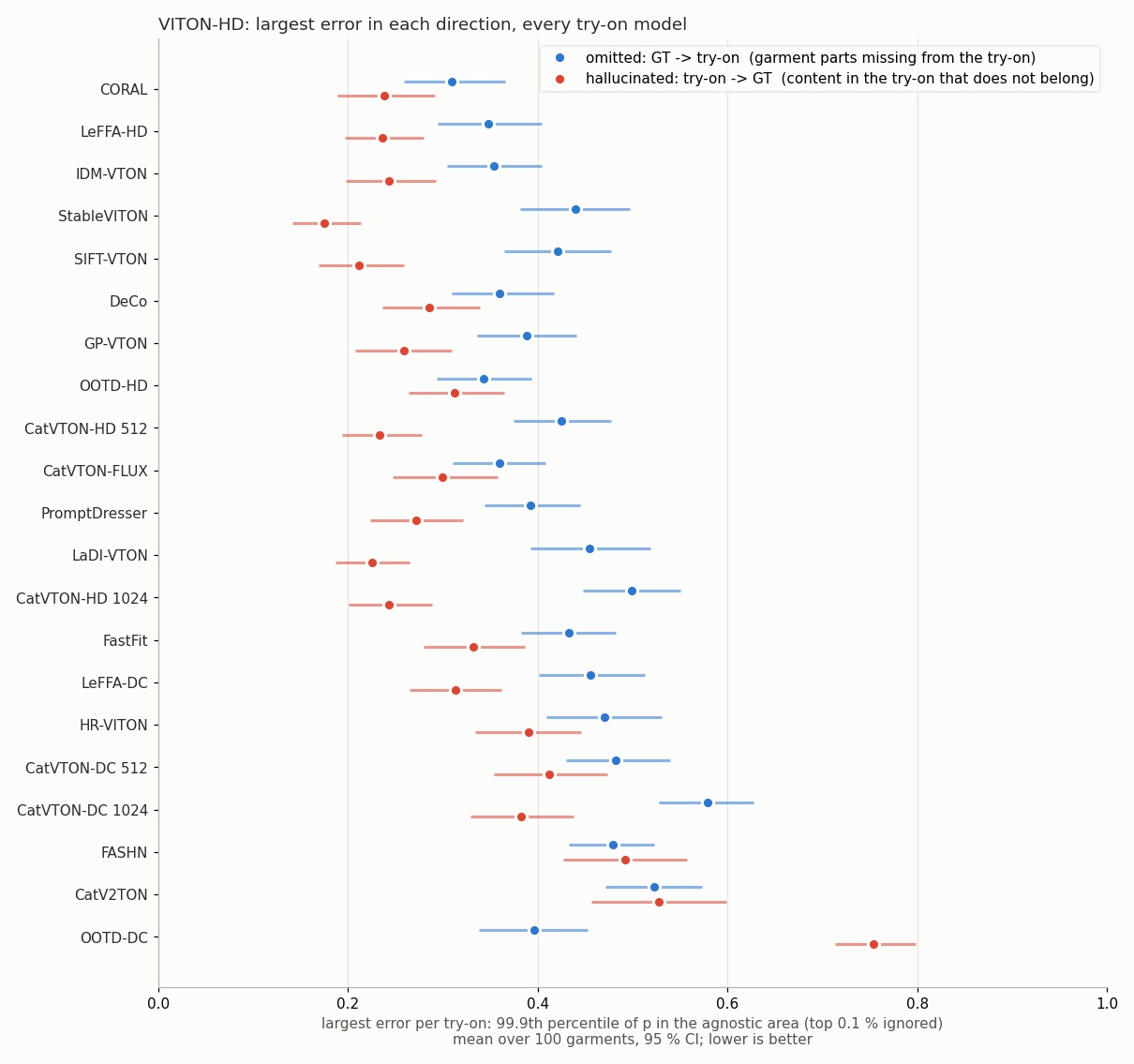}\\{\small (b) VITON-HD}
  \end{minipage}
  \caption{\textbf{Where each model's worst error comes from.} Two dots per model: blue is the omitted side (garment parts missing from the try-on), red the hallucinated side (content that does not belong). Each value is the single worst spot of the error map, the 99.9th percentile of $p$ inside the agnostic area, averaged over the model's 100 test try-ons (95\% CI; lower is better). Figures~\ref{fig:benchboth} (left) and~\ref{fig:benchdirsall} average the worst $\sim$2\% of the area instead.}
  \label{fig:largest}
\end{figure}

\clearpage
\section{Random examples by score}
\label{app:random}
\begin{figure}[h]
  \centering
  \includegraphics[width=\linewidth]{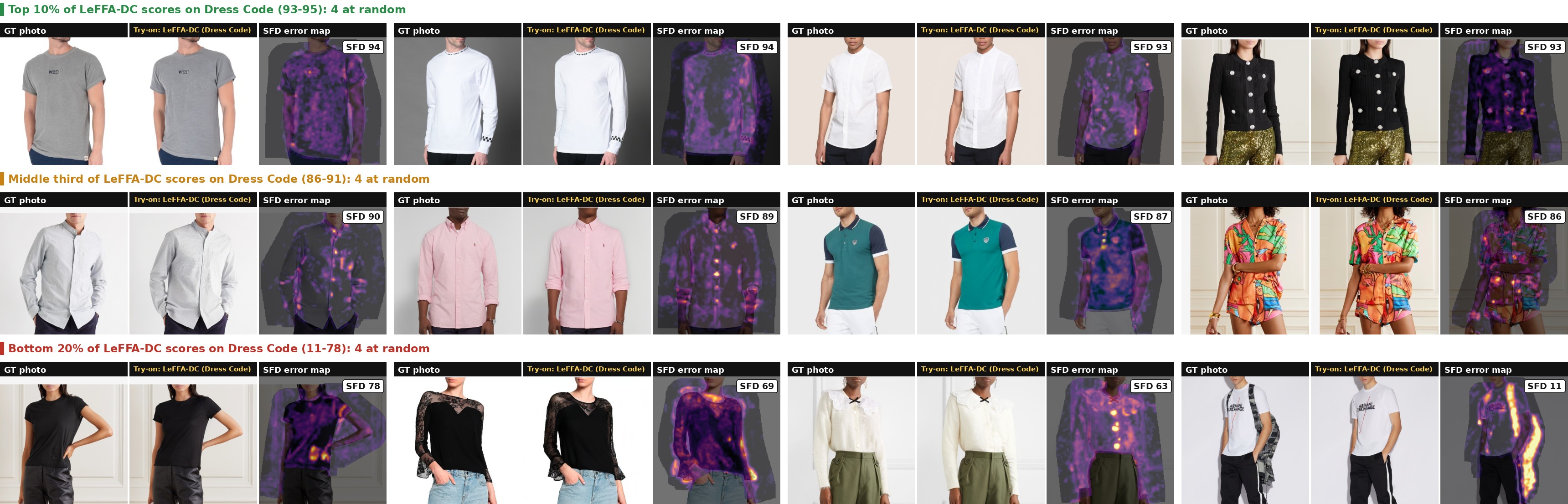}
  \caption{\textbf{Random try-ons by score band, Dress Code} (LeFFA-DC, the best configuration on Dress Code). Four try-ons drawn at random from each band of its 100 test try-ons; GT photo, try-on and SFD error map with its score.}
  \label{fig:random_dc}
\end{figure}

\begin{figure}[h]
  \centering
  \includegraphics[width=\linewidth]{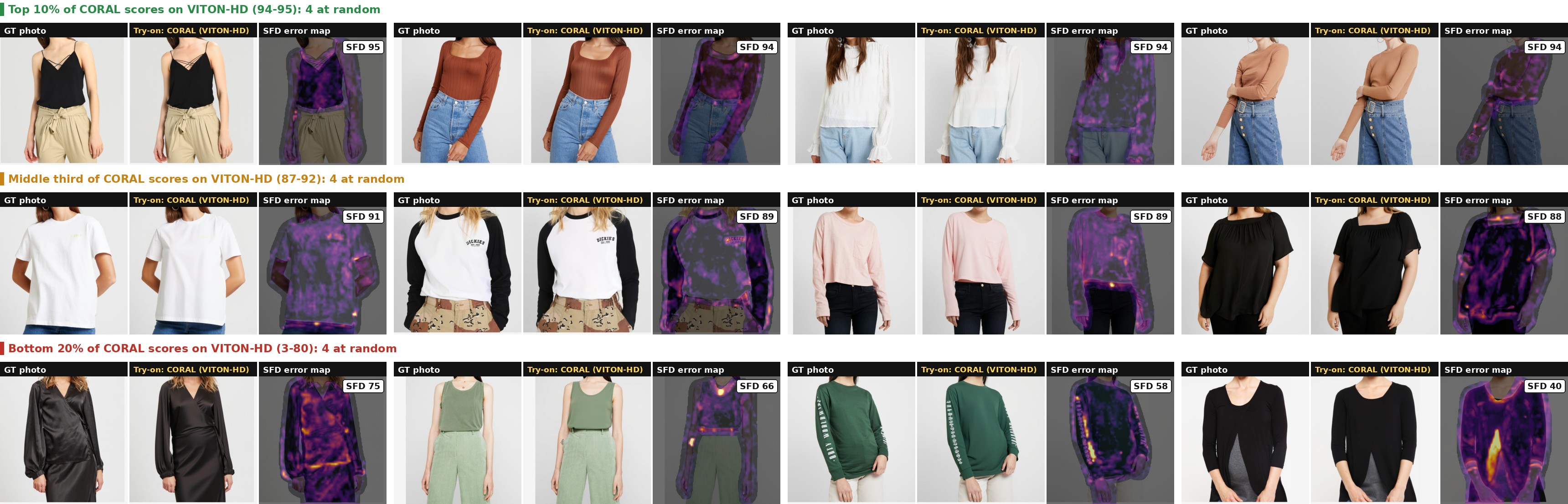}
  \caption{\textbf{Random try-ons by score band, VITON-HD} (CORAL, the best configuration on VITON-HD). Same layout as Figure~\ref{fig:random_dc}.}
  \label{fig:random_vhd}
\end{figure}

The examples in Figures~\ref{fig:bad}--\ref{fig:good} were chosen by hand. To show that the scores hold up without picking, Figures~\ref{fig:random_dc} and~\ref{fig:random_vhd} draw try-ons \emph{at random} (fixed seed, four per band) from the top 10\%, the middle third and the bottom 20\% of the scores of the best-scoring configuration on each dataset: LeFFA-DC on Dress Code (mean 82.6) and CORAL on VITON-HD (mean 84.7). The top bands show faithful try-ons. The bottom bands show real errors, such as garbled sleeve lettering and a front split that starts much lower than in the GT, but also the failure modes of Section~\ref{sec:limitations}: the lowest Dress Code draw (score 11) is a faithful tee, and the map fires where the person carries a bag over the shoulder in the GT photo.

\section{Failure modes in detail}
\label{app:fail}

Figure~\ref{fig:failures} shows the failure cases. In rows 1, 2, 3 and 5 a person sees at a glance that the try-on is a different garment, yet \ours\ scores these try-ons from 68 to 95, often as high as faithful ones: a redrawn print (row~1), stripes that do not line up with the GT's (row~2), a different colour and material on a plain garment (row~3), and a front that lost its ruffle, which the map marks only at the ruffle's edge (row~5). Row~4 is the reverse: the garment is right, but the map fires on hair that falls differently.
Our validation does not rely on human ratings, which are inconsistent on tiny defects (Section~\ref{sec:intro}); instead, the counterfactual renders test \ours\ on real try-on outputs with exact labels (Section~\ref{sec:validity}).

\section{Discussion: a light evaluator and a training signal}
\label{app:disc}

\ours's trained part is a small network, 5.2\,M parameters per ensemble member, on top of frozen, public vision backbones, and it scores a try-on in about 1.4\,s on a single GPU. Recent garment-fidelity evaluators instead rely on large vision-language models: an 8B fine-tuned VLM~\cite{zhang2026dat}, or commercial VLM judges queried through an API~\cite{li2026openvtonbench,kim2026coral}. \ours\ has over a hundred times fewer trained parameters, runs locally, and gives an answer that can be inspected pixel by pixel.

Measuring try-on models is only the first step; our goal is to make them better. Try-on models are trained today with L1 and L2 reconstruction losses against the GT photo, the same position-locked comparisons that Section~\ref{sec:experiments} shows reward the wrong things: they punish every harmless shift of drape and light and barely register a dropped button or an invented logo, so a model is pushed to copy pixels rather than to keep the garment. \ours\ measures exactly what a try-on model should be optimized for, and because it is small it can sit inside a training loop. It can already serve as a reward for preference or reinforcement fine-tuning (e.g.\ DPO or GRPO) and for best-of-$N$ selection, which need only a score; its omission and hallucination scores even say which way to push. To use its error map directly as a per-pixel loss, the discrete top-5 candidate selection must be relaxed into soft attention so that the whole map is differentiable, and scoring must be fast enough for every training step. Its blind spots are subtle silhouette changes, such as a garment outline no real garment would have; repeated patterns, where it currently does poorly on stripes and redrawn prints; and colour shifts, which a low-frequency colour term can cover.

\section{Nearby frames of the same video}
\label{app:video}
\begin{figure}[h]
  \centering
  \includegraphics[width=\linewidth]{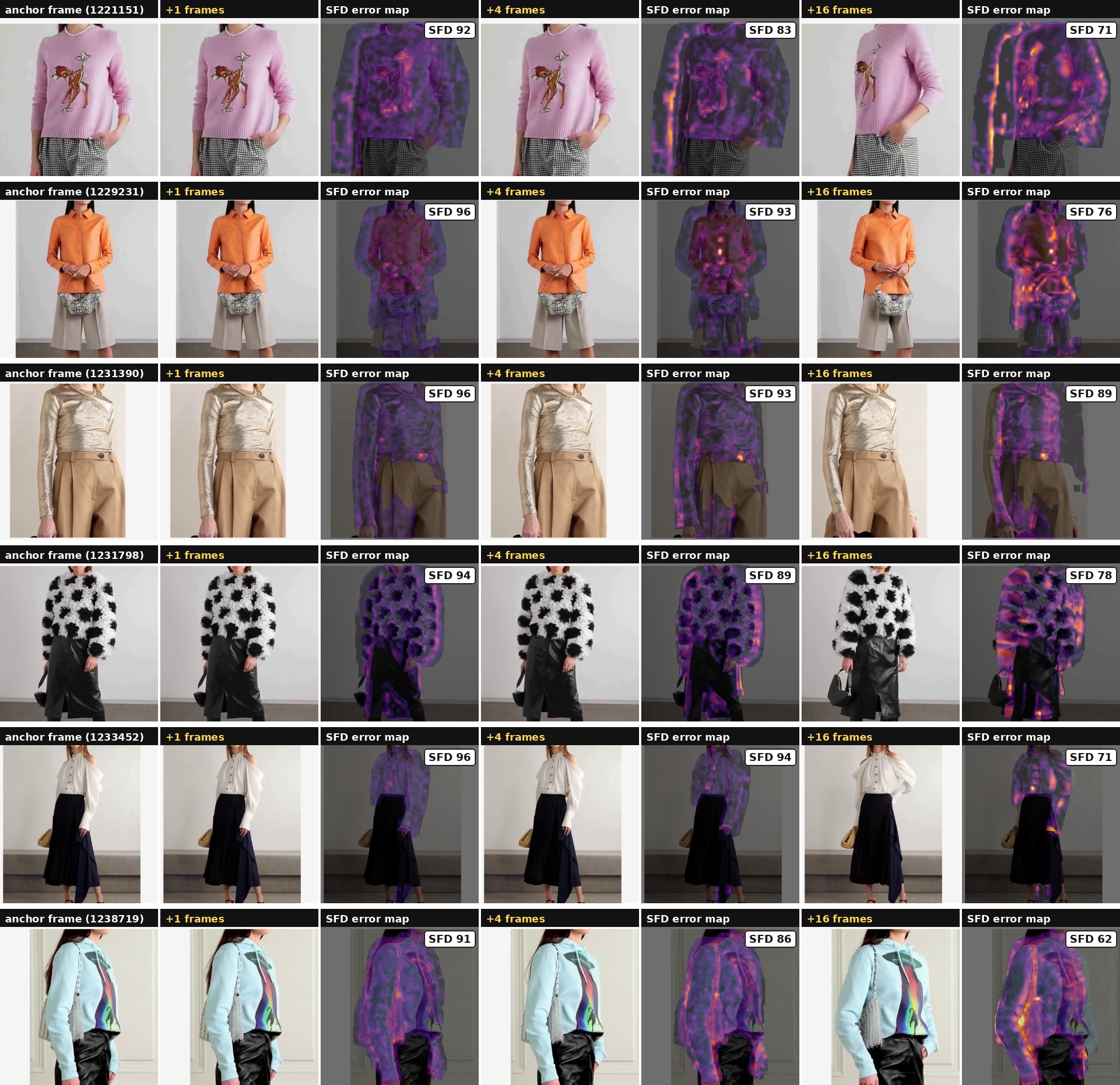}
  \caption{\textbf{Nearby frames, six random test clips.} Each row: the anchor frame (the GT), then the frames $1$, $4$ and $16$ frames later (40, 160 and 640\,ms), each followed by its \ours\ error map and score.}
  \label{fig:video_examples}
\end{figure}

A pair of frames from the same video shows the same person in the same garment, so it contains no garment error. We use this to measure how \ours\ responds to motion alone. We take the 59 usable upper-body clips of the official ViViD~\cite{fang2024vivid} test split; none of them was used to train or select \ours. In each clip, the GT is one sharp front-view frame, chosen by the same rule as for the training clips, and the ``try-on'' is the frame $0$, $1$, $2$, $3$, $4$, $8$ or $16$ frames later (25 frames per second). Each pair is scored exactly like a benchmark try-on, inside the GT frame's agnostic area. Table~\ref{tab:video} gives the scores and Figure~\ref{fig:video_examples} shows examples.

\begin{table}[h]
  \centering
  \small
  \begin{tabular}{rrrrrrrr}
    \toprule
    frames apart & time & mean & median & 10th percentile & below 80 & garment motion (px) & mask overlap (IoU) \\
    \midrule
    0 & 0\,ms & 96.1 & 96.8 & 93.9 & 0\% & 0.0 & 1.00 \\
    1 & 40\,ms & 93.3 & 94.5 & 90.0 & 2\% & 1.6 & 0.95 \\
    2 & 80\,ms & 89.4 & 92.9 & 78.5 & 15\% & 3.2 & 0.90 \\
    3 & 120\,ms & 86.6 & 90.2 & 72.9 & 17\% & 4.6 & 0.86 \\
    4 & 160\,ms & 84.0 & 89.1 & 65.0 & 25\% & 5.9 & 0.85 \\
    8 & 320\,ms & 72.2 & 77.2 & 43.4 & 53\% & 9.3 & 0.74 \\
    16 & 640\,ms & 65.1 & 68.9 & 39.0 & 68\% & 14.6 & 0.63 \\
    \bottomrule
  \end{tabular}
  \caption{\textbf{\ours\ on two frames of the same video} (59 ViViD test clips). Scores are \ours\ scores of the later frame against the GT frame. Garment motion is the median optical flow inside the GT frame's garment, in pixels of the $512$\,px crop; mask overlap is the IoU of the two frames' agnostic masks. For comparison, the median benchmark try-on scores 72 on Dress Code and 83 on VITON-HD.}
  \label{tab:video}
\end{table}

The same frame scores 96.8, not 100: a map is never exactly zero, so this is the lowest error \ours\ reports. Up to three frames apart (120\,ms, under 5\,px of garment motion), the median stays at 90 or above. With more motion the score falls, to 77 at eight frames and 69 at sixteen frames. The score follows how far the garment moves rather than the time between the frames (Spearman $-0.62$ between score and motion). The lowest-scoring pairs come from side views of a person walking: within a few frames the whole body slides sideways, and the map lights up along the garment's outline. \ours\ scores inside the GT frame's region and assumes that both images show the same pose. This holds for paired try-on, where the person does not move, but not for two moving frames. To evaluate video try-on, each generated frame should therefore be compared with the GT frame of the same index, not with a neighbouring frame.

\clearpage

\section{Try-on quality versus compute}
\label{app:compute}
\begin{figure}[h]
  \centering
  \includegraphics[width=\linewidth]{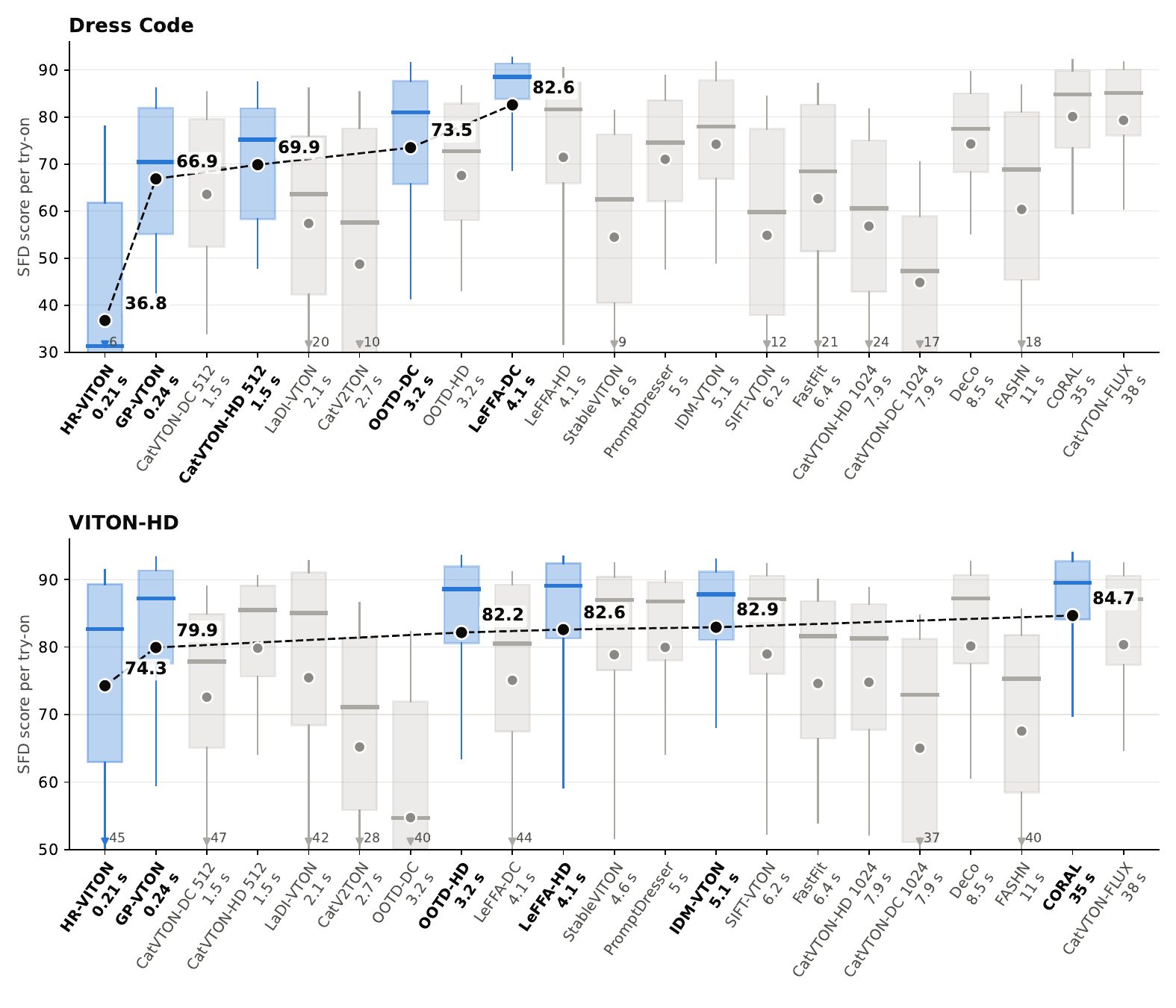}
  \caption{\textbf{\ours\ score versus compute.} One box per configuration (100 test try-ons each), ordered by GPU seconds per try-on on an RTX 5090 (under each name), cheapest on the left; top: Dress Code, bottom: VITON-HD. Box: median and 25--75\%; whiskers: 10--90\%. Dot: mean score. Blue (bold name): no other configuration is both cheaper and better; grey: dominated. The dashed line joins the means of the frontier. The axes start at 30 and 50; an arrow marks a box or whisker that continues below the axis, with the value where it ends.}
  \label{fig:compute}
\end{figure}

Figure~\ref{fig:compute} places every configuration's \ours\ scores against what it costs to run. Compute is the GPU time per try-on on one RTX 5090 at batch size 1, with each model at its benchmark settings. We measure it as the median time between consecutive outputs while rendering the VITON-HD test set, so model loading is excluded. Inputs that the benchmark computes in advance (masks, DensePose, keypoints) are not counted; OOTDiffusion and FASHN compute their own pose and parsing for every try-on, so for them this is included. Both datasets use the same times, since the models run at the same resolutions. A configuration is dominated when another one is both cheaper and has a higher mean \ours\ score.

On Dress Code, only five of the 21 configurations are not dominated. LeFFA-DC (4.1\,s) has the highest mean (82.6), above CORAL (80.1) and CatVTON-FLUX (79.3), which take about nine times as long. On VITON-HD, the frontier is nearly flat: GP-VTON reaches 79.9 in 0.24\,s, and CORAL, the best configuration (84.7), takes about 145 times as long. Paired on the same 100 garments, most steps along the frontier are within noise. Only three steps give a gain whose 95\% bootstrap interval excludes zero: HR-VITON to GP-VTON on both datasets ($+30.1$ on Dress Code, $+5.7$ on VITON-HD) and OOTD-DC to LeFFA-DC on Dress Code ($+9.1$).

\begin{figure}[h]
  \centering
  \includegraphics[width=\linewidth]{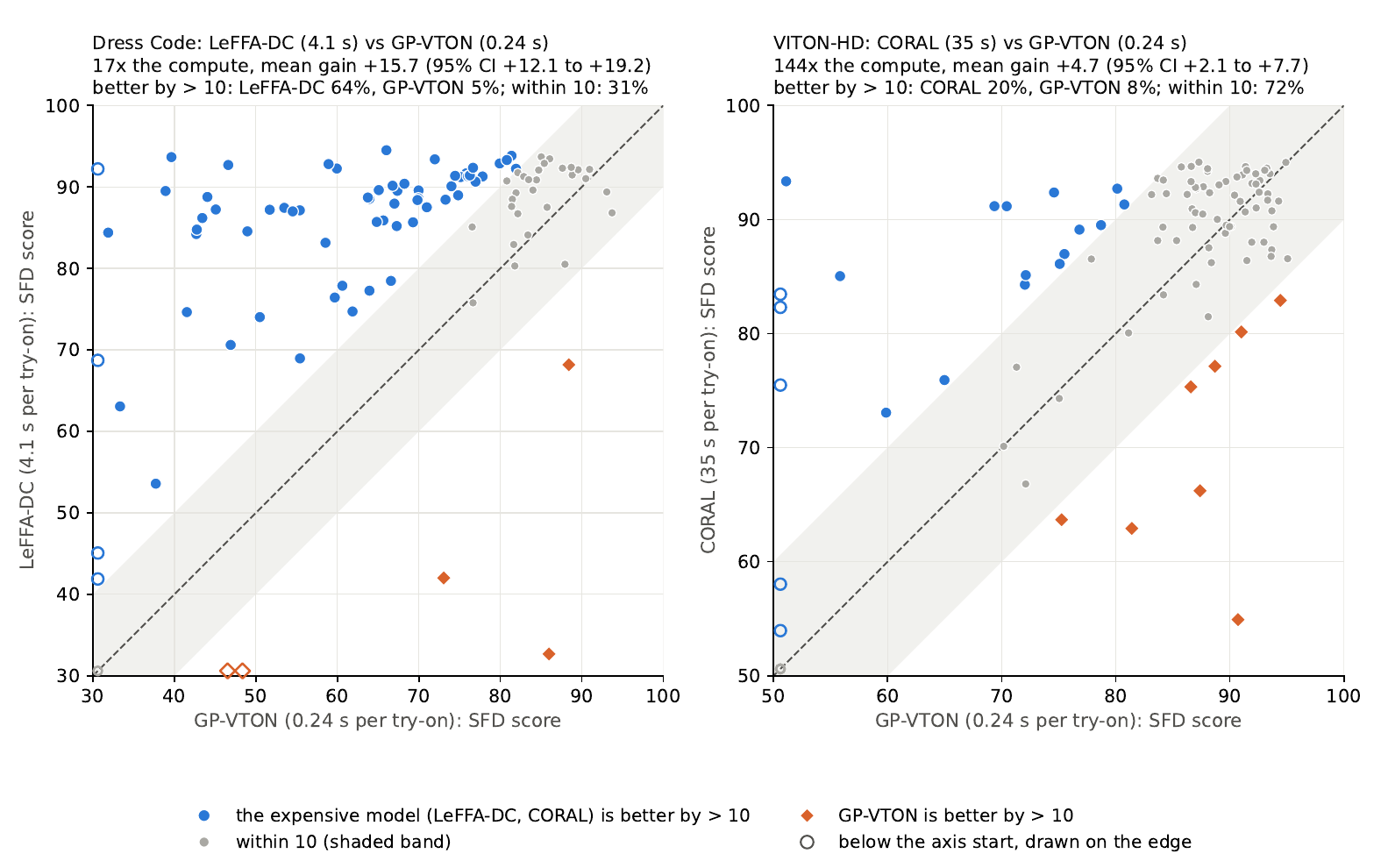}
  \caption{\textbf{Cheap but relatively good versus very good but expensive.} GP-VTON (0.24\,s per try-on, $x$ axis) against the best configuration of each dataset ($y$ axis): LeFFA-DC (4.1\,s) on Dress Code (left) and CORAL (35\,s) on VITON-HD (right), one dot per garment, the same 100 test garments for both models. Above the dashed diagonal the expensive model scores higher. Blue: it is better by more than 10 points; orange: GP-VTON is better by more than 10; grey, inside the shaded band: within 10. The axes start at 30 and 50; a try-on that scores lower is drawn hollow on the edge of the axis. Gain: mean per-garment difference with a 95\% bootstrap interval.}
  \label{fig:cheap_vs_best}
\end{figure}

Figure~\ref{fig:cheap_vs_best} compares, garment by garment, a configuration that is cheap but still relatively good with one that is very good but expensive. The cheap one is GP-VTON on both datasets: it runs in 0.24\,s per try-on and is the cheapest configuration that does reasonably on both (HR-VITON is barely cheaper but averages 36.8 on Dress Code). The expensive one is the best configuration of each dataset. On Dress Code it is LeFFA-DC, which takes 4.1\,s, 17 times as long, and scores 15.7 points higher on average (95\% CI 12.1 to 19.2); it is better by more than 10 points on 64\% of the garments and worse by more than 10 on 5\%. On VITON-HD it is CORAL, which takes 35\,s, 144 times as long, and scores 4.7 points higher (2.1 to 7.7); on 72\% of the garments the two are within 10 points, CORAL is better by more than 10 on 20\% and worse by more than 10 on 8\%. The gap is concentrated on the garments where GP-VTON does badly. Where GP-VTON scores below 70, LeFFA-DC gains 26.1 points on Dress Code (50 garments) and CORAL 28.3 on VITON-HD (13 garments). Where GP-VTON scores above 80, LeFFA-DC gains 2.2 (33 garments) and CORAL nothing ($-0.0$, 73 garments).

\clearpage

\section{The best try-on of each garment (oracle)}
\label{app:oracle}
For each test garment, the oracle keeps the try-on with the highest \ours\ score among the 21 configurations; we then average these scores over the 100 garments of a dataset. The oracle needs the GT photo to choose, so it cannot be run at test time and is not a try-on method. It shows how good the existing models are together: how close to the GT the best try-on that any current model produces for a garment comes.

A perfect try-on scores about 97. Scored against itself, the GT photo gets a median of 96.8 over 80 of the Dress Code test garments (10th percentile 94.3), the same as two identical video frames (Appendix~\ref{app:video}): \ours\ never reports exactly zero error.

\begin{figure}[h]
  \centering
  \includegraphics[width=\linewidth]{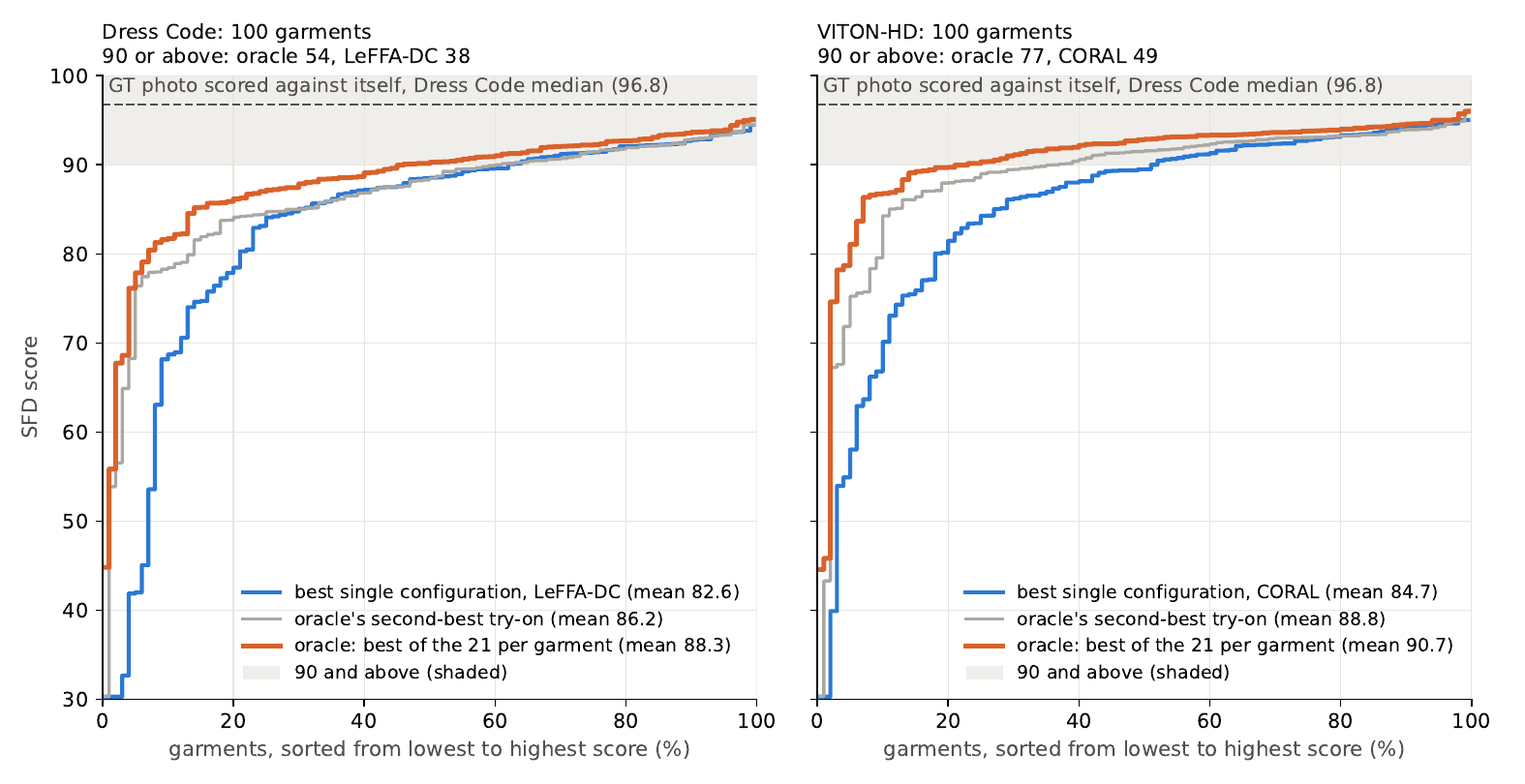}
  \caption{\textbf{The best try-on of each garment (oracle).} For each dataset, the 100 test garments sorted from the lowest to the highest score, separately for each line: the best single configuration (blue), the oracle, which keeps each garment's highest-scoring try-on among the 21 configurations (orange), and the oracle's second-best try-on (grey). Shaded: 90 and above. Dashed: the GT photo scored against itself (median over 80 Dress Code garments). Scores below 30 are drawn at 30.}
  \label{fig:oracle}
\end{figure}

\begin{figure}[h]
  \centering
  \includegraphics[width=\linewidth]{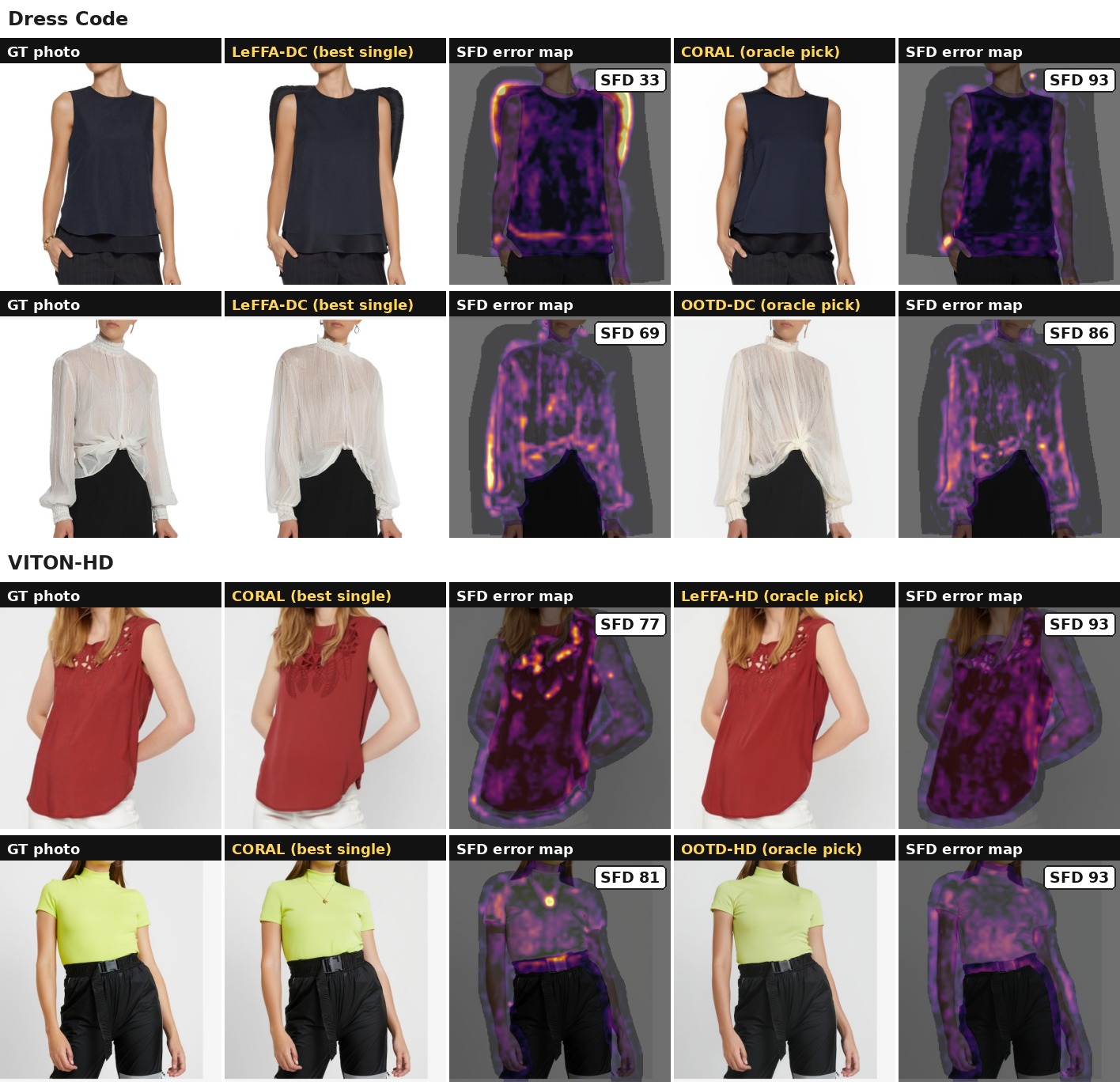}
  \caption{\textbf{Garments where another model beats the best single configuration.} Each row: GT photo; the try-on of the dataset's best single configuration and its \ours\ error map; the oracle's pick, the try-on with the highest score among the 21 configurations, and its map. What is wrong in the best single configuration's try-on: LeFFA-DC adds black panels over the shoulders (row~1) and drops the knot at the front hem (row~2); CORAL redraws the cut-out embroidery at the neckline as large leaves (row~3) and adds a necklace (row~4). Picked by eye among the garments with the largest gain, keeping only rows where the oracle's pick is visibly closer to the GT.}
  \label{fig:oracle_examples}
\end{figure}

Figure~\ref{fig:oracle} sorts the garments of each dataset by score. On Dress Code, the oracle averages 88.3 (95\% CI 86.7 to 89.6), 5.7 points (3.4 to 8.4) above the best single configuration, LeFFA-DC (82.6). On VITON-HD, it averages 90.7 (89.1 to 92.0), 6.0 points (4.3 to 8.0) above CORAL (84.7). The gain comes from the garments that the best single configuration gets wrong: LeFFA-DC scores below 70 on 12 garments and CORAL on 10, the oracle on 4 and 2. The best try-on of a garment comes from many different models. LeFFA-DC gives it for 40 of the Dress Code garments, and 12 other configurations give it for the other 60; on VITON-HD, CORAL gives it for 22 garments and 13 other configurations for the rest. Figure~\ref{fig:cheap_vs_best} shows the same for two models: on the orange garments, the cheap GP-VTON is the better one. Figure~\ref{fig:oracle_examples} shows four garments where the best single configuration makes a visible error and another model does not.

Near-perfect try-on is therefore already possible with the models that exist today. For 54 of the 100 Dress Code garments and 77 of the 100 VITON-HD garments, at least one model produces a try-on that scores 90 or more, which is the median score of the same person photographed again three frames (120\,ms) later (Appendix~\ref{app:video}). The best try-ons score up to 95.1 on Dress Code and 96.0 on VITON-HD, as high as the GT photo itself. No single configuration reaches 90 on more than 38 Dress Code and 49 VITON-HD garments. What is missing is not the ability to render a garment correctly, but one model that does so for every garment.

Taking the highest of 21 scores also keeps any try-on that \ours\ scores too high, such as a redrawn print (Appendix~\ref{app:failgallery}), so the oracle is an optimistic estimate. The second-best try-on of each garment is less affected, and it still averages 86.2 on Dress Code and 88.8 on VITON-HD, above the best single configuration.

\clearpage

\section{More examples}
\label{app:gallery}
The figures in this section show more try-ons for each category of the paper, in the same layouts as Figures~\ref{fig:bad}--\ref{fig:good}, \ref{fig:omission}, \ref{fig:hallucination} and~\ref{fig:failures}. None of these try-ons appears in the paper. All of them are curated: we picked them to show each category (one try-on per garment, at most four per model), so they are not a random sample. Appendix~\ref{app:random} shows random draws, and Appendix~\ref{app:failgallery} shows failures and estimates how often a high score hides a visible error.

Bad, medium and good are bands of the \ours\ score, not human judgements: the bad examples score 1--45, the medium ones 44--81 and the good ones 86--94. Compare the bad and the good pages: in the bad ones the map is bright where the try-on differs from the GT, and in the good ones it stays dark.

To read a row, look at the \ours\ error map first, find its bright parts, and use them as a cue: compare the GT photo and the try-on at those places by eye. The brighter the marked area, the lower the score. Many of the largest marked areas, and so many of the lowest scores, do not come from the garment itself. The try-on model also repaints the background inside the agnostic area around the garment, and when it fills it with dark smears, halos or extra sleeves, the map lights up there.

\begin{figure}[p]
  \centering
  \includegraphics[width=\linewidth,height=0.86\textheight,keepaspectratio]{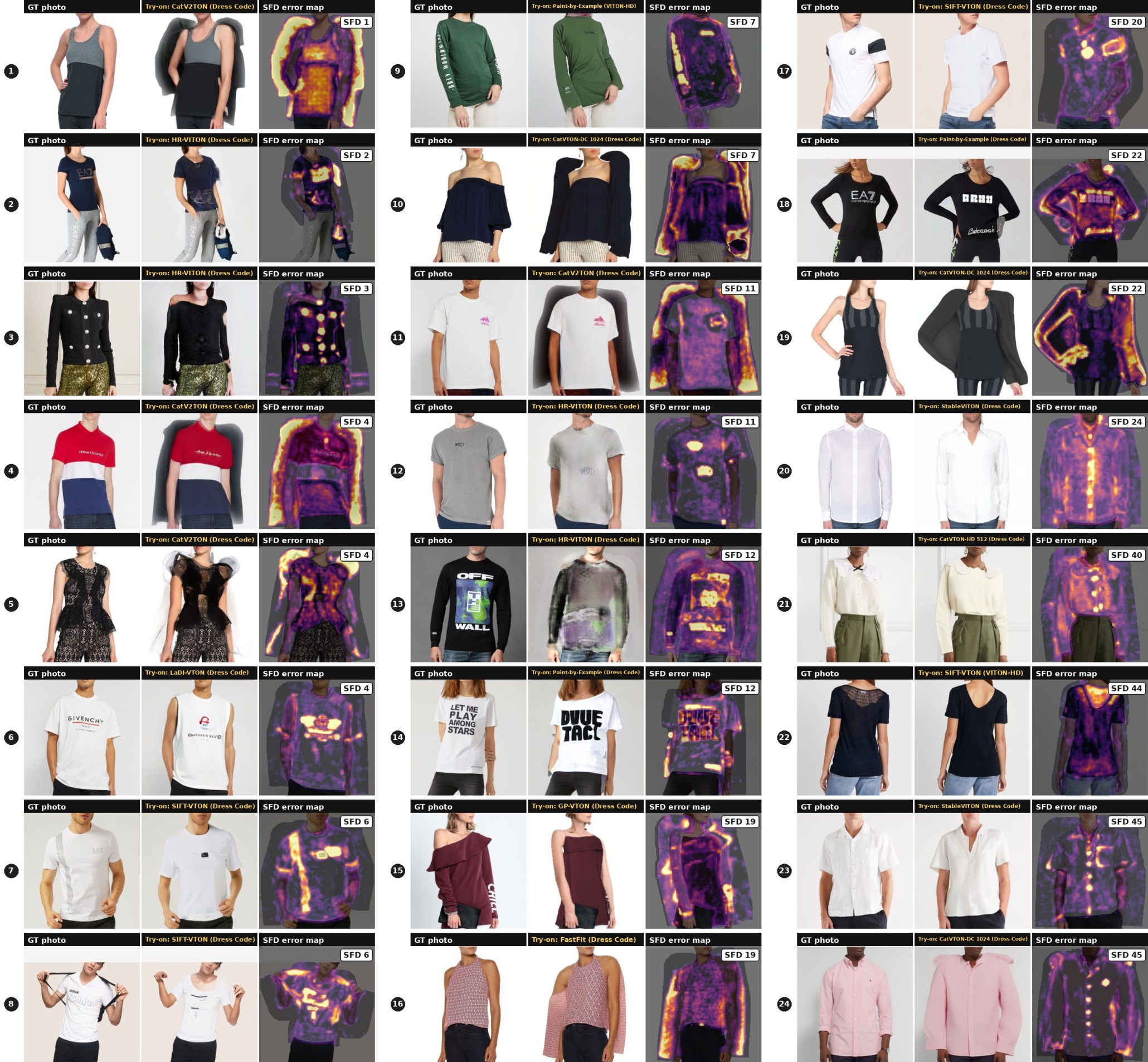}
  \caption{\textbf{Bad try-ons get low scores}: rows 1--24 of 24, curated. Band: \ours\ score 1--45. Rows run from the lowest \ours\ score (row~1, the largest errors) to the highest (row~24), down each column and then on to the next column to the right. Each row: GT photo, try-on (model and dataset on top) and the \ours\ error map with its score.}\label{fig:gallery_bad_scores}
\end{figure}

\clearpage

\begin{figure}[p]
  \centering
  \includegraphics[width=\linewidth,height=0.86\textheight,keepaspectratio]{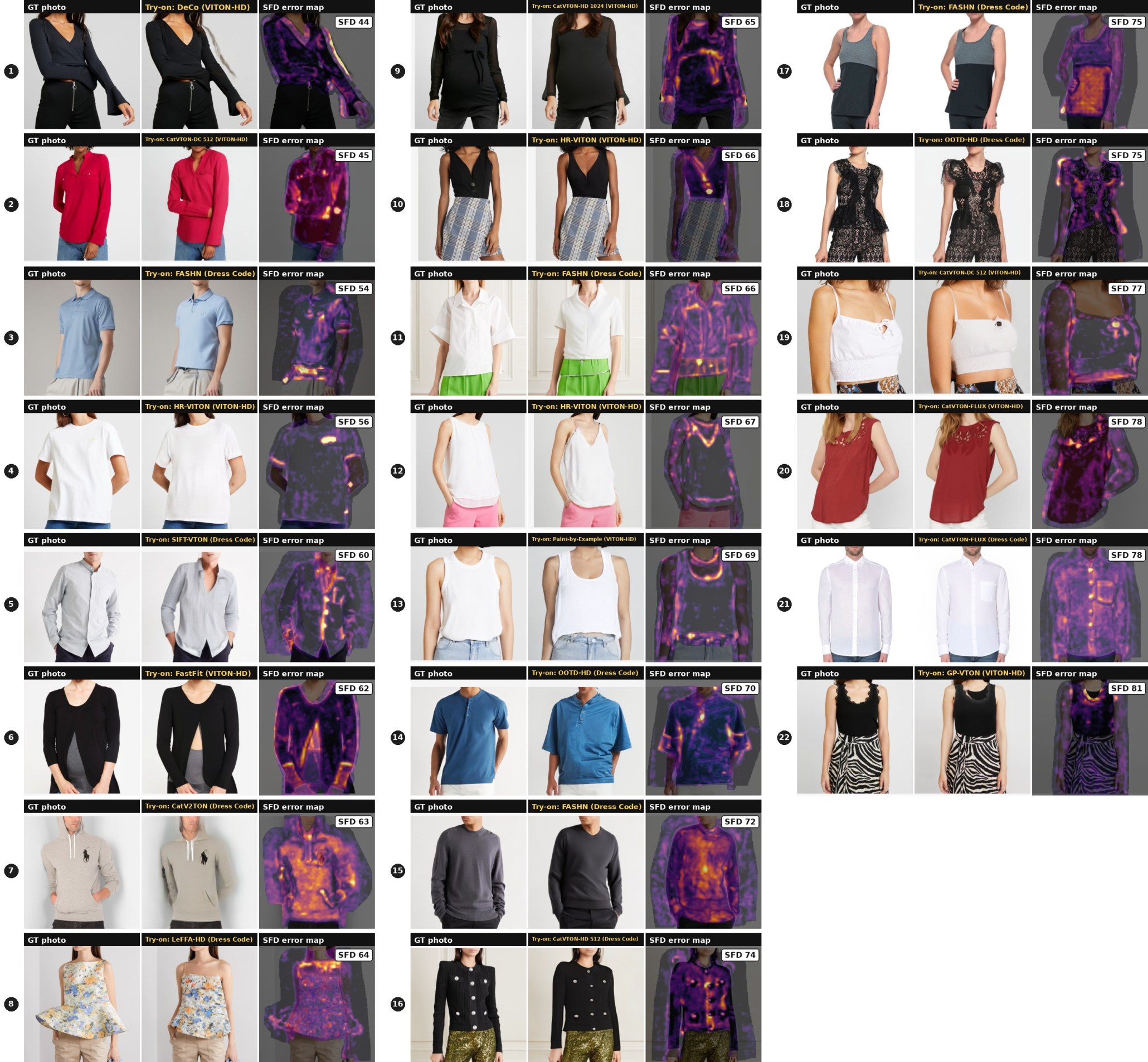}
  \caption{\textbf{Moderate try-ons get medium scores}: rows 1--22 of 22, curated. Band: \ours\ score 44--81. Rows run from the lowest \ours\ score (row~1, the largest errors) to the highest (row~22), down each column and then on to the next column to the right. Each row: GT photo, try-on (model and dataset on top) and the \ours\ error map with its score.}\label{fig:gallery_medium_scores}
\end{figure}

\clearpage

\begin{figure}[p]
  \centering
  \includegraphics[width=\linewidth,height=0.86\textheight,keepaspectratio]{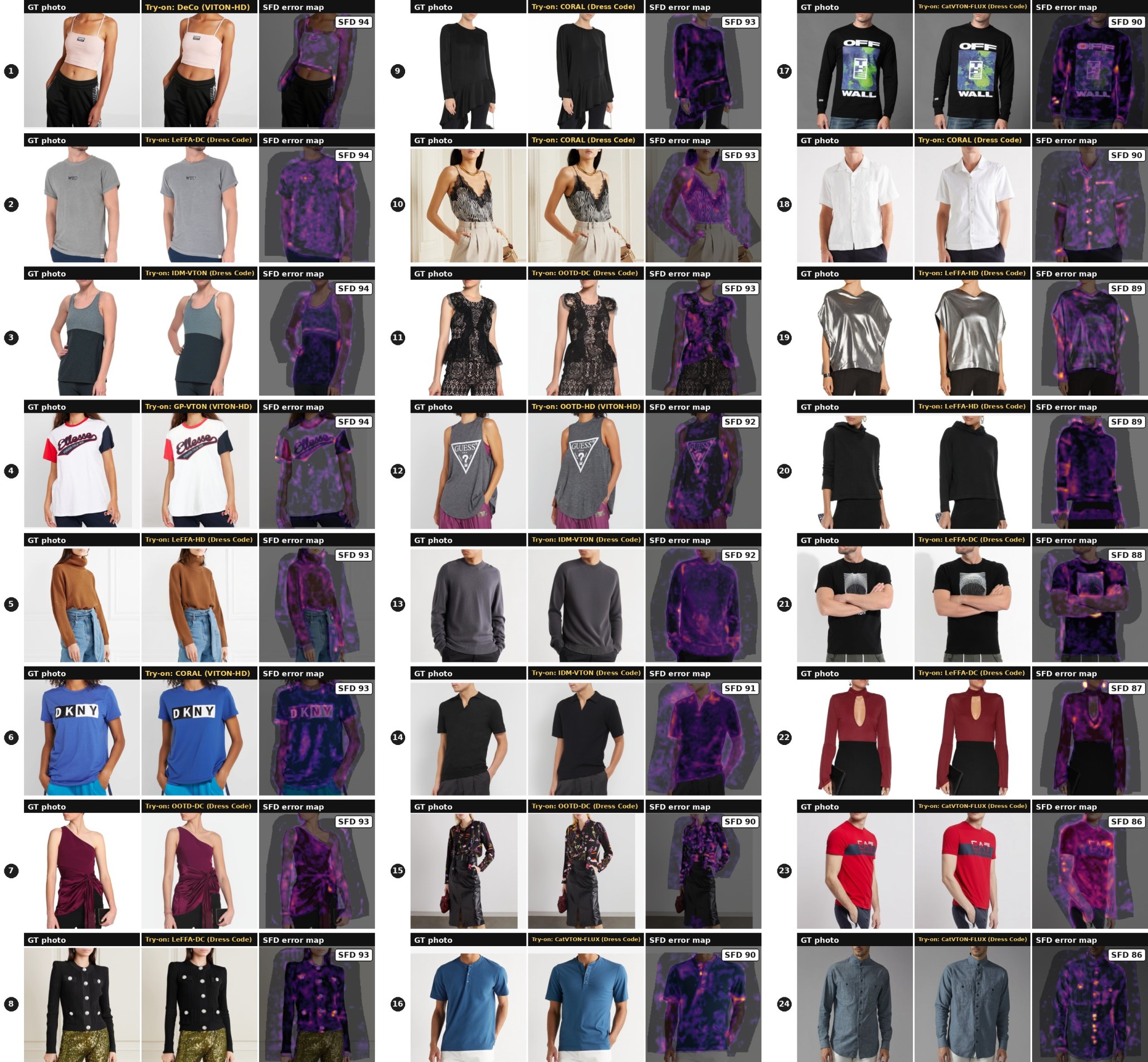}
  \caption{\textbf{Faithful try-ons get high scores}: rows 1--24 of 24, curated. Band: \ours\ score 86--94. Rows run from the highest \ours\ score (row~1) to the lowest (row~24), down each column and then on to the next column to the right. Each row: GT photo, try-on (model and dataset on top) and the \ours\ error map with its score.}\label{fig:gallery_good_scores}
\end{figure}

\clearpage

\begin{figure}[p]
  \centering
  \includegraphics[width=\linewidth,height=0.86\textheight,keepaspectratio]{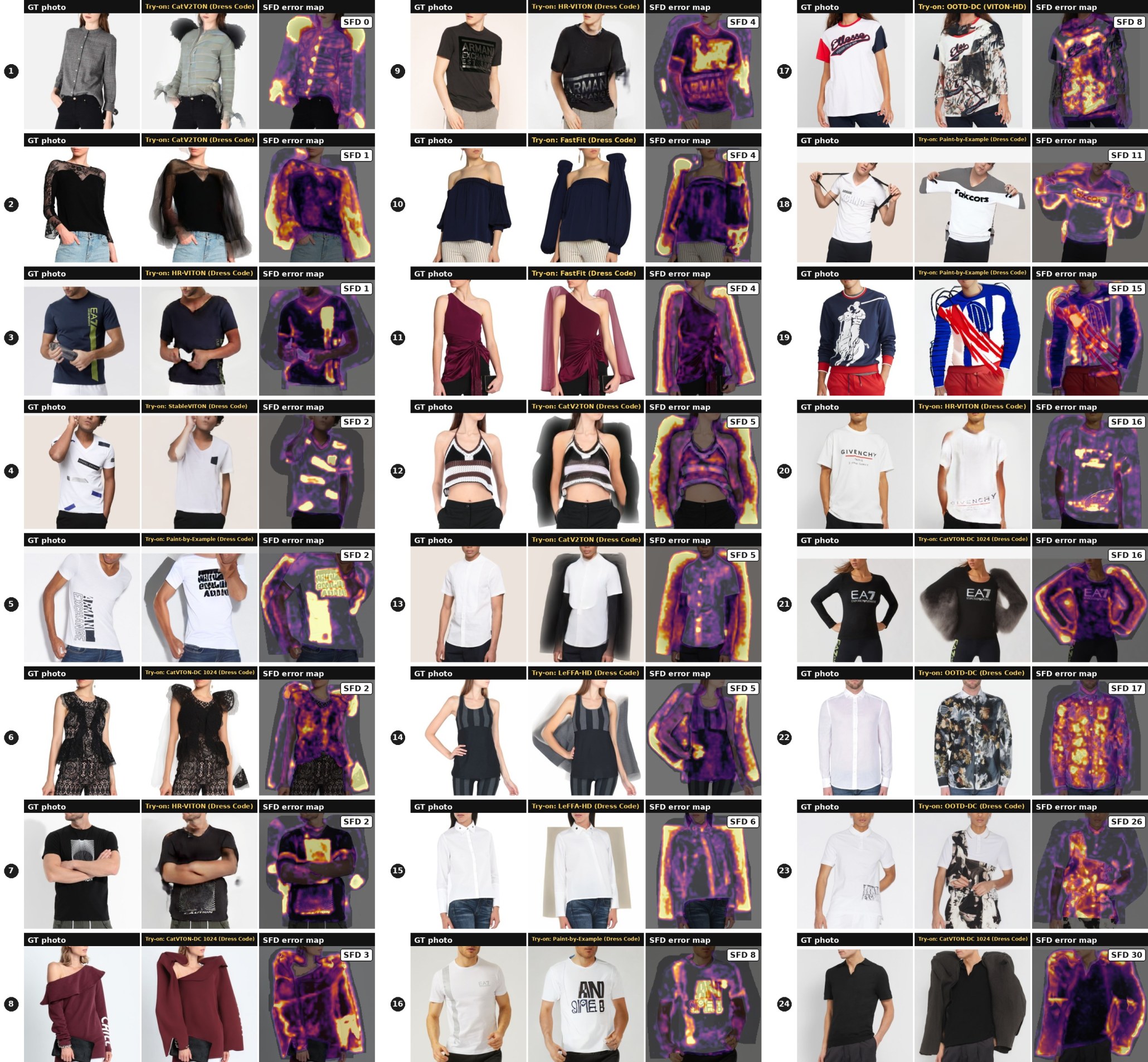}
  \caption{\textbf{Large errors, marked by the map}: rows 1--24 of 24, curated. Rows run from the lowest \ours\ score (row~1, the largest errors) to the highest (row~24), down each column and then on to the next column to the right. Each row: GT photo, try-on (model and dataset on top) and the \ours\ error map with its score.}\label{fig:gallery_large_errors_found}
\end{figure}

\clearpage

\begin{figure}[p]
  \centering
  \includegraphics[width=\linewidth,height=0.86\textheight,keepaspectratio]{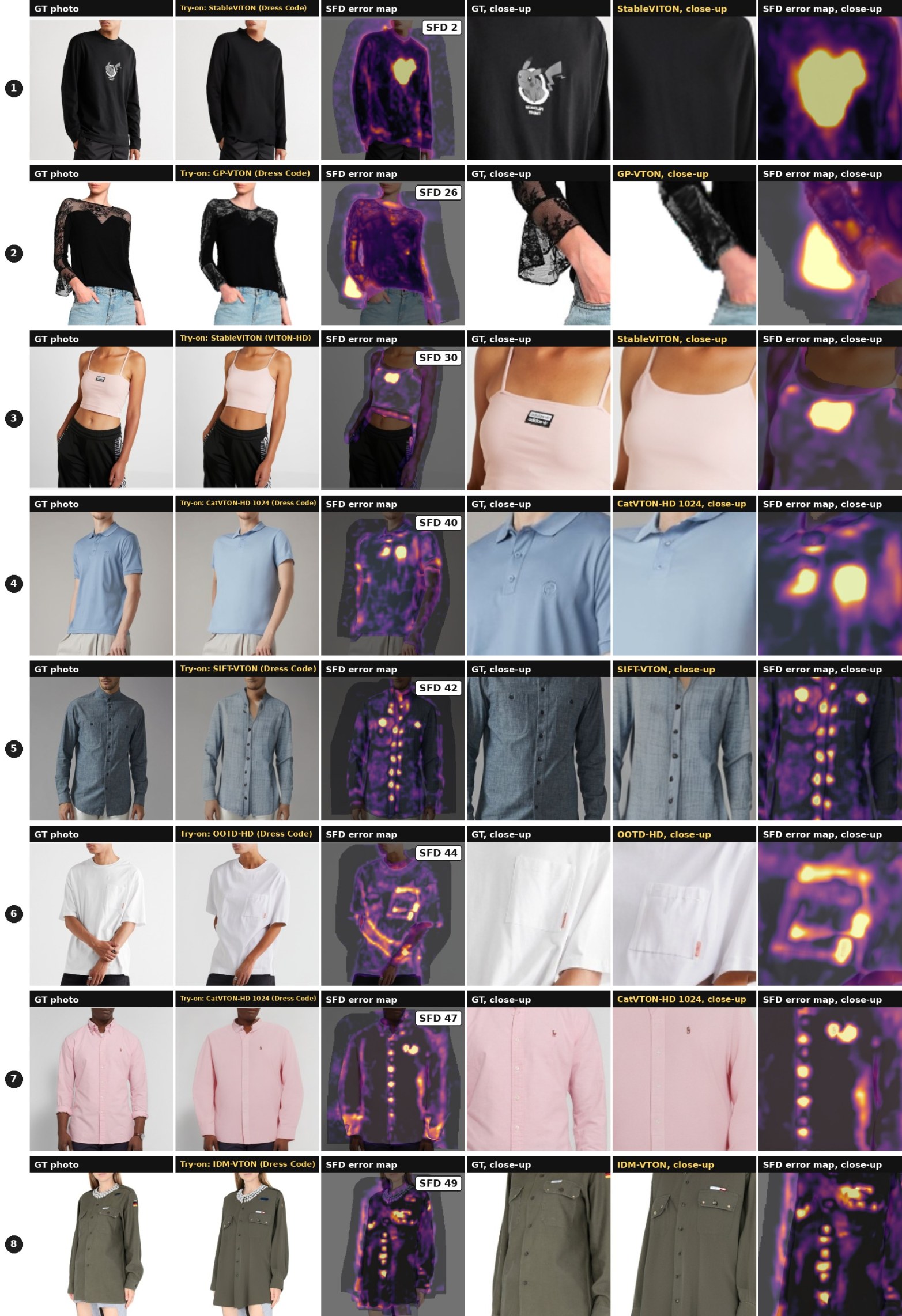}
  \caption{\textbf{Small errors, marked by the map} (1 of 3): rows 1--8 of 24, curated. Rows run from the lowest \ours\ score (row~1, the largest errors) to the highest (row~24), down the page. Each row: GT photo, try-on, \ours\ error map with its score, and close-ups of the GT, the try-on and the map at the hottest spot of the map.}\label{fig:gallery_small_errors_found}
\end{figure}

\begin{figure}[p]
  \centering
  \includegraphics[width=\linewidth,height=0.86\textheight,keepaspectratio]{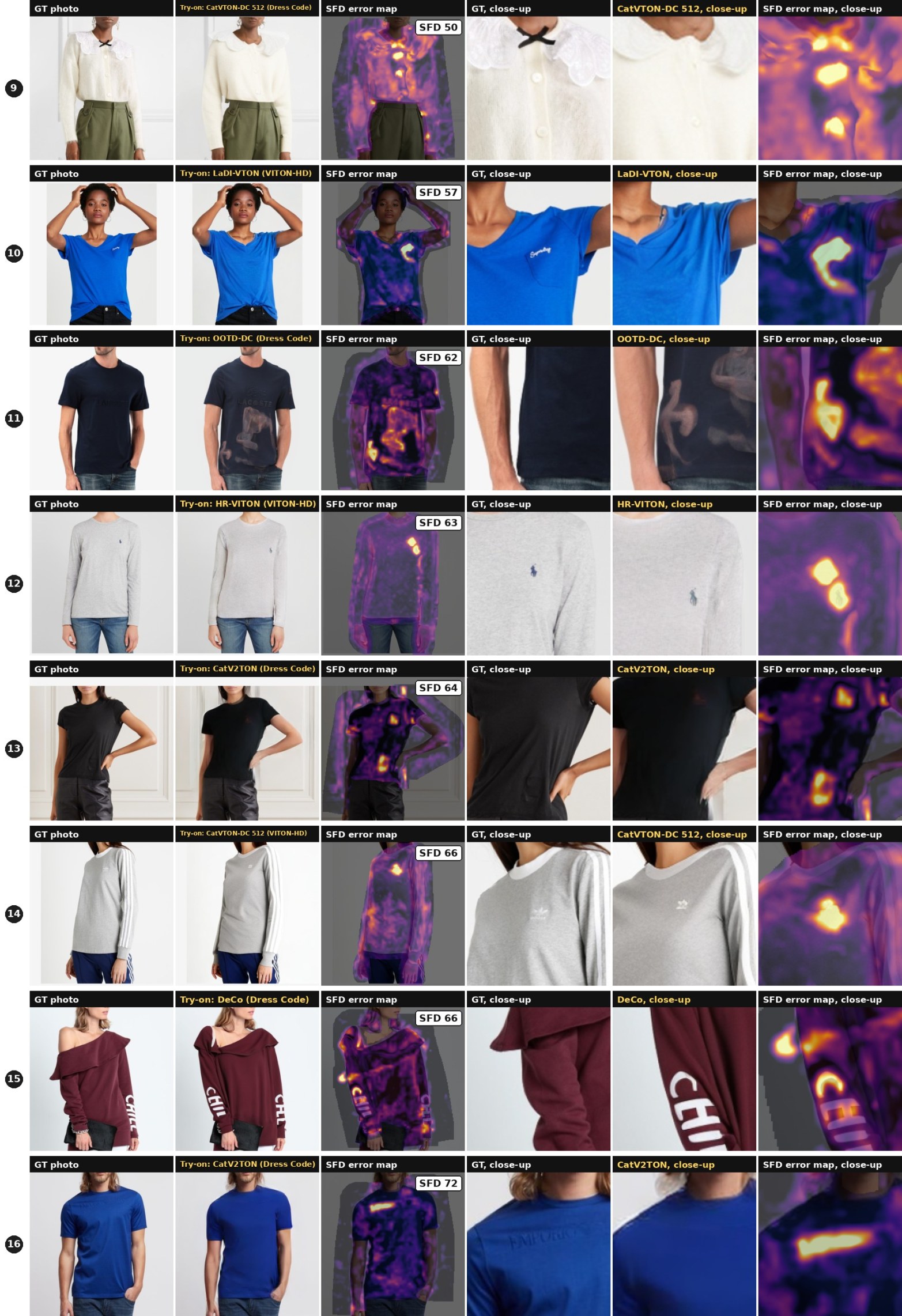}
  \caption{\textbf{Small errors, marked by the map} (2 of 3): rows 9--16 of 24, curated. Same order and layout as the previous page.}
\end{figure}

\begin{figure}[p]
  \centering
  \includegraphics[width=\linewidth,height=0.86\textheight,keepaspectratio]{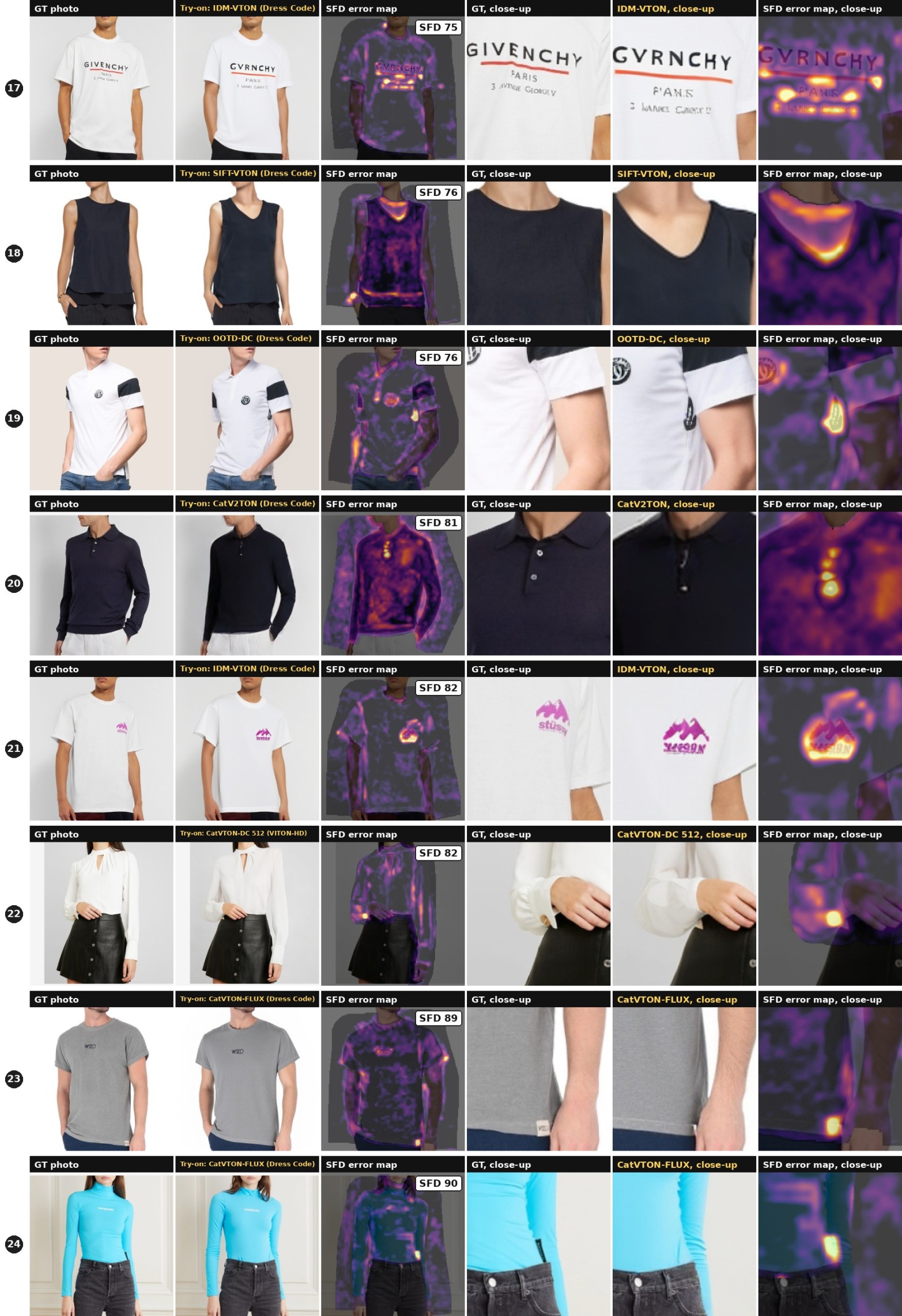}
  \caption{\textbf{Small errors, marked by the map} (3 of 3): rows 17--24 of 24, curated. Same order and layout as the previous page.}
\end{figure}

\clearpage

\begin{figure}[p]
  \centering
  \includegraphics[width=\linewidth,height=0.86\textheight,keepaspectratio]{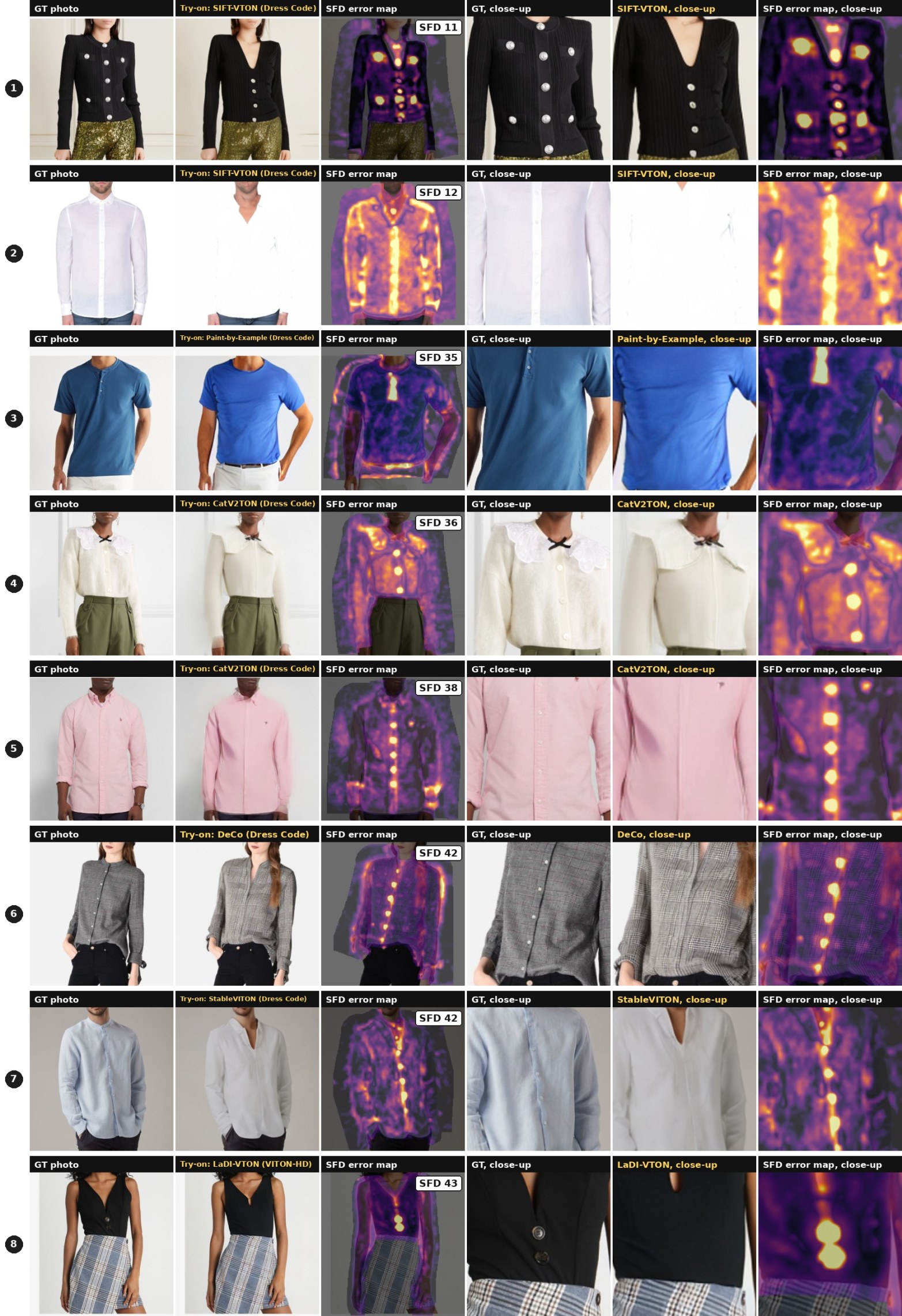}
  \caption{\textbf{Buttons dropped, added or changed} (1 of 3): rows 1--8 of 24, curated. We looked at every row ourselves: which buttons count as dropped, added or changed is our own reading of the images. Rows run from the lowest \ours\ score (row~1, the largest errors) to the highest (row~24), down the page. Each row: GT photo, try-on, \ours\ error map with its score, and close-ups of the GT, the try-on and the map at the hottest spot of the map.}\label{fig:gallery_buttons}
\end{figure}

\begin{figure}[p]
  \centering
  \includegraphics[width=\linewidth,height=0.86\textheight,keepaspectratio]{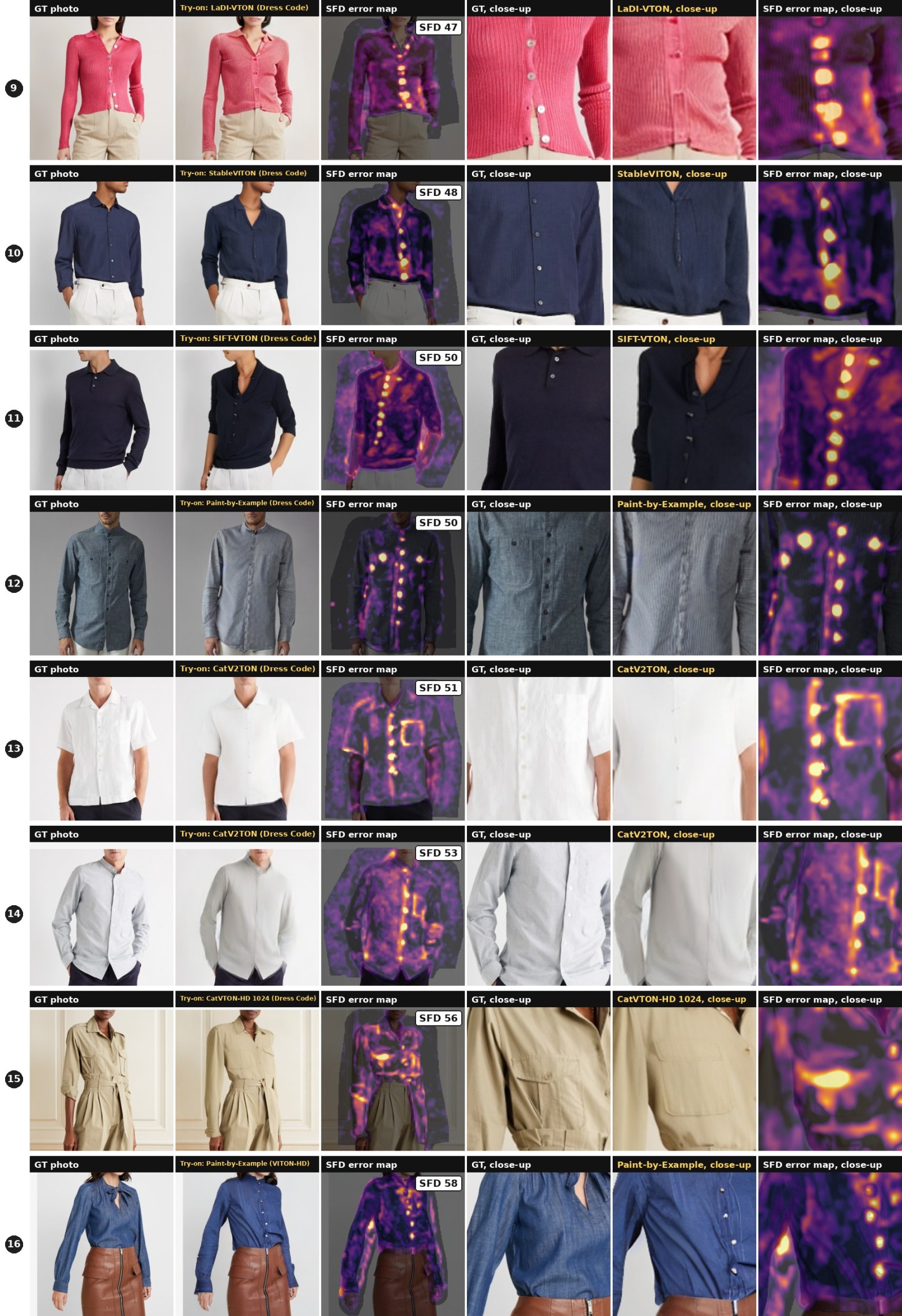}
  \caption{\textbf{Buttons dropped, added or changed} (2 of 3): rows 9--16 of 24, curated. Same order and layout as the previous page.}
\end{figure}

\begin{figure}[p]
  \centering
  \includegraphics[width=\linewidth,height=0.86\textheight,keepaspectratio]{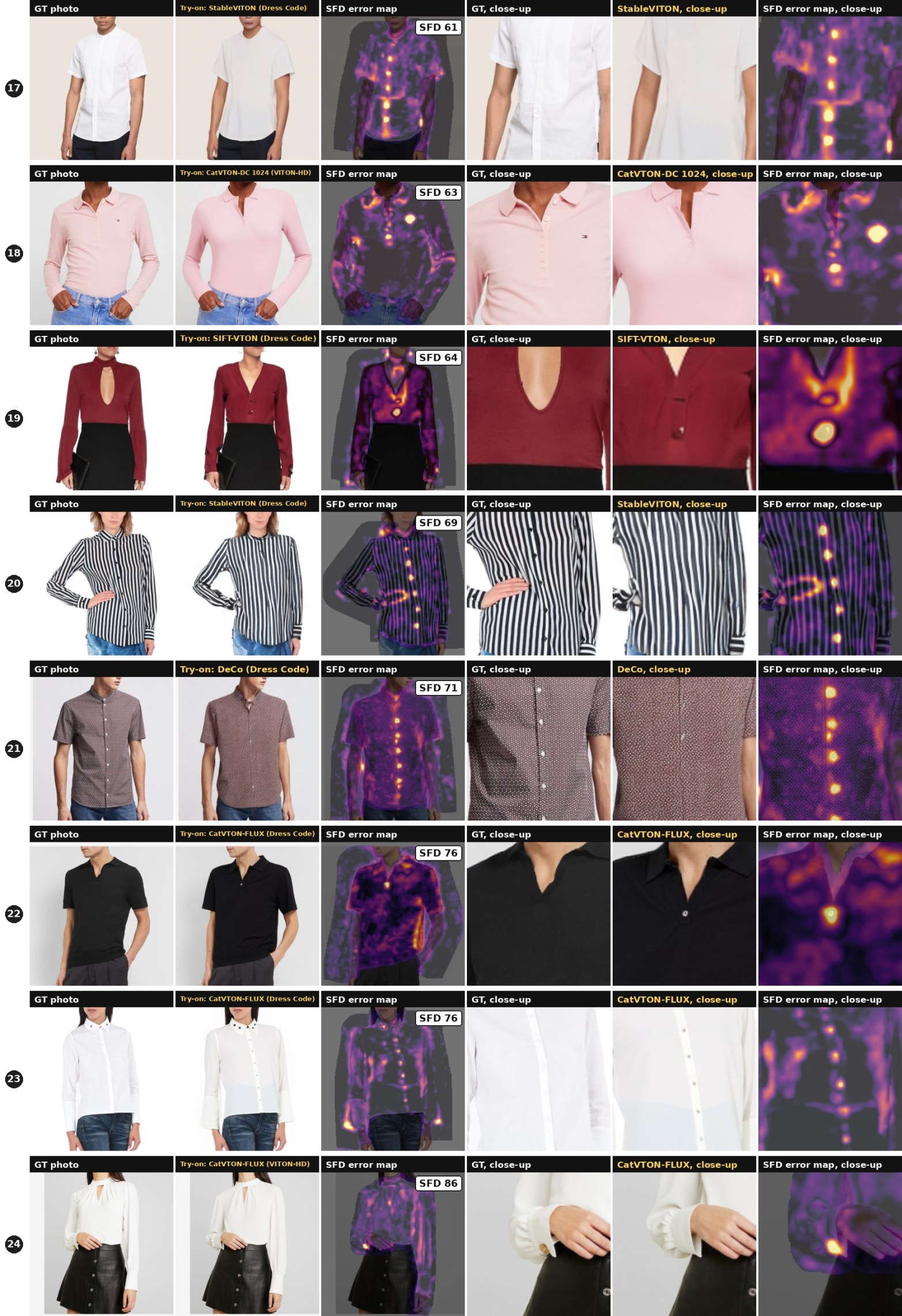}
  \caption{\textbf{Buttons dropped, added or changed} (3 of 3): rows 17--24 of 24, curated. Same order and layout as the previous page.}
\end{figure}

\clearpage

\begin{figure}[p]
  \centering
  \includegraphics[width=\linewidth,height=0.86\textheight,keepaspectratio]{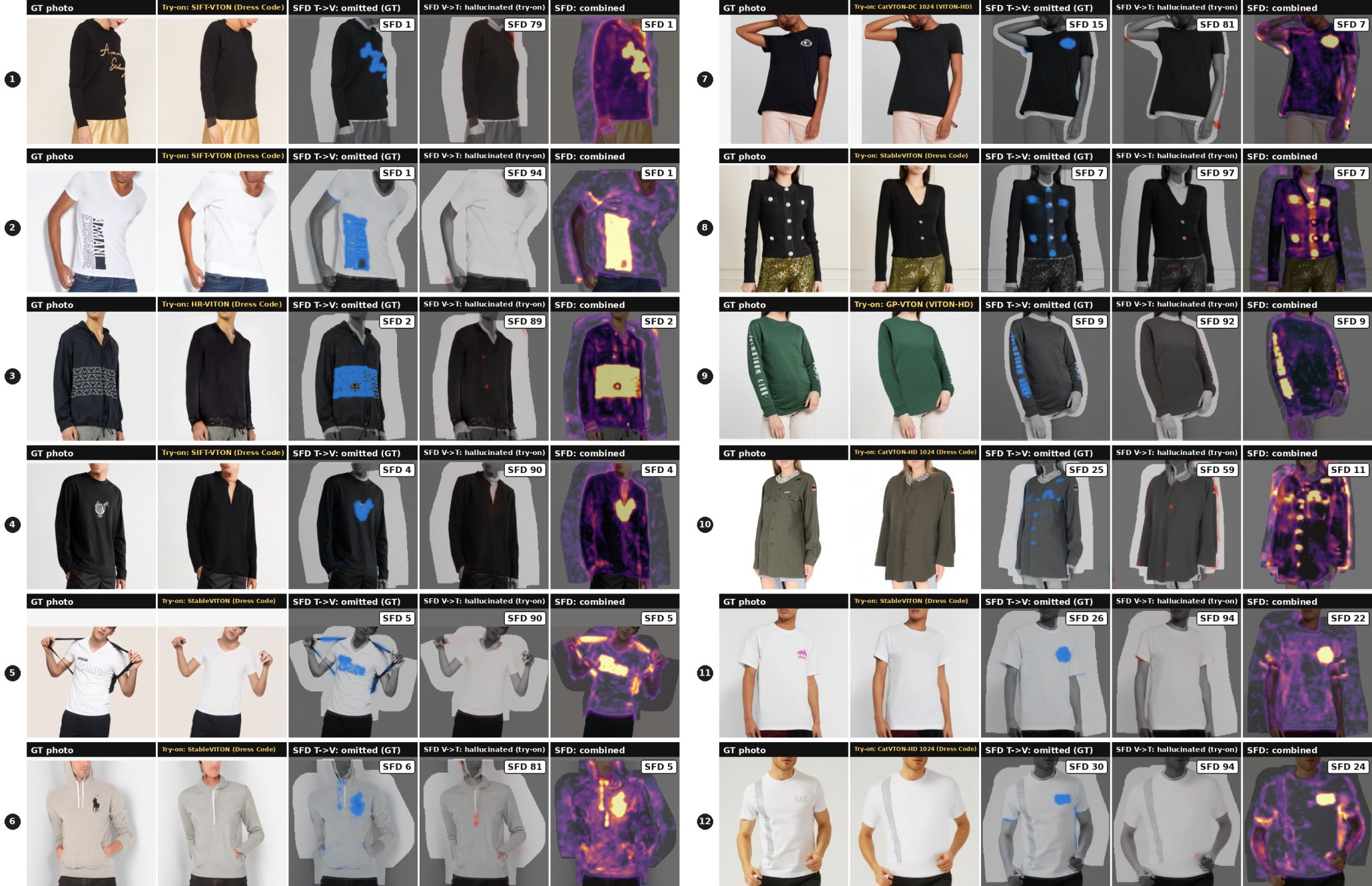}
  \caption{\textbf{Omissions, found by matching $T$ to $V$} (1 of 2): rows 1--12 of 23, curated. Rows run from the lowest \ours\ score (row~1, the largest errors) to the highest (row~23), down each column and then on to the next column to the right. Each row: GT photo, try-on, omission map ($T \to V$, blue, on the GT), hallucination map ($V \to T$, red, on the try-on) and the combined \ours\ map, each with its score.}\label{fig:gallery_omissions}
\end{figure}

\begin{figure}[p]
  \centering
  \includegraphics[width=\linewidth,height=0.86\textheight,keepaspectratio]{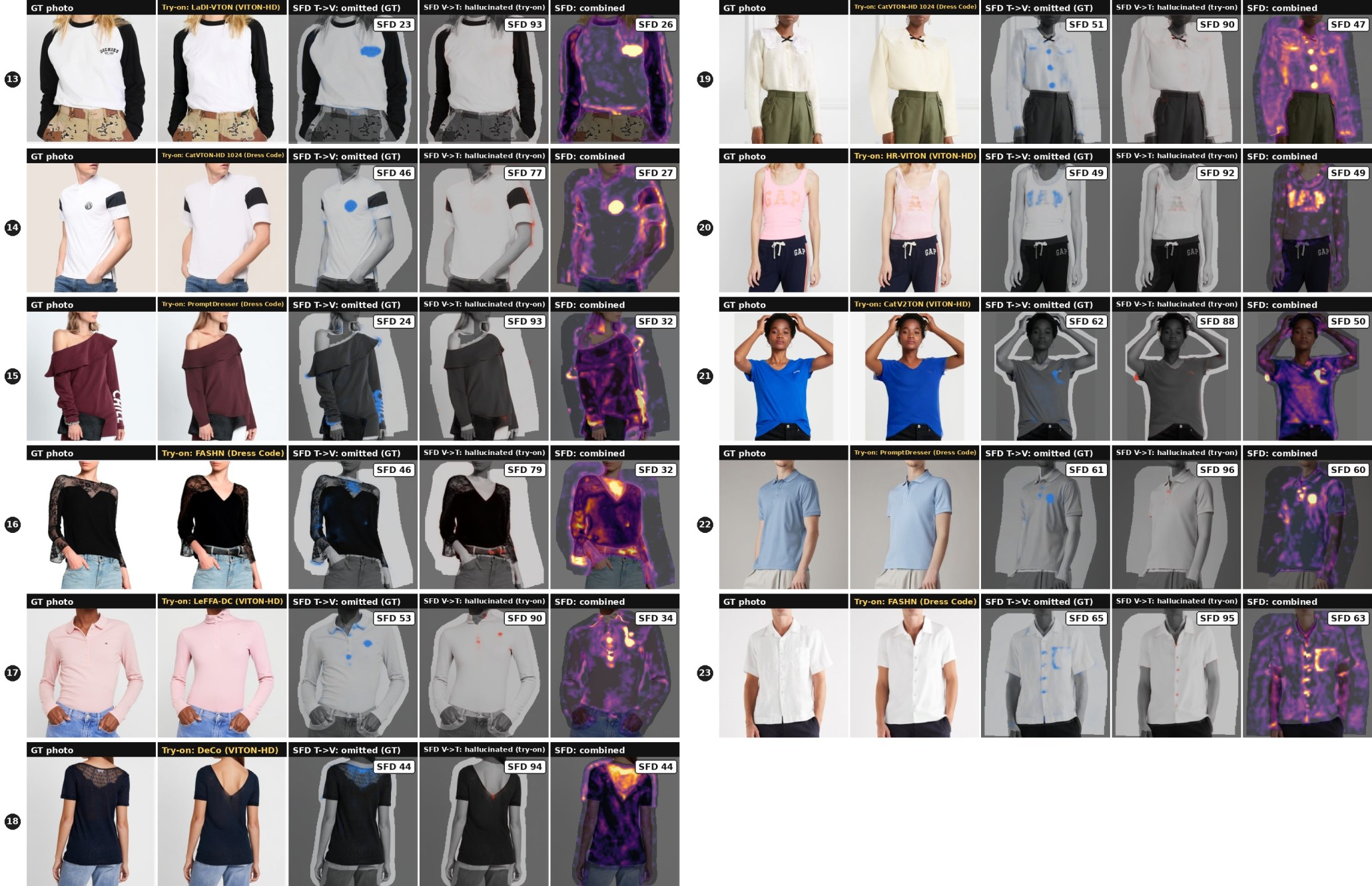}
  \caption{\textbf{Omissions, found by matching $T$ to $V$} (2 of 2): rows 13--23 of 23, curated. Same order and layout as the previous page.}
\end{figure}

\clearpage

\begin{figure}[p]
  \centering
  \includegraphics[width=\linewidth,height=0.86\textheight,keepaspectratio]{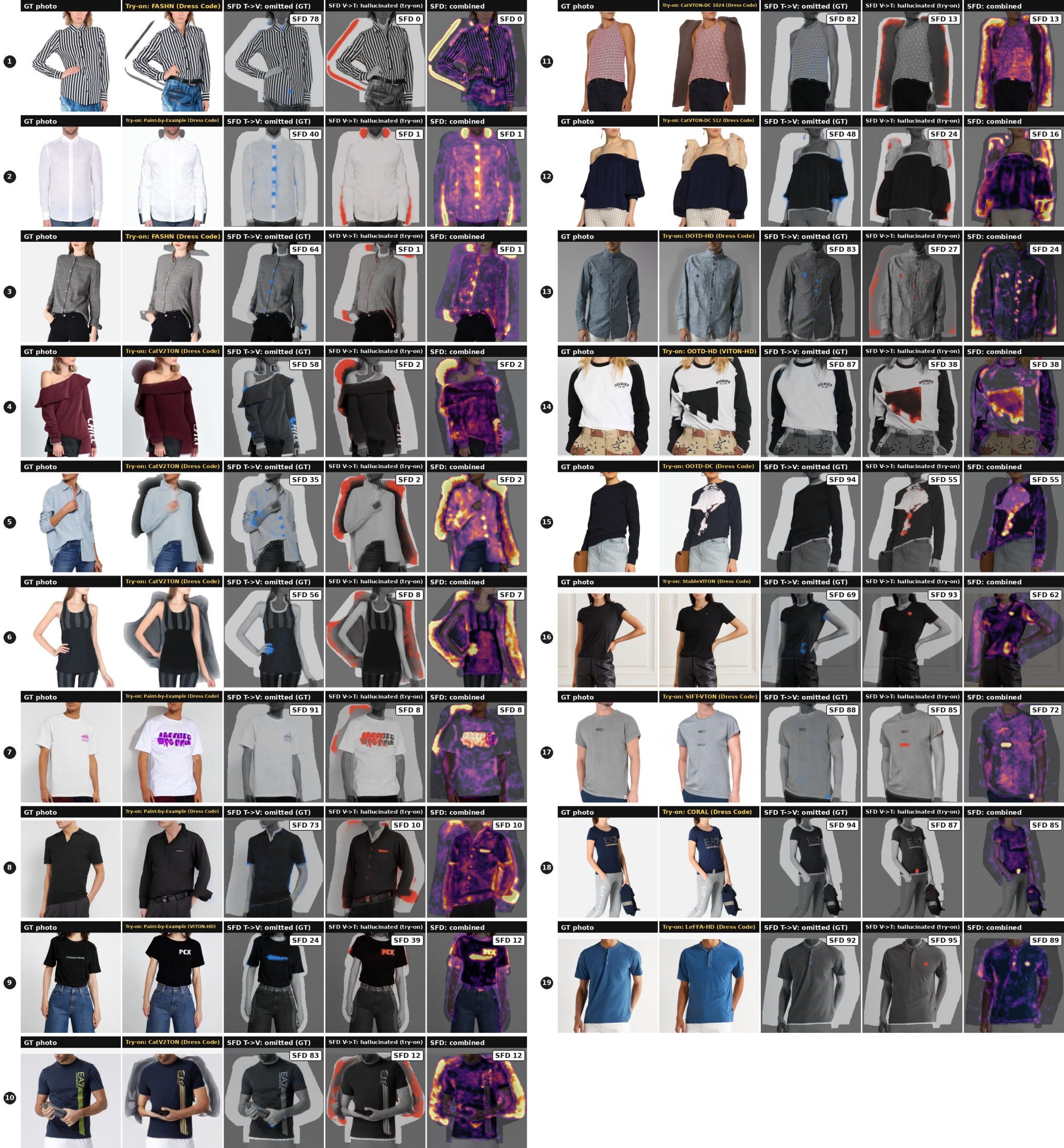}
  \caption{\textbf{Hallucinations, found by matching $V$ to $T$}: rows 1--19 of 19, curated. Rows run from the lowest \ours\ score (row~1, the largest errors) to the highest (row~19), down each column and then on to the next column to the right. Each row: GT photo, try-on, omission map ($T \to V$, blue, on the GT), hallucination map ($V \to T$, red, on the try-on) and the combined \ours\ map, each with its score.}\label{fig:gallery_hallucinations}
\end{figure}

\clearpage

\section{Failures, and how often a high score is wrong}
\label{app:failgallery}
\begin{figure}[p]
  \centering
  \includegraphics[width=\linewidth,height=0.86\textheight,keepaspectratio]{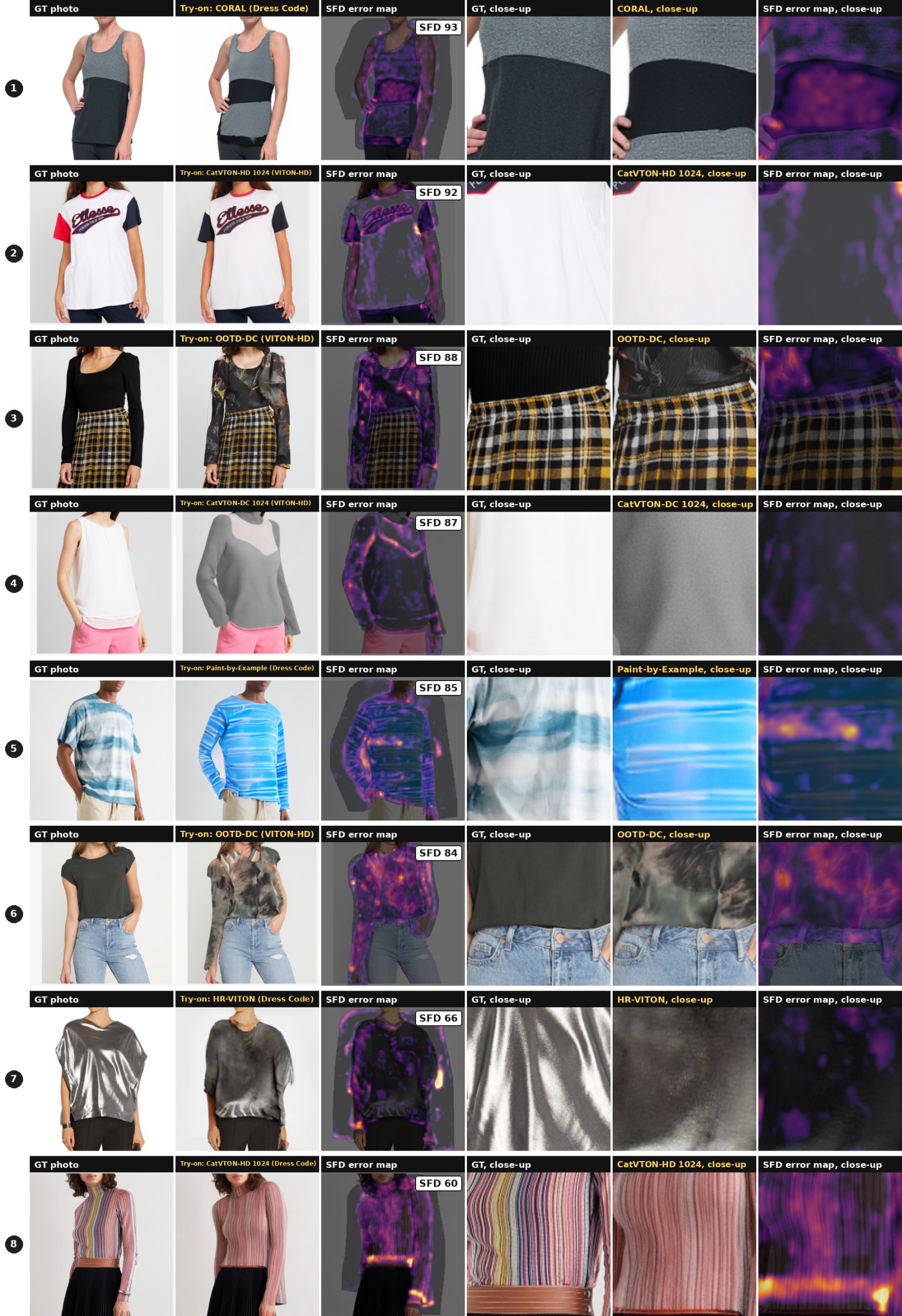}
  \caption{\textbf{Misses: visible errors that \ours\ scores high}: 8 curated rows, from the highest \ours\ score (row~1) to the lowest, down the page. Each row: GT photo, try-on, \ours\ error map with its score, and close-ups of the GT, the try-on and the map at the hottest spot of the map. What is wrong: (1)~extra colour-block bands across the body; (2)~the red sleeve became navy; (3)~a plain black top replaced by a printed floral jacket; (4)~a white sleeveless blouse rendered as a grey knit; (5)~the tie-dye tee redrawn as glossy blue stripes; (6)~a plain dark tee turned into a camouflage print; (7)~silver lam\'e rendered as matte grey; (8)~the multicolour centre stripes replaced by more of the garment's own pink stripes.}\label{fig:gallery_fail_miss}
\end{figure}

\begin{figure}[p]
  \centering
  \includegraphics[width=\linewidth,height=0.86\textheight,keepaspectratio]{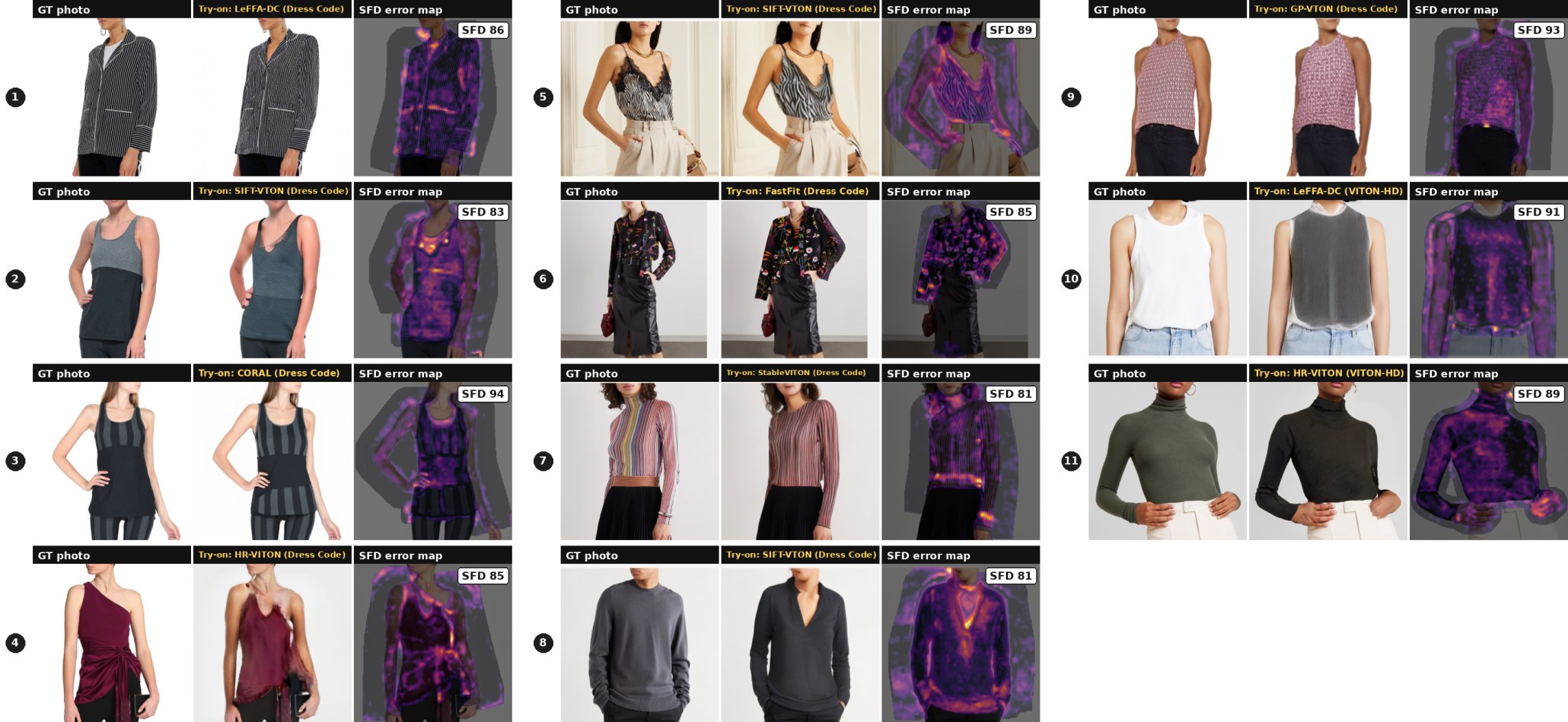}
  \caption{\textbf{The 11 random try-ons above 80 that we marked bad by eye} (not curated): of 100 drawn at random from all try-ons scored above 80, 50 per dataset, each marked good or bad by eye; rows 1--9 are Dress Code, rows 10--11 VITON-HD, down each column and then on to the next column to the right. Each row: GT photo, try-on (model and dataset on top) and the \ours\ error map with its score. What is wrong: (1)~the pinstripes are redrawn with different spacing; (2)~the dark lower panel turned blue-grey, and a lace trim was added at the neckline (only partly marked); (3)~a striped band invented on the plain lower half; (4)~a one-shoulder wrap top redrawn as a smeared V-neck camisole (only partly marked); (5)~the zebra print redrawn larger and greyer; (6)~the sparse floral print redrawn denser and brighter; (7)~the multicolour stripe panel muted to brown stripes; (8)~a crew neck turned into a deep V-neck (only partly marked); (9)~the small geometric print redrawn coarser; (10)~a white tank rendered as grey mesh; (11)~an olive turtleneck rendered black.}\label{fig:gallery_fail_random}
\end{figure}

\ours\ fails mainly on three kinds of change: patterns, where a print or stripes are redrawn or added (rows 1, 3, 5, 6 and 8 of Figure~\ref{fig:gallery_fail_miss} and rows 1, 3, 5, 6, 7 and 9 of Figure~\ref{fig:gallery_fail_random}); colours, where the garment is recoloured or its material changes (rows 2, 4 and 7 of Figure~\ref{fig:gallery_fail_miss} and rows 2, 10 and 11 of Figure~\ref{fig:gallery_fail_random}); and silhouettes, where the outline of the garment changes, such as a crew neck turned into a deep V-neck (rows 4 and 8 of Figure~\ref{fig:gallery_fail_random}), which the map marks only in part. Figure~\ref{fig:gallery_fail_miss} shows misses: try-ons with a visible garment error that \ours\ scores high. They are curated too: we picked them to show each kind of miss, so they say nothing about how often misses happen; the estimate at the end of this section does. \ours\ can also raise false alarms: the map fires on something that is not a garment error, such as hair that falls differently (row~4 of Figure~\ref{fig:failures}), a bag strap that is gone, an arm that moved, a tattoo or skin tone that changed, or a jacket over the GT's shoulder that the try-on leaves out.

\textbf{How often a high score hides a visible error.} The misses in Figure~\ref{fig:gallery_fail_miss} are curated. To estimate how much they matter, we drew try-ons at random instead: 50 per dataset from all try-ons of the 21 configurations that \ours\ scores above 80 (744 of 2{,}100 on Dress Code, 1{,}222 of 2{,}100 on VITON-HD), and one of us marked each one good or bad by eye. 9 of the 50 Dress Code try-ons and 2 of the 50 VITON-HD try-ons are visibly bad (Figure~\ref{fig:gallery_fail_random}). We therefore estimate that $9/50 = 18\%$ (95\% Wilson interval 10--31\%) of the Dress Code try-ons that \ours\ scores above 80 have a garment error it misses, about 130 try-ons or 6\% of all Dress Code try-ons, and $2/50 = 4\%$ (1--14\%) on VITON-HD, about 50 try-ons or 2\% of all. Of the 11, 6 are patterns or stripes that were redrawn or added, 3 are colour or material changes, and 2 are silhouette changes that the map marks only in part. None of the 11 is a missed button, logo or pocket.

\clearpage

\end{document}